%% file: main.tex
\documentclass{article}

\usepackage[arxiv]{unireps_2026}

\usepackage[utf8]{inputenc} %
\usepackage[T1]{fontenc}    %
\usepackage{hyperref}       %
\hypersetup{hidelinks}       %
\usepackage{url}            %
\usepackage{xurl}           %
\usepackage{booktabs}       %
\usepackage{amsfonts}       %
\usepackage{nicefrac}       %
\usepackage{microtype}      %
\usepackage{xcolor}         %

\usepackage{graphicx}
\usepackage{amsmath}
\usepackage{amssymb}
\usepackage{amsthm}
\usepackage{mathtools}
\usepackage{thmtools}
\usepackage{thm-restate}
\usepackage{array}
\usepackage{colortbl}
\usepackage{algorithm}
\usepackage{algpseudocode}
\usepackage{caption}
\usepackage{subcaption}
\usepackage[most]{tcolorbox}
\usepackage{wrapfig}
\usepackage{needspace}
\usepackage{adjustbox}
\usepackage{pgfplots}
\pgfplotsset{compat=1.18}
\usepackage{tikz}
\usetikzlibrary{calc,decorations.markings,matrix,fit,backgrounds}
\usetikzlibrary{arrows.meta,positioning,decorations.pathreplacing}

\theoremstyle{plain}
\newtheorem{theorem}{Theorem}
\newtheorem{lemma}{Lemma}
\newtheorem{proposition}{Proposition}

\newcommand{\proofin}[1]{\textup{(Proof in Appendix~\ref{#1})}}

\theoremstyle{definition}
\newtheorem{definition}{Definition}

\newtheoremstyle{assumption}{\topsep}{\topsep}{\normalfont}{}{\itshape}{.}{ }{\thmname{#1}\thmnumber{ #2}\thmnote{ {\normalfont(#3)}}}
\theoremstyle{assumption}
\newtheorem{assumption}{Assumption}

\theoremstyle{remark}
\newtheorem{remark}{Remark}

\newcommand{\llama}{\textit{Llama~3.1~8B} }
\newcommand{\qwen}{\textit{Qwen~2.5~3B} }
\newcommand{\sdxl}{\textit{SDXL} }

\DeclareMathOperator{\Exp}{Exp}
\DeclareMathOperator{\Log}{Log}
\DeclareMathOperator{\grad}{grad}
\DeclareMathOperator{\Hess}{Hess}

\newcommand{\M}{\mathcal M} %

\newcommand{\norm}[1]{\left\lVert #1 \right\rVert}
\newcommand{\dist}{d}
\newcommand{\LLM}{\theta_{\mathrm{LLM}}}

\newcommand{\rev}[2]{#2}
\newcommand{\revq}[2]{#2}
\newcommand{\chg}[1]{#1}

\newcommand{\tabmark}[1]{%
  \tikz[remember picture,overlay]\coordinate (#1);%
}
\newcolumntype{D}[1]{%
  r@{\hspace{\tabcolsep}\tabmark{#1}}%
}
\newcommand{\HeaderAngle}{60}
\newcommand{\HeaderLength}{1.5cm}

\makeatletter
\renewcommand{\@fnsymbol}[1]{\ensuremath{\ifcase#1\or \dagger\or \ddagger\or
   \mathsection\or \mathparagraph\or \|\or **\or \dagger\dagger
   \or \ddagger\ddagger \else\@ctrerr\fi}}
\makeatother

\title{Fisher-Weighted Riemannian Model Merging for Orthogonal Finetuning}

\author{%
  Eduardo Terrés-Caballero \\
  Informatics Institute,
  University of Amsterdam \\
  \And
  Alejandro García-Castellanos\thanks{Corresponding author: \texttt{a.garciacastellanos@uva.nl}} \\
  AMLab,
  University of Amsterdam \\
}

\begin{document}

\maketitle

\begin{abstract}
Model merging combines several finetuned experts into a single set of weights, but most merging methods assume a Euclidean weight space.
In Orthogonal Finetuning (OFT), adapters lie on the Riemannian manifold $\mathrm{SO}(n)$, calling for the need of geometrically principled merging methods that give a full geometric treatment to tasks.
In this work, we generalize a framework that allows for deriving well-known Euclidean merge rules to when model weights naturally belong to a Riemannian manifold, leading to the notion of tangent space task vectors.
We present two derivations of the framework, expanding the stationarity conditions around the finetuned and around the pretrained weights, and replace the Hessians by diagonal empirical Fisher Information Matrices (FIM) of the autoregressive next-token-prediction losses.
The resulting merging rules generalize their Euclidean counterparts and recover a simple Lie algebra average when all tasks share the same isotropic curvature.
We release $24$ OFT finetunes covering twelve generative tasks on Llama 3.1 8B and Qwen 2.5 3B and verify that they live in the same convex normal neighborhood and that the finetuned and pretrained weights are geodesically mode-connected.
Finally, the experiments find that the diagonal Riemannian version of Fisher merging achieves the best average performance, driven by a few sensitive tasks, against five baselines on both backbones and remains stable as we progressively incorporate more tasks to the merge as compared to assuming isotropic task curvature.
\end{abstract}

\section{Introduction}\label{sec:introduction}
\input{inputs/introduction}

\section{Related work}\label{sec:related_work}
\input{inputs/related_work}

\section{Method}\label{sec:method}
\input{inputs/method}

\section{Experiments}\label{sec:experiments}
\input{inputs/experiments}

\subsection{Computational and memory cost}\label{sec:cost}
\input{inputs/computational_cost}

\vspace{-0.8em} %
\section{Conclusion and limitations}\label{sec:conclusion}
\input{inputs/conclusion}

\paragraph{Resources.}
Code is available at \url{https://github.com/EduardoTerres/RiemannianFisherModelMerging}.
The $24$ OFT finetunes are available at \url{https://huggingface.co/eduardo-terres2/OFT-Llama-Qwen-Finetunes}.

\paragraph{LLM usage statement.}
We used LLMs as assistants for sentence level writing, translation, and for creation of visual figures.
All generated content was reviewed and verified by the authors.

\rev{23}{\paragraph{Acknowledgments.}
Eduardo Terrés-Caballero acknowledges Marcial Sanchis-Agudo for the fruitful conversations that supported the derivation of this method.
Alejandro García-Castellanos is funded by the Hybrid Intelligence Center, a 10-year programme funded through the research
programme Gravitation which is (partly) financed by the Dutch Research Council (NWO).
This work used the Dutch national e-infrastructure with the support of the SURF Cooperative and the Vrije Universiteit Amsterdam.}

\bibliographystyle{plainnat}
\bibliography{bibentries}

\newpage
\appendix
\section*{\texorpdfstring{\Large Appendix}{Appendix}}
\renewcommand{\proofin}[1]{}

\section{Background}\label{appendix:background}
\input{inputs/appendix/preliminaries}

\subsection{\texorpdfstring{The special orthogonal group $\mathrm{SO}(n)$ and Orthogonal Finetuning}{The special orthogonal group SO(n) and Orthogonal Finetuning}}\label{appendix:son_oft}

\subsubsection{\texorpdfstring{The special orthogonal group $\mathrm{SO}(n)$}{The special orthogonal group SO(n)}}\label{appendix:son}
\input{inputs/appendix/son}

\subsubsection{Orthogonal Finetuning}\label{appendix:preliminaries:methodological_background:oft}\label{sec:preliminaries:methodological_background:oft}
\input{inputs/appendix/oft}

\subsubsection{OFT adapter specifications}\label{appendix:oft_specs}
\input{inputs/appendix/oft_specs}

\subsection{Methodological background}\label{appendix:preliminaries:methodological_background}
\input{inputs/appendix/methodological_background}

\section{Full derivation of the closed-form merge}\label{appendix:closed_form_merge}
\input{inputs/appendix/closed_form_merge}

\section{Detailed Experimental Setup}\label{appendix:experimental_setup}
\input{inputs/appendix/experimental_setup}

\clearpage
\section{\texorpdfstring{Mode connectivity between pretrained and finetunes}{Mode connectivity between pretrained and finetunes}}\label{appendix:experiments}\label{appendix:experiments:assumptions}\label{appendix:exp:assumptions:lmc}
\input{inputs/appendix/exps}

\clearpage
\section{Diffusion experiments for image modality}\label{appendix:exp:diffusion}\label{appendix:diffusion-experiments}\label{sec:exp:diffusion}
\input{inputs/appendix/diffusion_experiments}

\end{document}

%% file: inputs/introduction.tex
Consider a Large Language Model (LLM) composed of thousands of smaller experts, all trained from the same pretrained backbone, each specialized on a given task.
Then, during inference we select the top $N$ experts most suited to answer the question and merge them to obtain a merged model to provide the answer.
Serving $N$ experts costs $N$ times the memory of one model, hence we cannot afford to keep all of the selected experts in memory, nor to run $N$ forward passes and ensemble their outputs at every query.
\textit{Model merging} offers a third option, a single set of weights obtained by combining the $N$ experts in weight space, after which inference is performed with this unique merged model.
For this use case, it is necessary to have a cheap closed form merge formula. 

A significant amount of model merging work assumes a Euclidean weight space.
In Orthogonal Finetuning (OFT) \citep{qiu2023controlling}, the finetuned adapters naturally lie on the Riemannian manifold $\mathrm{SO}(n)$ (see Appendix~\ref{appendix:son_oft}).
However, performing an entrywise average of two orthogonal matrices does not generally give an orthogonal matrix, leading to a merge that is off the manifold.
Recent work \citep{yang2026orthogonalmodelmerging, aliev2026orthofusetrainingfreeriemannianfusion} merges orthogonal adapters in a geometry aware way, but neither method is derived from a task-related objective, and both instead rely on heuristic operations such as Lie algebra averages followed by a heuristic rescaling.
In this work we generalize the gradient-mismatch framework of \citet{daheim2024modelmerginggradientmatching}, who derive a general merge formula from the first principles of finetuning loss objectives, and which particularizes to different merging methods.
We derive an analogous formula for general parameter space geometries and provide error bounds on the effect of accounting for this geometry.
In particular, we follow the same expansion of the stationarity conditions proposed in \citet{daheim2024modelmerginggradientmatching} and also give an alternative expansion around the pretrained weights, which simplifies the setting by naturally providing the objects of interest in a common tangent space.
This distinction disappears in the original Euclidean case, where tangent spaces can be identified directly.
Both yield a closed-form rule that weights each tangent space task vector by the curvature of its own loss, which reduces to the Euclidean gradient matching merge of \citet{daheim2024modelmerginggradientmatching} when the curvature vanishes and recovers the Lie algebra average of OrthoMerge \citep{yang2026orthogonalmodelmerging} up to its rescaling step.
Our main contribution is therefore a first-order, closed-form, curvature-aware merge for orthogonal adapters, which combines the gradient matching framework of \citet{daheim2024modelmerginggradientmatching} with the Riemannian treatment of OFT adapters.

The second contribution is the open-source release of $24$ OFT finetunes covering twelve tasks on each of two backbones, \llama \citep{grattafiori2024llama3herdmodels} and \textit{Qwen~2.5~3B} \citep{qwen2025qwen25technicalreport}.
The third is an experimental evaluation of the framework, verifying its convex normal neighborhood and geodesic mode connectivity assumptions and testing task addition and robustness as the number of merged tasks grows (Section~\ref{sec:exp:assumptions:cnn}, Appendix~\ref{appendix:exp:assumptions:lmc}, and Sections~\ref{sec:exp:llm}--\ref{sec:exp:robustness}).
The diagonal Fisher merge attains the best average performance against OrthoMerge and four further baselines on both LLM backbones, by small margins but with greater robustness than OrthoMerge, and remains stable as the number of merged tasks grows from two to twelve across three random task orders.
Further experiments on modalities beyond text, namely image, and with a particularization of the method to Fisher-weighted geodesics for diffusion adapters are provided in Appendix~\ref{appendix:exp:diffusion}.

%% file: inputs/related_work.tex
\paragraph{Model merging.}
Early evidence for weight space averaging came from Stochastic Weight Averaging \citep{izmailov2019averagingweightsleadswider}, which averages checkpoints along one SGD trajectory and tends to find wider optima with better generalization.
\citet{wortsman2022modelsoups} extended this idea to finetuned models, whose \textit{model soups} average models initialized from the same pretrained checkpoint and can match or exceed the best individual model without increasing inference cost.
Interpolating between pretrained and finetuned weights further improves robustness under distribution shift \citep{Wortsman_2022_CVPR} and patches weak target tasks while preserving performance elsewhere \citep{ilharco2022openvocabulary}.
\citet{matena2022mergingmodelsfisherweightedaveraging} interpret merging as approximate posterior combination and replace uniform averaging with Fisher weighted averaging, weighting parameters according to local uncertainty and loss geometry.
For a broader account of the field we refer the reader to the surveys of \citet{yang2025modelmergingllmsmllms} and \citet{song2026modelmergingeralarge}.

\paragraph{Model merging via task arithmetic.}
\citet{ilharco2023editing} define \textit{task vectors} as displacements from a shared pretrained anchor to finetuned models, enabling model capabilities to be added, scaled, or negated.
The shared anchor is natural for LLMs, given that finetuned models share the same pretrained initialization.
Subsequent literature refines how task vectors are combined to reduce interference, through sign agreement and trimming in TIES \citep{yadav2023tiesmergingresolvinginterferencemerging}, through the singular structure of the task matrices \citep{gargiulo2025tasksingularvectors}, or through data free objectives computed directly from the weights \citep{cheng2025wudi}, and we use these three methods as baselines in Section~\ref{sec:exp:llm}.

Task vectors in task arithmetic have a natural relation with the gradient of the loss that defines the task \citep{ortizjimenez2023neuraltangentkernel}.
\citet{zhou2025taskvectorsgradients} show that a task vector produced by one epoch of finetuning is proportional to the negative gradient of the task loss.
The most complete form of this gradient view is the gradient matching framework of \citet{daheim2024modelmerginggradientmatching}, which shows that the error of task arithmetic is governed by the mismatch between the gradients of each task loss at the finetune and at the merged model.
This yields the closed-form merge
$
\hat\theta_{1:T}
=
\LLM
+
\sum_{t} \alpha_t\,\bar H^{-1}(H_0+H_t)[\theta_t-\LLM]
$,
with $\bar H = H_0+\sum_{t} \alpha_t H_t$ and $H_t$ the Hessian of task loss $t$ at $\theta_t$.
This derivation presumes a flat weight space, and our work generalizes it to parameters on a Riemannian manifold, recovering it when the curvature vanishes.

\paragraph{Riemannian model merging.}
A geometric treatment is required when parameters or updates are constrained to non-Euclidean spaces, such as unitary, orthogonal or SPD matrices \citep{Arjovsky2016unitary,lezcanocasado2019trivializations,huang2016riemanniannetworkspdmatrix}.
This is the case of OFT \citep{qiu2023controlling}, which multiplies each pretrained matrix by a learned block diagonal orthogonal transformation instead of adding a displacement, a multiplicative parametrization that places the finetunes on a curved space.
\citet{po2024orthogonaladaptationmodularcustomization} show that constraining the weight changes of different concepts to be orthogonal improves their mergeability.
Geodesic interpolation is the simplest merging operation in this setting \citep{raghavan2021solvinghybridmachinelearning, deng2025chipaligninstructionalignmentlarge}.
Important contributions come from Riemannian federated learning, with works such as 
\citet{li2022federatedlearningriemannianmanifolds, huang2025riemannianfederatedlearningaveraging},
which aggregate manifold-valued updates across clients for each step of training, as opposed to our framework.
Our main baseline, OrthoMerge \citep{yang2026orthogonalmodelmerging}, merges finetuned orthogonal adapters directly by mapping each task rotation to the Lie algebra, giving skew symmetric matrices $\Omega_t$, and merges them into the rescaled average
$
\Omega_{\mathrm{merge}}
=
c\,\frac1T\sum_{t} \Omega_t
$,
with $c = (\sum_{t} \norm{\Omega_t}_F)/\| \sum_{t} \Omega_t \|_F$ and $R_{\mathrm{merge}}=\Exp_{I}(\Omega_{\mathrm{merge}})$.
The rescaling restores the norm lost to cancellation between task directions, but it follows from no objective, and our framework recovers the average without the rescaling factor as the flat weighting of its merge rule.
Finally, GeoMerge \citep{dasilva2026generalizinggeometrymodelmerging} casts merging as a Fréchet average of the finetunes computed by Riemannian gradient descent, rather than seeking a closed form merge\rev{13}{, and derives Fisher merging as a local quadratic surrogate of this objective under the Fisher--Rao distance.
For $\lambda=0$, our merges \eqref{eq:merge-hessian-main} and \eqref{eq:merge-hessian-anchor} minimize a surrogate of the same form, written in the tangent space $T_{\LLM}\mathcal M$.
EpiMer \citep{lu2026epimer} takes a Fréchet mean under an expected-Hessian metric, restricted to a low-rank subspace built from the top singular vectors of the task vectors.
Its metric is induced by the task losses on the Euclidean parameter space, with straight paths and curvature evaluated at each finetune, so for Euclidean weights and the full space its closed form coincides with \eqref{eq:merge-hessian-main} at $\lambda=0$, whereas our parameter space is itself curved and the merge is formed in $T_{\LLM}\mathcal M$.}
\rev{9}{EpiMer bounds the weighted excess loss of the merge by a subspace Fréchet variance, a residual energy and a cubic Taylor remainder, whereas we expand the transported gradient mismatch \eqref{eq:grad-diff} between the stationarity conditions of \eqref{eq:finetune} and \eqref{eq:merge-obj}, with an $O(\rho^2)$ remainder that includes the holonomy of $\mathrm{SO}(n)$.}
\rev{13}{Neither work treats adapters constrained to $\mathrm{SO}(n)$.}

%% file: inputs/method.tex
In Appendix~\ref{appendix:preliminaries:riemannian_geometry} we provide an overview of the Riemannian geometry and introduce notation used in this section.
Appendix~\ref{appendix:son_oft} describes the special orthogonal group $\mathrm{SO}(n)$ and how the weight manifold is defined for the case of Orthogonal Finetuning.

\subsection{Setting: Model merging in a Riemannian Manifold.}\label{sec:method:main_method:merging_setup}
Suppose $\mathcal{M}$ is a connected smooth matrix manifold and assume throughout that all points under consideration lie in a convex normal neighborhood of $\theta_{\mathrm{LLM}}$.

\begin{figure}[h]
    \centering
    \includegraphics[width=0.5\linewidth]{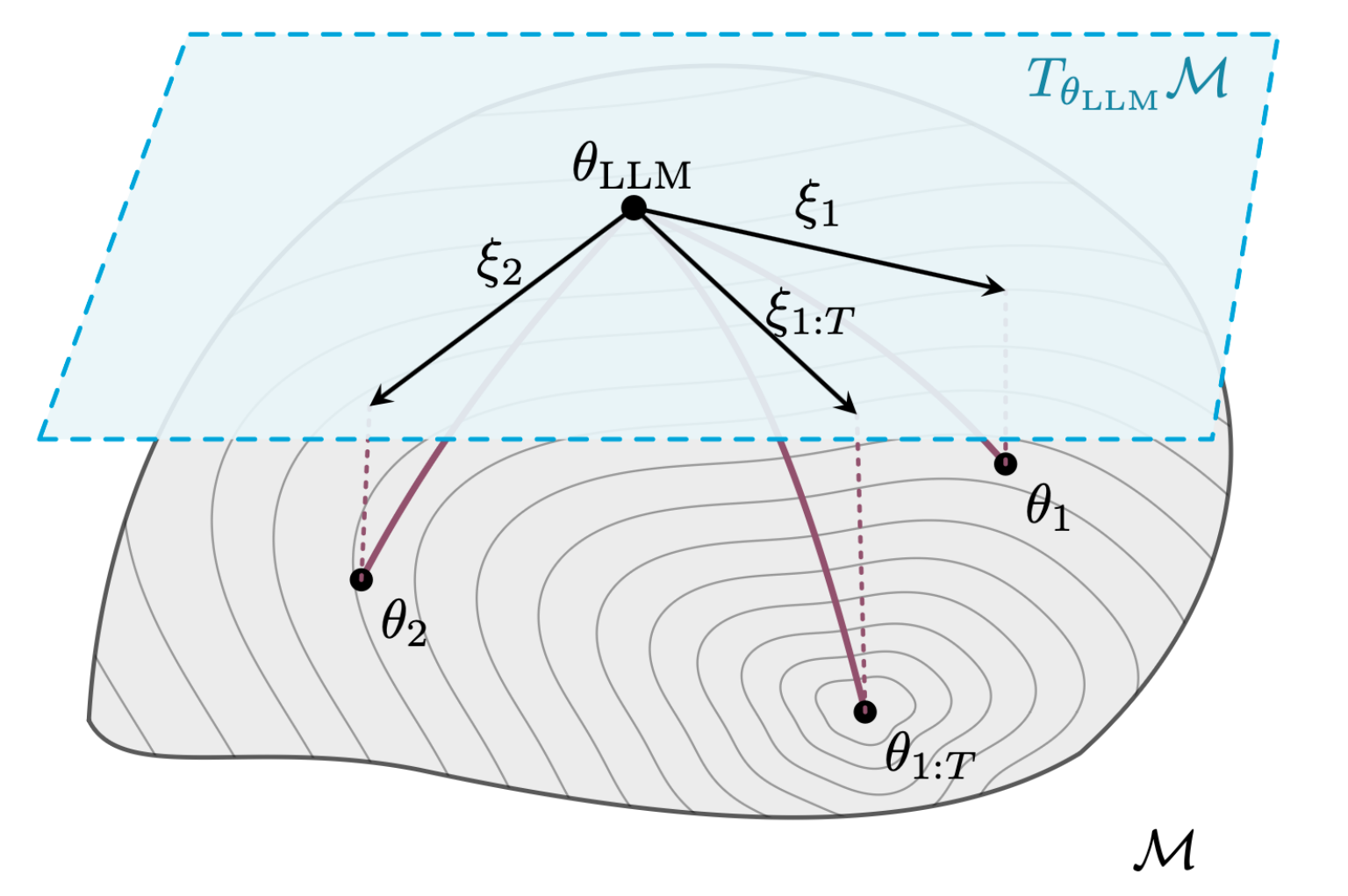}
    \caption{
    Task arithmetic is formulated at the anchor $\theta_{\mathrm{LLM}}$. Each finetuned model
    $\theta_t$ is represented by the task vector
    $\xi_t=\Log_{\theta_{\mathrm{LLM}}}(\theta_t)\in T_{\theta_{\mathrm{LLM}}}\mathcal M$.
    The merged model $\theta_{1:T}$ is represented by
    $\xi_{1:T}=\Log_{\theta_{\mathrm{LLM}}}(\theta_{1:T})$. The merge then maps back by
    $\theta_{1:T}=\Exp_{\theta_{\mathrm{LLM}}}(\xi_{1:T})$.
    }
    \label{fig:riemannian-task-merge}
\end{figure}

For task $t$, let $p_t(x)$ denote the data distribution of task $t$ and let $p_\theta$ denote the predictive distribution induced by the weights $\theta\in\mathcal M$.
We define the \emph{task loss} as the smooth real-valued function $\bar\ell_t : \mathcal M \to \mathbb R$, $\bar\ell_t(\theta) := -\tfrac{1}{N}\sum_{i=1}^N \log p_\theta(x_i)$ with $x_i \overset{\mathrm{iid}}{\sim} p_t(x)$. Being scalar-valued on $\mathcal M$, $\bar\ell_t$ admits at every $\theta\in\mathcal M$ a well-defined Riemannian gradient $\grad\bar\ell_t(\theta)\in T_\theta\mathcal M$ and, along a geodesic, a Riemannian Hessian $\Hess\bar\ell_t(\theta):T_\theta\mathcal M\to T_\theta\mathcal M$.

Having defined the loss, the finetuning objective can be defined as follows, including a regularization term to control for the level of divergence from the pretrained model.
Generalizing the setting presented in \cite{daheim2024modelmerginggradientmatching} for a general geometry, suppose we have a pretrained model with weights $\theta_{\mathrm{LLM}} \in \mathcal{M}$.
We then perform $T \in \mathbb{N}$ finetunes from these pretrained weights via the following minimization problem to obtain $\theta_t \in \mathcal{M}$,
\begin{equation}\label{eq:finetune}
\theta_t
=
\arg\min_{\theta\in\mathcal M}
\bar\ell_t(\theta)
+
\frac{\lambda}{2}d^2(\theta,\theta_{\mathrm{LLM}})
\qquad \forall t\in\{1,\dots,T\}.
\end{equation}
The aim is to merge the finetuned models $\theta_t$.
To this end, we define the merge objective
\begin{equation}\label{eq:merge-obj}
\theta_{1:T}
=
\arg\min_{\theta\in\mathcal M}
\sum_{t=1}^T \alpha_t \bar\ell_t(\theta)
+
\frac{\lambda}{2}d^2(\theta,\theta_{\mathrm{LLM}}),
\end{equation}
where the coefficients $\alpha_t \in \mathbb{R}$ weight this objective toward the different finetunes.

We now generalize the notion of Euclidean task vectors to the Riemannian setting.
A similar generalization has already appeared in Riemannian Federated learning literature \citep{li2022federatedlearningriemannianmanifolds, huang2025riemannianfederatedlearningaveraging} and recently in model merging literature \citep{yang2026orthogonalmodelmerging}\rev{21}{, and the underlying $\Log$, tangent space, $\Exp$ pipeline is standard for SPD data \citep{barachant2012multiclass}}.
We denote \textit{tangent space task vectors} for the generalization of task vectors to a Riemannian parameter manifold.
\begin{definition}
\label{def:tangent_task_vectors}
We denote \emph{tangent space task vectors} for the representation of task vectors in the tangent space of $\theta_{\text{LLM}}$, that is,
$
\xi_t := \Log_{\theta_{\mathrm{LLM}}}(\theta_t)
\text{ and }
\xi_{1:T} := \Log_{\theta_{\mathrm{LLM}}}(\theta_{1:T})
\text{ for } t = 1, \hdots, T.
$
\end{definition}

Most of the Euclidean model merging methods can be straightforwardly generalized to the Riemannian setting by considering tangent space task vectors.
Under this perspective, the work by \citet{yang2026orthogonalmodelmerging} becomes a straightforward generalization of task arithmetic \citep{ilharco2023editing}, see related work Section~\ref{sec:related_work}.
Figure~\ref{fig:riemannian-task-merge} depicts the tangent space task vectors given by Definition~\ref{def:tangent_task_vectors}.

\subsection{Deriving a closed-form merge}\label{sec:method:main_method:closed_form_merge}
In Appendix~\ref{appendix:closed_form_merge} we provide the full derivation and proofs for the theory presented in this section.
We now generalize the steps of \citet{daheim2024modelmerginggradientmatching} to account for a general geometry of the weights.
Differentiating objective \eqref{eq:finetune} we obtain $\grad_\theta\bigl(\tfrac{1}{2}d^2(\theta,\theta_{\mathrm{LLM}})\bigr)=-\Log_\theta(\theta_{\mathrm{LLM}})$
and differentiating \eqref{eq:merge-obj} gives $\sum_{t=1}^T \alpha_t\,\grad \bar\ell_t(\theta_{1:T})=\lambda\,\Log_{\theta_{1:T}}(\theta_{\mathrm{LLM}})$.

We now parallel transport the right-hand side of the stationary conditions of \eqref{eq:finetune} and \eqref{eq:merge-obj} along $\theta_t\to\theta_{\mathrm{LLM}}$ and $\theta_{1:T}\to\theta_{\mathrm{LLM}}$, respectively.
Moreover, subtracting $\sum_{t=1}^T \alpha_t$ times the former from the latter we arrive at
\begin{equation}
\label{eq:exact-mismatch-main}
\resizebox{\textwidth}{!}{$
\lambda\Bigl(
\Log_{\theta_{\mathrm{LLM}}}(\theta_{1:T})
-
\sum_{t=1}^T \alpha_t\,\Log_{\theta_{\mathrm{LLM}}}(\theta_t)
\Bigr)
=
-\sum_{t=1}^T \alpha_t
\Bigl[
\mathcal P_{\theta_{1:T}\to\theta_{\mathrm{LLM}}}\grad \bar\ell_t(\theta_{1:T})
-
\mathcal P_{\theta_t\to\theta_{\mathrm{LLM}}}\grad \bar\ell_t(\theta_t)
\Bigr].
$}
\end{equation}
Equation~\eqref{eq:exact-mismatch-main} states that the difference in tangent space task vectors can be expressed as the difference in the transported gradients of the losses.
This equation is exact, but it is not yet a recipe for computing the merged model.
Its right-hand side still evaluates the task gradients \(\grad\bar\ell_t\) at the merged point \(\theta_{1:T}\), which is precisely the quantity we are trying to solve for.
The goal of what follows is therefore to develop the right-hand side of \eqref{eq:exact-mismatch-main} into quantities that are available at the finetuned checkpoints \(\theta_t\), so that the implicit condition becomes an explicit, closed-form expression for \(\theta_{1:T}\).
We present two ways, based on expanding the parallel gradients around the finetuned or pretrained models.

\subsubsection{\texorpdfstring{Expansion around the finetuned models}{Expansion around the finetuned models}}\label{sec:method:closed_form_formula:finetuned}
We first expand each task gradient around its own finetuned checkpoint $\theta_t$, which yields a merge weighted by the curvature of each finetune at the cost of a holonomy correction.

\begin{restatable}{lemma}{covtaylorbroken}\label{lemma:covariant_taylor_broken}
\proofin{appendix:closed_form_merge}
Defining
$\eta_t := \Log_{\theta_t}(\theta_{1:T})$ and
$\nu := \max_{1\le t\le T}\norm{\eta_t}_{\theta_t}$ and
$\Hess\bar\ell_t(\theta_t)[\eta_t]
=
\nabla_{\eta_t}\grad\bar\ell_t(\theta_t)$.
The covariant Taylor expansion around $\theta_t$ is
\begin{equation*}
\mathcal P_{\theta_t\to\theta_{\mathrm{LLM}}}
\circ
\mathcal P_{\theta_{1:T}\to\theta_t}\,\grad\bar\ell_t(\theta_{1:T})
=
\mathcal P_{\theta_t\to\theta_{\mathrm{LLM}}}\,\grad\bar\ell_t(\theta_t)
+
\mathcal P_{\theta_t\to\theta_{\mathrm{LLM}}}
\Hess\bar\ell_t(\theta_t)[\eta_t]
+
O\!\bigl(\nu^2\bigr).
\end{equation*}
\end{restatable}

\noindent
However, the left-hand side of Lemma~\ref{lemma:covariant_taylor_broken} uses the two-leg broken path $\theta_{1:T}\to\theta_t\to\theta_{\mathrm{LLM}}$, whereas Equation~\eqref{eq:exact-mismatch-main} requires the direct transport $\theta_{1:T}\to\theta_{\mathrm{LLM}}$.
To match Lemma~\ref{lemma:covariant_taylor_broken} to Equation~\eqref{eq:exact-mismatch-main} we therefore need to quantify the discrepancy between the two-leg and the direct transport, which is precisely the holonomy of the geodesic triangle.
We denote by $\mathcal U$ the convex normal neighborhood containing $\theta_{\mathrm{LLM}},\theta_t,\theta_{1:T}$, by $\Lambda(\triangle_{\xi_t,\xi_{1:T}})$ the holonomy of the geodesic triangle $\theta_{\mathrm{LLM}}\to\theta_t\to\theta_{1:T}\to\theta_{\mathrm{LLM}}$, by $R(\,\cdot\,,X,Y)=R(X,Y)(\cdot)$ the Riemann curvature endomorphism, and by $\lVert R\rVert_\infty$ its supremum norm over $\mathcal U$.
Proposition~\ref{prop:triangle_holonomy} shows that $\Lambda(\triangle_{\xi_t,\xi_{1:T}})=I+\tfrac12 R(\,\cdot\,,\xi_{1:T},\xi_t)+O(\lVert(\xi_t,\xi_{1:T})\rVert^3)$, from which the following bound follows.

\begin{restatable}{lemma}{holonomybound}\label{lemma:holonomy-bound}
\proofin{appendix:closed_form_merge}
The leading-order discrepancy between direct transport and two-leg transport is given by the curvature endomorphism evaluated on the two vectors $\xi_t$ and $\xi_{1:T}$.
\begin{equation}\label{eq:transport-diff-expanded}
  \mathcal{P}_{\theta_{1:T}\to\theta_{\mathrm{LLM}}}
  -
  \mathcal{P}_{\theta_t\to\theta_{\mathrm{LLM}}}
  \circ\mathcal{P}_{\theta_{1:T}\to\theta_t}
  \;=\;
  \tfrac{1}{2}\,
  R(\,\cdot\,,\xi_{1:T},\xi_t)
  \circ
  \mathcal{P}_{\theta_{1:T}\to\theta_{\mathrm{LLM}}}
  \;+\;
  O\!\bigl(\|(\xi_t,\xi_{1:T})\|^3\bigr).
\end{equation}
Furthermore, assume that the curvature tensor is uniformly bounded on the convex normal neighborhood containing the geodesic triangle and defining $C_R := \tfrac{1}{2}\,\lVert R\rVert_\infty$,
\begin{equation}
\bigl\lVert
\mathcal{P}_{\theta_{1:T}\to\theta_{\mathrm{LLM}}}
-
\mathcal{P}_{\theta_t\to\theta_{\mathrm{LLM}}}
\circ\mathcal{P}_{\theta_{1:T}\to\theta_t}
\bigr\rVert_{\mathrm{op}}
\;\le\;
C_R\,\lVert\xi_t\rVert\,\lVert\xi_{1:T}\rVert
\;+\;
O\!\bigl(\|(\xi_t,\xi_{1:T})\|^3\bigr).
\end{equation}
\end{restatable}

\noindent
Combining Lemmas~\ref{lemma:covariant_taylor_broken} and~\ref{lemma:holonomy-bound} yields the transported gradient mismatch in Theorem \ref{thm:fix_broken_leg_transport}.

\begin{restatable}{theorem}{fixbrokenleg}\label{thm:fix_broken_leg_transport}
\proofin{appendix:closed_form_merge}
Assume that $\grad\bar\ell_t$ and $\Hess\bar\ell_t$ are uniformly bounded on the convex normal neighborhood $\mathcal{U}$, i.e., there exist constants $C_G,C_H<\infty$ such that $\|\grad\bar\ell_t(\theta)\|\le C_G$ and $\|\Hess\bar\ell_t(\theta)\|_{\mathrm{op}}\le C_H$ for all $\theta\in \mathcal{U}$. Denote
$
\widetilde{H}_t
:=
\mathcal P_{\theta_t\to\theta_{\mathrm{LLM}}}
\circ\, \Hess\bar\ell_t(\theta_t)
\circ\, \mathcal P_{\theta_{\mathrm{LLM}}\to\theta_t}
$.
Then
\begin{equation}\label{eq:grad-diff}
\mathcal P_{\theta_{1:T}\to\theta_{\mathrm{LLM}}}\,\grad\bar\ell_t(\theta_{1:T})
-
\mathcal P_{\theta_t\to\theta_{\mathrm{LLM}}}\,\grad\bar\ell_t(\theta_t)
=
\widetilde{H}_t\bigl[\xi_{1:T}-\xi_t\bigr]
+
O\!\bigl(\|(\xi_t,\xi_{1:T})\|^2\bigr).
\end{equation}
\end{restatable}

Combining Equation~\eqref{eq:exact-mismatch-main} with Theorem~\ref{thm:fix_broken_leg_transport} and writing
$\rho := \max_{1\le t\le T}\lVert(\xi_t,\xi_{1:T})\rVert$ for the largest displacement scale, so that the remainder no longer carries a finetune index $t$, gives,
$
\lambda\bigl(\xi_{1:T} - \sum_{t=1}^T \alpha_t\,\xi_t\bigr)
=
-\sum_{t=1}^T \alpha_t\,\widetilde{H}_t\bigl[\xi_{1:T}-\xi_t\bigr]
+ O\bigl(\rho^2\bigr).
$
Collecting terms in \(\xi_{1:T}\),
$
\bigl(\lambda I + \sum_{t=1}^T \alpha_t\,\widetilde{H}_t\bigr)\bigl[\xi_{1:T}\bigr]
=
\sum_{t=1}^T \alpha_t\bigl(\lambda I + \widetilde{H}_t\bigr)\bigl[\xi_t\bigr]
+ O\bigl(\rho^2\bigr).
$
Neglecting the $O(\rho^2)$ remainder yields the first-order approximation
$
\hat\xi_{1:T}
=
\bigl(\lambda I + \sum_{t=1}^T \alpha_t\,\widetilde{H}_t\bigr)^{-1}
\sum_{t=1}^T \alpha_t\bigl(\lambda I + \widetilde{H}_t\bigr)\bigl[\xi_t\bigr].
$
Therefore,
\begin{equation}\label{eq:merge-hessian-main}
\tcboxmath[ colback=cyan!15!white, colframe=cyan!15!white, opacityback=0.2, opacityframe=0.45, boxrule=0.4pt, arc=2pt, left=4pt, right=2pt, top=2pt, bottom=2pt ]{
    \hat\theta_{1:T}
    =
    \Exp_{\theta_{\mathrm{LLM}}}\!\left[
    \Bigl(\lambda I + \sum_{t=1}^T \alpha_t\,\widetilde{H}_t\Bigr)^{-1}
    \sum_{t=1}^T \alpha_t\bigl(\lambda I + \widetilde{H}_t\bigr)\bigl[
    \Log_{\theta_{\mathrm{LLM}}}(\theta_t)\bigr]
    \right].
}
\end{equation}
Equation~\eqref{eq:merge-hessian-main} gives a closed form merge approximation that, given $T$ finetuned models, yields a merging rule sensitive to the transported loss curvature of the tasks.

Working directly with the Riemannian Hessian $\mathrm{Hess}\,\bar\ell_t(\theta_t)$ in \eqref{eq:merge-hessian-main} is undesirable because it requires second-order derivatives of the loss, which are expensive to form and store for large models.
Second, under a diagonal approximation of the Hessian some task weights can be negative. This is especially likely for $\lambda=0$, which we use for our experiments.
The Fisher information matrix resolves the latter concern and makes a cheap \textit{diagonal} approximation viable (Appendix~\ref{appendix:fim_approximations}).
\rev{15}{For the next-token log-likelihood, Bartlett's second identity gives $\mathcal I_t(\theta)=-\mathbb E_{x\sim p_\theta}[\nabla^2\log p_\theta(x)]$, so the Fisher equals the expected Hessian whenever the model distribution matches the task distribution (Appendix~\ref{sec:method:main_method:replacing_hessian_fim}).
We use the empirical Fisher, which evaluates the same squared gradients on task data.
It is cheaper to compute, but it need not approximate the Hessian away from this regime \citep{kunstner2019limitations}, hence we treat it as a practical task curvature proxy.}
Denote
$
\widetilde{\mathcal I}_t
:=
\mathcal P_{\theta_t\to\theta_{\mathrm{LLM}}}
\circ\,\mathcal I_t(\theta_t)
\circ\,\mathcal P_{\theta_{\mathrm{LLM}}\to\theta_t}.
$
Substituting \(\widetilde{\mathcal I}_t\) for \(\widetilde{H}_t\) in \eqref{eq:merge-hessian-main} gives the Fisher variant directly.
In all experiments $\mathcal I_t(\theta_t)$ is estimated by its empirical diagonal.

In practice, to compute the FIMs we keep the pretrained weights frozen, initialize the OFT parameters with their finetuned coordinates, and average squared per-sample log-likelihood gradients computed by backpropagating through the exponential map in the pretrained tangent space. Appendix~\ref{appendix:fim_computation:practical} details this procedure, and analyzes alternative ways of computing the matrices.

\subsubsection{Expansion around the pretrained model}\label{sec:method:closed_form_formula:anchor}
The holonomy correction of Section~\ref{sec:method:closed_form_formula:finetuned} arises only because each gradient is expanded around its own finetuned checkpoint $\theta_t$, which forces the broken path $\theta_{1:T}\to\theta_t\to\theta_{\mathrm{LLM}}$.
From Equation~\eqref{eq:exact-mismatch-main} we can instead apply the covariant Taylor expansion used in Lemma~\ref{lemma:covariant_taylor_broken} twice, both times based at $\theta_{\mathrm{LLM}}$.
Denote the Hessian at the pretrained model by $H_t^{\mathrm{LLM}}:=\Hess\bar\ell_t(\theta_{\mathrm{LLM}})$.
\chg{Let $\gamma_{1:T}$ and $\gamma_t$ denote the geodesics from $\theta_{\mathrm{LLM}}$ to $\theta_{1:T}$ and to $\theta_t$, respectively.}
Along $\gamma_{1:T}$ it gives
\begin{equation}\label{eq:anchor-exp}
\mathcal P_{\theta_{1:T}\to\theta_{\mathrm{LLM}}}\grad\bar\ell_t(\theta_{1:T})
=
\grad\bar\ell_t(\theta_{\mathrm{LLM}})+H_t^{\mathrm{LLM}}[\xi_{1:T}]+O(\|\xi_{1:T}\|^2),
\end{equation}
and along $\gamma_t$ it gives
\begin{equation}\label{eq:anchor-exp-t}
\mathcal P_{\theta_t\to\theta_{\mathrm{LLM}}}\grad\bar\ell_t(\theta_t)
=
\grad\bar\ell_t(\theta_{\mathrm{LLM}})+H_t^{\mathrm{LLM}}[\xi_t]+O(\|\xi_t\|^2)\chg{.}
\end{equation}
Subtracting \eqref{eq:anchor-exp-t} from \eqref{eq:anchor-exp} cancels the pretrained gradients and gives
\begin{equation}\label{eq:anchor-grad-diff}
\mathcal P_{\theta_{1:T}\to\theta_{\mathrm{LLM}}}\grad\bar\ell_t(\theta_{1:T})
-
\mathcal P_{\theta_t\to\theta_{\mathrm{LLM}}}\grad\bar\ell_t(\theta_t)
=
H_t^{\mathrm{LLM}}\bigl[\xi_{1:T}-\xi_t\bigr]
+
O\!\bigl(\|(\xi_t,\xi_{1:T})\|^2\bigr).
\end{equation}
The quadratic remainder is uniform in $t$ when the third covariant derivatives of the task losses are uniformly bounded on $\mathcal U$, with its full derivation given in Theorem~\ref{thm:anchor_grad_mismatch} in Appendix~\ref{appendix:anchor}.
This is the analogue of Theorem~\ref{thm:fix_broken_leg_transport} with the transported Hessian $\widetilde H_t$ replaced by the Hessian at the anchor $H_t^{\mathrm{LLM}}$, which already acts on $T_{\theta_{\mathrm{LLM}}}\mathcal M$ and therefore requires no parallel transport.
One of the benefits of this expansion is that neither the holonomy bound of Lemma~\ref{lemma:holonomy-bound} nor the first-order approximation of $\eta_t$ is needed, and the remainder is of the same order $O(\rho^2)$, where recall that $\rho = \max_{1\le t\le T}\lVert(\xi_t,\xi_{1:T})\rVert$.
Substituting \eqref{eq:anchor-grad-diff} into Equation~\eqref{eq:exact-mismatch-main} gives
\begin{equation}\label{eq:anchor-pre-collect}
\lambda\Bigl(\xi_{1:T} - \sum_{t=1}^T \alpha_t\,\xi_t\Bigr)
=
-\sum_{t=1}^T \alpha_t\,H_t^{\mathrm{LLM}}\bigl[\xi_{1:T}-\xi_t\bigr]
+ O\!\bigl(\rho^2\bigr),
\end{equation}
and collecting terms in $\xi_{1:T}$ and neglecting the $O(\rho^2)$ remainder yields the merge
\begin{equation}\label{eq:merge-hessian-anchor}
\tcboxmath[ colback=cyan!15!white, colframe=cyan!15!white, opacityback=0.2, opacityframe=0.45, boxrule=0.4pt, arc=2pt, left=4pt, right=2pt, top=2pt, bottom=2pt ]{
    \hat\theta_{1:T}
    =
    \Exp_{\theta_{\mathrm{LLM}}}\!\Biggl[
    \Bigl(\lambda I + \sum_{t=1}^T \alpha_t\,H_t^{\mathrm{LLM}}\Bigr)^{-1}
    \sum_{t=1}^T \alpha_t\bigl(\lambda I + H_t^{\mathrm{LLM}}\bigr)\bigl[
    \Log_{\theta_{\mathrm{LLM}}}(\theta_t)\bigr]
    \Biggr].
}
\end{equation}

Equation~\eqref{eq:merge-hessian-anchor} has the same structure as Equation~\eqref{eq:merge-hessian-main}, but every curvature term is evaluated at the shared anchor $\theta_{\mathrm{LLM}}$, so no transport of the Hessian is required.
Replacing $H_t^{\mathrm{LLM}}$ by the Fisher information $\mathcal I_t(\theta_{\mathrm{LLM}})$ gives the corresponding Fisher variant.
Even though this replacement is not supported by Bartlett's identity, we see that the pretrained model is in the same basin as the finetuned, see interpolation curves of Figures~\ref{fig:loss_landscape_interpolation} and~\ref{fig:loss_landscape_interpolation_llama} in Appendix~\ref{appendix:exp:assumptions:lmc}.
Even if not fully converged, it already has some task capabilities.
Moreover, the Fisher estimate is still useful since it encodes how sensitive the pretrained model was to different directions, right before starting finetuning.
\rev{17}{The merge at $\theta_t$ uses Algorithm~\ref{alg:fisher_pullback}, which differentiates through $\Exp_{\LLM}$ at the finetuned task vector $\xi_t$.
For the merge at $\LLM$, we instead estimate $\mathcal I_t(\LLM)$ at $\xi=0$, so the likelihood is evaluated at $\LLM$ (Algorithm~\ref{alg:fisher_pretrained}). This estimator gives the diagonal Fisher merge at $\LLM$ of Table~\ref{tab:results} and the merge of Section~\ref{sec:exp:robustness}.}

\subsection{Fisher-weighted geodesics}\label{sec:method:fisher_geodesic}
Setting $T=2$, $\theta_{\mathrm{LLM}}=\theta_1$, $\lambda=0$ and $\alpha_2=1-\alpha_1=t\in[0,1]$ in the finetuned expansion (Section~\ref{sec:method:closed_form_formula:finetuned}) gives
$
\hat\theta_{1:2}(t)=\Exp_{\theta_1}\!\left[\bigl((1-t)\widetilde{\mathcal I}_1+t\widetilde{\mathcal I}_2\bigr)^{-1}t\,\widetilde{\mathcal I}_2\Log_{\theta_1}(\theta_2)\right].
$
As a sanity check, $\hat\theta_{1:2}(0)=\theta_1$ and $\hat\theta_{1:2}(1)=\theta_2$.
For equal Fishers it reduces to $\Exp_{\theta_1}[t\Log_{\theta_1}(\theta_2)]$.
The pretrained expansion (Section~\ref{sec:method:closed_form_formula:anchor}) also allows a geodesic anchored at $\theta_{\mathrm{LLM}}$.
We carry out experiments on \sdxl \citep{podell2024sdxl} following the style and concept merging use case proposed by OrthoFuse \citep{aliev2026orthofusetrainingfreeriemannianfusion}, which we use as a baseline, with the setup and results provided in Appendix~\ref{appendix:exp:diffusion}.

%% file: inputs/experiments.tex
In Appendix~\ref{appendix:experimental_setup} we provide the extended experimental setup and experimental details presented in this section.
Appendix~\ref{appendix:experiments} provides additional experiments on geodesic mode connectivity, and Appendix~\ref{appendix:exp:diffusion} presents experiments on Fisher-weighted geodesics for merging diffusion adapters for vision.
The diffusion experiments use \sdxl \citep{podell2024sdxl} and OrthoFuse \citep{aliev2026orthofusetrainingfreeriemannianfusion} as a baseline.

We finetune one OFT adapter per task on the \llama \citep{grattafiori2024llama3herdmodels} and \qwen \citep{qwen2025qwen25technicalreport} models, for twelve tasks covering question answering, summarization, translation, language modeling, mathematical reasoning and code generation.
We choose the tasks so the language models output complete and diverse phrases and sentences, instead of relying on classification-like tasks, which degenerate the generative output to a few tokens.
As a sanity check for the released models, Section~\ref{sec:exp:assumptions:cnn} checks that the finetuned models lie in a convex normal neighborhood.
Section~\ref{sec:exp:llm} presents the main experiment of task addition by merging the twelve finetunes to obtain a model with shared task capabilities.
In Section~\ref{sec:exp:robustness} we test the stability of our method as tasks are progressively added and in Section~\ref{sec:cost} we report the computational and memory cost of the merge.

\begin{figure}[t]
    \centering
    \includegraphics[width=0.85\linewidth]{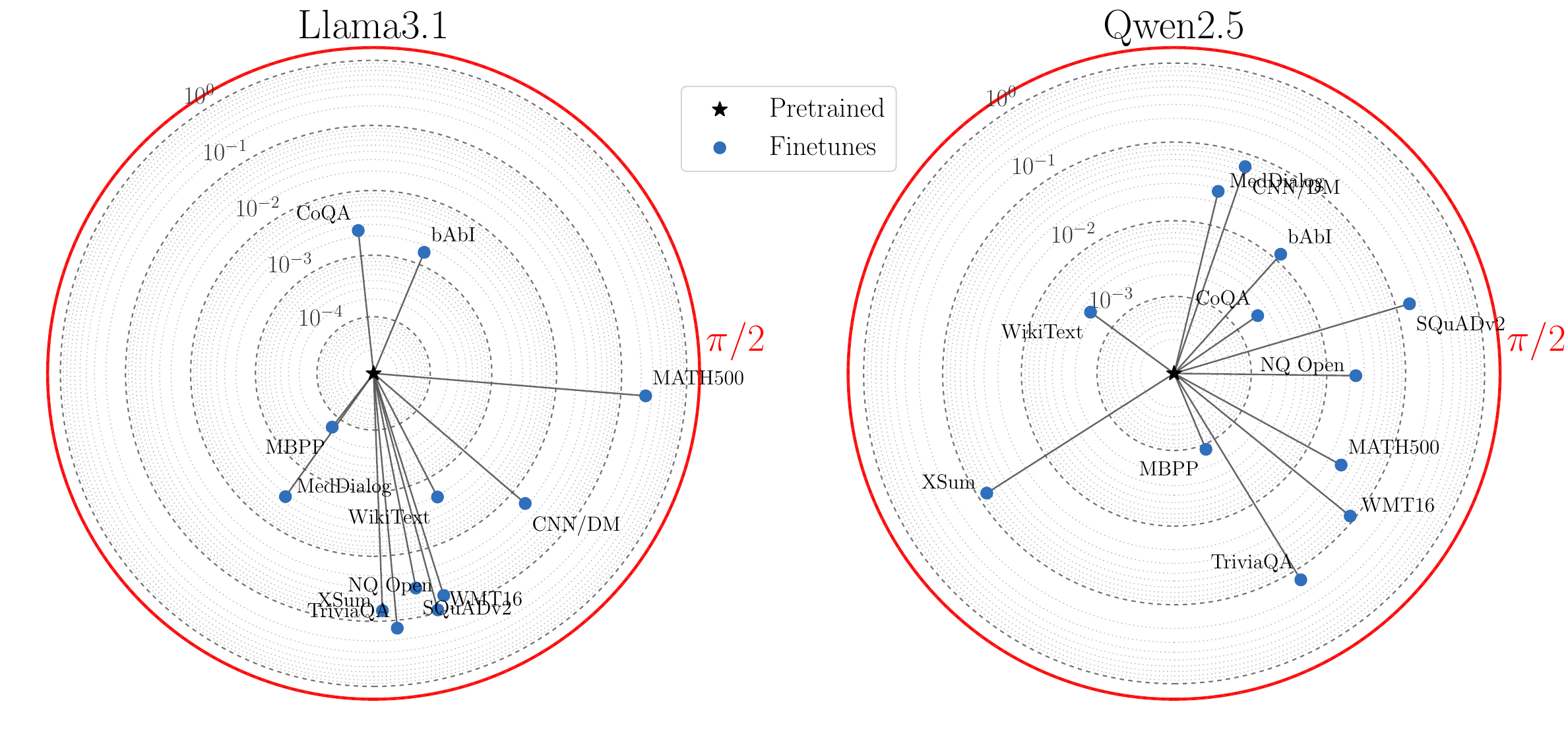}
    \caption{
    MDS visualization of task vectors with respect to the pretrained model (log scale).
    The MDS input is the elementwise maximum over all per-block pairwise geodesic distance matrices.
    }
    \label{fig:mds_combined}
\end{figure}

\subsection{\texorpdfstring{Convex normal neighborhood}{Convex normal neighborhood}}\label{sec:exp:assumptions}\label{sec:exp:assumptions:cnn}

Throughout Section~\ref{sec:method:main_method:merging_setup} we assumed that the pretrained and finetuned models live in a convex normal neighborhood $\mathcal{U}$.
Normal at $\theta_{\mathrm{LLM}}$ only defines $\Log_{\theta_{\mathrm{LLM}}}(\theta_t)$, i.e.\ pretrained-finetune pairs.
A \emph{convex} normal neighborhood is normal at each of its points, so it implies the former and defines $\Log_{\theta_s}(\theta_t)$ for every pair of finetunes $\theta_s$ and $\theta_t$.
In our derivation we have used these cross-finetunes geodesics, hence it is important to check whether this assumption actually holds for the rotations we obtain after finetuning.

The quantity that certifies the normal-neighborhood assumption is the injectivity radius.
Equipping $\mathrm{SO}(n)$ with the bi-invariant metric $\langle X, Y \rangle = \frac12 \operatorname{tr}(X^\top Y)$ on $\mathfrak{so}(n)$, one has $\operatorname{inj}(\mathrm{SO}(n))$
$=\pi$, independently of $n$ \citep[Thm.~7.1]{stoye2026injectivity}.
Furthermore, by Whitehead's theorem \citep{whitehead1932convex, berger2012panoramic}, every point of a Riemannian manifold admits a convex neighborhood, and for $\mathrm{SO}(n)$ this convexity radius equals $\operatorname{inj}(\mathrm{SO}(n))/2 = \pi/2$~\citep{Krakowski_Huper_Manton_2008}.
Within such a ball any two points are joined by a unique minimizing geodesic contained in the ball, hence it is normal at each of its points, $\theta_{\mathrm{LLM}}$ included.
Since geodesics in a Riemannian product act component-wise, if each $\mathcal{U}_i \subseteq \mathcal{M}_i$ is convex then $\prod_i \mathcal{U}_i$ is convex in $\mathcal{M}$.
It therefore suffices to show that all finetuned and pretrained block-matrices lie within $\pi/2$ of the pretrained block-matrices.

\paragraph{Experimental Setup.}

For each pair of models $s$ and $t$, we compute the geodesic distance between their corresponding OFT rotations in every block and retain the largest distance.
This gives a pairwise distance matrix over the twelve finetunes and the pretrained model, whose rotations are all identity matrices.
We visualize these distances in two dimensions using Multidimensional Scaling (MDS) \citep{Torgerson1952}, which approximately preserves the pairwise distances, and we translate the coordinates so that the pretrained model lies at the origin.

\vspace{-0.7em}
\paragraph{Results.}
Figure~\ref{fig:mds_combined} shows that the observed maximum block distances lie below $0.2$ units, i.e., more than an order of magnitude below the injectivity radius, and in fact well within a convex ball of radius $\pi/2$.
Since this holds for the worst block, it holds for every block simultaneously.
The pretrained model, all finetuned adapters, and their merges therefore lie in a common normal neighborhood, so that $\Log_{\theta_1}(\theta_2)$ is well defined for any pair of models $\theta_1, \theta_2$ considered in this work, the minimizing geodesic between them is unique, and Riemannian normal coordinates are valid.
This empirically confirms the premise underlying the geodesic-merging construction of Section~\ref{sec:method:main_method:merging_setup}.

\vspace{-0.6em} %
\subsection{Task addition}\label{sec:exp:llm}
Obtaining a model that learned all $T$ tasks by joint retraining requires simultaneous access to every task dataset and roughly $T$ times the compute of a single finetune.
The merge derived in Section~\ref{sec:method:main_method:closed_form_merge} instead combines the tangent vectors $\xi_t=\Log_{\theta_{\mathrm{LLM}}}(\theta_t)$ that are already available once every finetune is complete, at the cost of one closed form combination rather than an additional training run.
The first question to ask is therefore whether the resulting model is actually competitive with each individual finetune and with existing methods that solve the same problem.

\vspace{-0.6em} %
\paragraph{Experimental setup.}
We carry out this experiment on the finetuned OFT adapters of both \llama and \chg{\qwen\unskip}, against the recent Riemannian baseline OrthoMerge \citep{yang2026orthogonalmodelmerging} and four further tangent space baselines.
For each backbone we merge the tangent vectors $\xi_t=\Log_{\theta_{\mathrm{LLM}}}(\theta_t)$, $t=1,\ldots,12$, with the diagonal Fisher formula and with five baselines applied to the same tangent vectors, the Lie sum obtained by summing all task vectors, OrthoMerge \citep{yang2026orthogonalmodelmerging}, TIES \citep{yadav2023tiesmergingresolvinginterferencemerging}, TSVM \citep{gargiulo2025tasksingularvectors}, and Wudi merging \citep{cheng2025wudi}.
Note that Lie average (Lie sum / T) leads to worse performance due to task cancellation \citep{yang2026orthogonalmodelmerging}.
Every merged model, together with the individually finetuned models as a reference, is evaluated on the test split of all twelve datasets, giving the performance on the task and the evaluation loss on the split.
Note that the Lie sum method is an ablation of the diagonal Fisher method, since it corresponds to assuming an isotropic loss landscape, hence ablating Hessian/Fisher geometry, multiplying by $T$ to avoid task cancellation.
For all experiments we use $\lambda = 0$ and $\alpha_t=1 \, \forall t$.

\input{_tables/llm_results}

\vspace{-0.6em} %
\paragraph{Results and further analysis.}
Table~\ref{tab:results} displays the performance obtained for all methods and shows that the diagonal Fisher merge expanded around the pretrained model attains the best average performance among them all, with the finetuned expansion closely following in all tasks except for \texttt{bAbI}.
This task accounts for the largest gap between the two variants ($0.72$ versus $0.43$ on \llama\unskip; both reach $1.00$ on \qwen\unskip).
Figures~\ref{fig:loss_landscape_interpolation} and~\ref{fig:loss_landscape_interpolation_llama} show that it is both the worst-fitted task at the pretrained model (loss $9.57$ on \qwen and $9.54$ on \llama\unskip) and the best-fitted after finetuning ($0.05$ and $0.01$).
This is due to the task being synthetic and carrying an output format that must be learned, and the reported metric being exact match.
Consequently, $\widetilde{\mathcal I}_t$ almost vanishes at $\theta_t$, hence giving \chg{little} weight to \texttt{bAbI} task in the merge.
In turn, at $\LLM$ the Fisher is a worse estimate of the Hessian, but it is aware of the high loss incurred by the pretrained not knowing the required output format.
At the end, the merged model is expressed in the tangent space of the pretrained model, hence retaining information in the pretrained model is beneficial.
Note that this setting is reasonable and can be seen in the real world, since many applications rely on LLMs outputting text in a structured format.
With regard to the other tasks, we notice that both methods follow each other closely, and that both backbones show a similar behavior.

Because the Fisher approximation is diagonal, the merge acts on each task vector dimension independently, hence each parameter is settled mainly by whichever task assigns it the most Fisher information.
When one task clearly dominates a parameter, the merge keeps that task's value there, no matter how many other tasks are merged alongside it.
Adding more tasks only changes a parameter if a new task cares about it just as strongly.
Finally, we note that the finetuned models commonly present less performance than the merges.
This effect might seem counterintuitive at first, since one would expect that the maximum performance can be obtained when training directly on the task dataset.
However, this is an already observed phenomenon, see \citet{yang2026orthogonalmodelmerging, matena2022mergingmodelsfisherweightedaveraging, lu2024twin}, and can be explained by the fact that tasks may have overlapping capabilities, allowing for performance enhancement among each other.
This transfer is visible in Figure~\ref{fig:subset-seeds-groups} (top right) in Appendix~\ref{appendix:experiments:subsets}, where the accuracy on the tasks not yet included in the merge tends to rise as more tasks are merged, for both methods and backbones.

\begin{figure}
    \centering
    \includegraphics[width=0.7\linewidth]{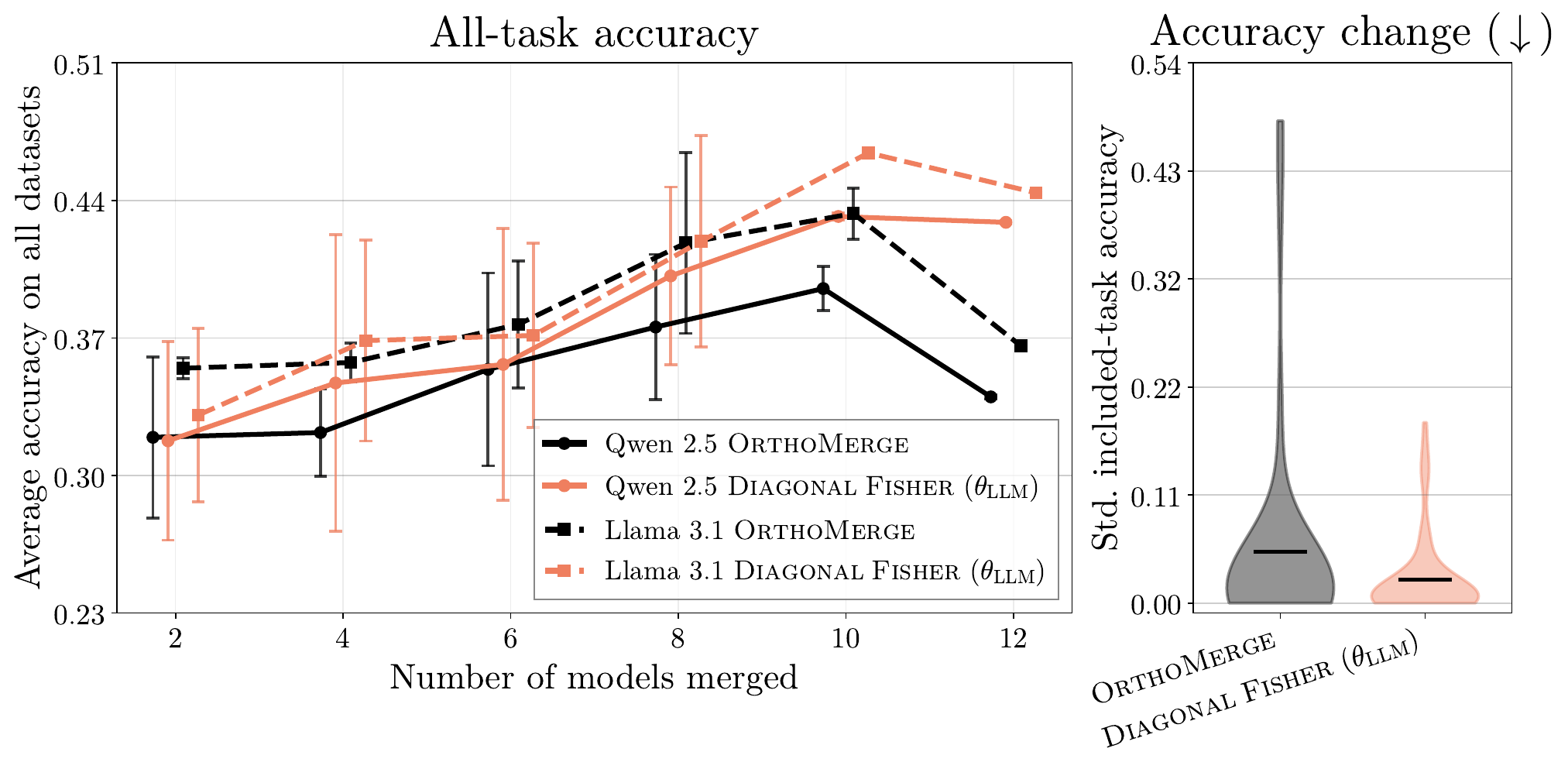}
    \vspace{-0.8em} %
    \caption{\protect\rev{22}{Robustness to the number of jointly merged tasks over three random task orders. Left, mean and std of accuracy on all tasks. Right, distribution over the included tasks of the standard deviation of each task's accuracy across the merges that contain it (lower is more stable).}}
    \label{fig:subset-robustness}
    \vspace{-0.6em} %
\end{figure}

\subsection{Robustness of the Fisher method}\label{sec:exp:robustness}
A merging rule should not allow for great change when adding or removing one single task.
High sensitivity is problematic in practice because it limits the generalization of a method to diverse scenarios.
The following experiment therefore aims to test the robustness of the merging method to such changes in additive task composition.

\vspace{-0.6em} %
\paragraph{Experimental Setup.}
We merge nested subsets of tasks $S_2\subset S_4\subset\cdots\subset S_{12}=\{1,\ldots,12\}$ of increasing size and compare the diagonal Fisher merge centered in the pretrained, given the better results from Table~\ref{tab:results}, against OrthoMerge as the subset grows.
The subsets are built by adding two tasks at a time following three random orders of the twelve tasks, and every result is reported as the mean and standard deviation over these three orders.
We then evaluate the merge of each subset on all tasks to have a fixed evaluation set across the different seeds defined by the random permutations of the task.
In Appendix~\ref{appendix:experiments:subsets} we present disaggregated results for the individual tasks and the different merged subsets.

\vspace{-0.6em} %
\paragraph{Results.}
Figure~\ref{fig:subset-robustness} (left) reports the average accuracy over all twelve tasks of the merged models as the number of merged tasks grows.
Both methods improve steadily up to ten tasks and remain comparable up to eight tasks, where the variability across orders exceeds the gap between them.
OrthoMerge suffers a pronounced drop in accuracy for both \llama and \textit{Qwen~2.5~3B}, losing roughly six to seven accuracy points from ten to twelve tasks, whereas the diagonal Fisher merge preserves its accuracy and ends about eight to nine points above OrthoMerge on the full set of twelve tasks.
The per-dataset curves in Appendix~\ref{appendix:experiments:subsets} show that the drop of OrthoMerge concentrates in a few tasks, mainly \texttt{bAbI}, \texttt{CoQA} and \texttt{SQuADv2}, which the diagonal Fisher merge retains.
The error bars are bigger for the Fisher merge because these compare variability across subsets coming from different permutations (seeds) and since the task with the largest Fisher value dominates each coordinate, the merge is very dependent on which tasks are in $S_k$.

Figure~\ref{fig:subset-robustness} (right) measures how much a task's accuracy changes once it is in the merge.
For each task, we take the standard deviation of its accuracy over all merges that contain it, so low values imply stability in the evaluation metric once the task has been added.
The diagonal Fisher merge keeps these deviations near zero, with a lower mean, while in OrthoMerge adding tasks changes the accuracy of already merged tasks more.
Note that the error bars on the left come instead from comparing across subsets coming from different task permutations, while the right compares subsets coming from the same permutation.
In summary, diagonal Fisher weights task contributions consistently as tasks are added, while OrthoMerge weights all tasks equally, allowing new additions to induce large changes in the resulting merged model.

%% file: _tables/llm_results.tex
\begin{table}
\centering
\vspace{-0.6em} %
\resizebox{\textwidth}{!}{%
\begin{tikzpicture}[remember picture]

\node[inner sep=0] (mytable) {%
\begin{tabular}{
l@{\hspace{5pt}\tabmark{c0}}
D{c1}
D{c2}
D{c3}
D{c4}
D{c5}
D{c6}
D{c7}
D{c8}
D{c9}
D{c10}
D{c11}
D{c12}
|D{c13}
}
\toprule

\multicolumn{14}{c}{\textit{Llama 3.1 8B}} \\
\midrule
Finetuned 
& 0.38 & 0.34 & 0.66 & 0.86 & 0.04 & 0.13 
& 0.19 & 0.19 & 1.00 & 0.15 & 0.49 & 0.19 & 0.38 \\
\midrule
Diagonal Fisher at $\LLM$ (Ours)
& 0.79 & 0.28 & \textbf{0.69} & 0.83
& \textbf{0.31} & \textbf{0.13} & 0.19 & 0.13
& \textbf{0.72} & \textbf{0.44} & 0.49 & 0.21
& \textbf{0.43} \\

Diagonal Fisher at $\theta_t$ (Ours)
& 0.80 & \textbf{0.32} & \textbf{0.69} & 0.83
& 0.30 & \textbf{0.13} & 0.19 & 0.13
& 0.43 & 0.40 & 0.49 & 0.20
& 0.41 \\

Lie sum ($\alpha=1$)
& \textbf{0.81} & 0.25 & \textbf{0.69} & 0.83
& 0.30 & \textbf{0.13} & 0.20 & 0.13
& 0.29 & 0.40 & 0.49 & 0.21 & 0.39 \\

OrthoMerge \citep{yang2026orthogonalmodelmerging}
& 0.65 & 0.26 & 0.61 & 0.86
& \textbf{0.31} & \textbf{0.13} & 0.20 & 0.14
& 0.20 & 0.26 & 0.48 & 0.21 & 0.36 \\

TIES \citep{yadav2023tiesmergingresolvinginterferencemerging}
& 0.75 & 0.26 & 0.64 & \textbf{0.87}
& 0.30 & 0.12 & \textbf{0.21} & \textbf{0.15}
& 0.58 & 0.25 & 0.46 & 0.22 & 0.40 \\

TSVM \citep{gargiulo2025tasksingularvectors}
& 0.78 & 0.27 & 0.65 & 0.82
& \textbf{0.31} & \textbf{0.13} & 0.20 & 0.14
& 0.67 & 0.41 & 0.48 & \textbf{0.23} & 0.42 \\

Wudi merging \citep{cheng2025wudi}
& 0.71 & 0.26 & 0.63 & 0.86
& \textbf{0.31} & \textbf{0.13} & 0.20 & 0.14
& 0.03 & 0.35 & \textbf{0.50} & 0.22 & 0.36 \\

\midrule
\multicolumn{14}{c}{\textit{Qwen 2.5 3B}} \\
\midrule
Finetuned
& 0.57 & 0.20 & 0.38 & 0.84 & 0.03 & 0.07
& 0.25 & 0.14 & 0.94 & 0.08 & 0.50 & 0.00 & 0.33 \\
\midrule

Diagonal Fisher at $\LLM$ (Ours)
& \textbf{0.80} & \textbf{0.20} & \textbf{0.51}
& \textbf{0.85} & \textbf{0.23} & 0.06
& 0.21 & 0.11 & \textbf{1.00} & \textbf{0.41}
& 0.54 & \textbf{0.27} & \textbf{0.43} \\

Diagonal Fisher at $\theta_t$ (Ours)
& 0.77 & \textbf{0.20} & 0.50
& \textbf{0.85} & 0.22 & 0.06
& 0.20 & 0.11 & \textbf{1.00} & \textbf{0.41}
& \textbf{0.55} & 0.21 & 0.42 \\

Lie sum ($\alpha=1$)
& 0.79 & 0.19 & 0.50 & \textbf{0.85}
& 0.22 & 0.06 & \textbf{0.22} & 0.12
& 0.70 & \textbf{0.41} & 0.54 & 0.20 & 0.40 \\

OrthoMerge \citep{yang2026orthogonalmodelmerging}
& 0.67 & 0.16 & 0.46 & \textbf{0.85}
& 0.22 & 0.05 & 0.21 & 0.12
& 0.41 & 0.28 & 0.51 & 0.18 & 0.34 \\

TIES \citep{yadav2023tiesmergingresolvinginterferencemerging}
& 0.72 & 0.16 & 0.47 & \textbf{0.85}
& 0.22 & 0.04 & 0.20 & 0.12
& 0.01 & 0.21 & 0.52 & 0.17 & 0.31 \\

TSVM \citep{gargiulo2025tasksingularvectors}
& 0.78 & 0.18 & 0.48 & \textbf{0.85}
& 0.21 & 0.06 & \textbf{0.22} & \textbf{0.13}
& 0.77 & 0.40 & 0.52 & 0.20 & 0.40 \\

Wudi merging \citep{cheng2025wudi}
& 0.70 & 0.15 & 0.46 & \textbf{0.85}
& 0.22 & \textbf{0.07} & \textbf{0.22} & \textbf{0.13}
& 0.73 & 0.32 & 0.50 & 0.14 & 0.37 \\

\bottomrule
\end{tabular}%
};

\foreach \i in {0,...,12}{
    \draw
      (mytable.north-|c\i)
      -- ++(\HeaderAngle:\HeaderLength);
}

\node[rotate=\HeaderAngle, anchor=south west]
    at (mytable.north-|c1) {CoQA};

\node[rotate=\HeaderAngle, anchor=south west]
    at (mytable.north-|c2) {NQ Open};

\node[rotate=\HeaderAngle, anchor=south west]
    at (mytable.north-|c3) {TriviaQA};

\node[rotate=\HeaderAngle, anchor=south west]
    at (mytable.north-|c4) {MedDialog};

\node[rotate=\HeaderAngle, anchor=south west]
    at (mytable.north-|c5) {WMT16};

\node[rotate=\HeaderAngle, anchor=south west]
    at (mytable.north-|c6) {WikiText};

\node[rotate=\HeaderAngle, anchor=south west]
    at (mytable.north-|c7) {CNN/DM};

\node[rotate=\HeaderAngle, anchor=south west]
    at (mytable.north-|c8) {XSum};

\node[rotate=\HeaderAngle, anchor=south west]
    at (mytable.north-|c9) {bAbI};

\node[rotate=\HeaderAngle, anchor=south west]
    at (mytable.north-|c10) {SQuADv2};

\node[rotate=\HeaderAngle, anchor=south west]
    at (mytable.north-|c11) {MBPP};

\node[rotate=\HeaderAngle, anchor=south west]
    at (mytable.north-|c12) {MATH500};

\node[anchor=south,font=\bfseries,xshift=0pt]
    at ($(mytable.north-|c12)!0.5!(mytable.north-|c13)$) {Avg};

\node[anchor=south west,font=\bfseries]
    at ([yshift=2pt]mytable.north west) {Method};

\end{tikzpicture}%
}
\caption{Per-dataset performance for \llama and \qwen merging methods. Within each model group, bold denotes the per-model highest score on the merging methods.}
\label{tab:results}
\vspace{-1.5em}
\end{table}

%% file: inputs/computational_cost.tex
\begin{wraptable}[12]{r}{0.40\textwidth}
    \vspace{-1em}  %
    \centering
    \scriptsize
    \setlength{\tabcolsep}{2.5pt}
    \resizebox{\linewidth}{!}{\begin{tabular}{@{}lcccc@{}}
        \toprule
        & \multicolumn{2}{c}{Load / merge time (s)} & \multicolumn{2}{c}{Memory (GiB)} \\
        \cmidrule(lr){2-3}\cmidrule(l){4-5}
        Method & \textit{Llama} & \textit{Qwen} & \textit{Llama} & \textit{Qwen} \\
        \midrule
        Fisher (Ours) & $0.60/0.15$ & $0.49/0.16$ & $1.80$ & $1.21$ \\
        Lie sum & $0.30/0.02$ & $0.23/0.02$ & $0.97$ & $0.67$ \\
        OrthoMerge & $0.28/0.06$ & $0.23/0.06$ & $0.99$ & $0.68$ \\
        TIES & $0.28/1.05$ & $0.22/0.75$ & $0.99$ & $0.68$ \\
        TSVM & $0.48/2.47$ & $0.40/1.55$ & $1.40$ & $0.90$ \\
        Wudi & $0.28/222$ & $0.22/245$ & $1.05$ & $0.73$ \\
        \bottomrule
    \end{tabular}}
    \captionof{table}{Loading and merge time and peak GPU memory on one H200, median of five runs and one warm-up run.}
    \label{tab:cost}
\end{wraptable}
\vspace{-0.6em} %
Let $d$ denote the number of adapter parameters in a layer and $T$ the number of tasks.
The Lie sum, OrthoMerge and diagonal Fisher merge with $\lambda=0$ and $\alpha_t=1$ all take $\mathcal{O}(Td)$ operations, since each combines the $T$ adapters of the layer entrywise.
However, OrthoMerge requires computing and dividing by the norm of the sum and diagonal Fisher requires averaging and multiplying Fisher matrices entrywise.
In memory, the Lie sum and OrthoMerge read the $Td$ adapter values of the layer, and ours also reads the $Td$ Fisher values, which is still $\mathcal{O}(Td)$ but with twice the constant. Summed over layers, every merge is therefore linear in $T$ and in the total number of adapter parameters.

Table~\ref{tab:cost} splits the time of each merge of Table~\ref{tab:results} into loading and merging, and reports its peak GPU memory.
Loading takes $0.2$--$0.3$ s for every baseline but TSVM and about twice as long for ours, since the Fishers are as large as the adapters.
For TSVM merge time we do not count the per-task SVDs, which are precomputed.
Our merge step takes $0.15$ s, more than the Lie sum and OrthoMerge since our implementation applies the rule task by task in each layer, but far less than TIES, TSVM and Wudi, whose merge step dominates their cost.

%% file: inputs/conclusion.tex
In this work we present a Riemannian view of model merging through the notion of tangent space task vectors.
We generalize the gradient mismatch framework of \citet{daheim2024modelmerginggradientmatching} to account for the Riemannian geometry of the weights.
Following the stationarity conditions of the finetuning and merging objectives, we obtain a closed form merge that recovers existing averaging and interpolation rules as special cases, up to their heuristic corrections.
We also give an alternative expansion around the pretrained weights, which simplifies the derivation since the objects of interest already lie in a common tangent space.
To test this framework in practice, we finetune and release twelve OFT adapters on each of two LLM backbones.
We verify that the assumptions behind the derivation hold for these models. The diagonal Fisher merge has the best average performance against the five baselines, but only by small margins, and a few sensitive tasks account for most of the gap.
We also confirm the robustness of the method, with baseline OrthoMerge, to progressive task addition.
The contribution is therefore a first-order, closed-form, curvature-aware merge for orthogonal adapters, combining two established lines of work.

As limitations, \rev{19}{all results use a single set of finetunes, so the variability across finetuning seeds remains to be measured.
Moreover,} the first order merge assumes a shared convex normal neighborhood, which longer or continual finetuning may violate, and neglects higher order terms, including the holonomy contribution in the finetuned expansion.
Solving the stationary condition iteratively could retain these terms at additional computational cost.
The diagonal Fisher also discards parameter correlations, motivating block diagonal or Kronecker factored estimates that exploit the structure of network modules, supported by recent results on Hessian block structure \citep{dong2025quantifyinghessianstructureneural}.
Computing the empirical Fisher requires representative task data, and its use as a Hessian proxy is less justified at the pretrained anchor or for losses other than log-likelihood, as in diffusion models.
Smaller models or individual layers would allow comparisons with directly computed Hessians and model-sampled Fisher estimates, while testing whether richer estimates justify their memory and compute cost.
Finally, experiments on Stiefel, Grassmann or SPD manifolds \citep{absil2008optimizationmatrixmanifolds} would test the framework beyond orthogonal adapters, contributing to the generality of the method.

%% file: inputs/appendix/preliminaries.tex
This appendix presents the mathematical and methodological background used in our method.
Appendix~\ref{appendix:preliminaries:riemannian_geometry} introduces Riemannian geometry, Appendix~\ref{appendix:son_oft} describes the special orthogonal group and Orthogonal Finetuning, and Appendix~\ref{appendix:preliminaries:methodological_background} provides background on the models used in our experiments.

\subsection{Fundamentals of Riemannian Geometry}\label{appendix:preliminaries:riemannian_geometry}
In this section we introduce the basic definitions from differential geometry on which our method is based.
We collect these notions from \citet{absil2008optimizationmatrixmanifolds, docarmo1992riemannian, lee2018riemannian}, to where we refer the reader for a more in-depth explanation of these concepts.
To keep this section concise and focused on the fundamentals, we introduce any other pertinent definitions on an \emph{ad hoc} basis.

Following \cite{absil2008optimizationmatrixmanifolds}, Section 3.3.1, we begin by introducing the concept of differentiable manifold, for which we define the elements used to parametrize them and which give the fundamental property of manifolds of being locally Euclidean.
We provide a visual representation of the elements presented in Figure~\ref{fig:geodiff}. 

\begin{definition}[Chart]
Let $\mathcal M$ be a set. A $d$-dimensional \emph{chart of the set} $\mathcal M$, denoted by $(\mathcal U,\varphi)$, is a bijection $\varphi: \mathcal U \subseteq \mathcal M \to \varphi(U) \subseteq \mathbb R^d$.
Given a chart $(\mathcal U,\varphi)$ and $x\in \mathcal U$, the elements of $\varphi(x)\in \mathbb R^d$ are called the \emph{coordinates} of $x$ in the chart $(\mathcal U,\varphi)$.
For $\varphi(x) \in \varphi(U)$, $ \varphi(U)$ is called a \emph{coordinate neighborhood} at $\varphi(x)$.
\end{definition}

\begin{definition}[Atlas]
Let $\mathcal M$ be a set. A $C^\infty$ atlas, is a set $\mathcal{A} = \{(\mathcal U_\alpha,\varphi_\alpha)\}_{\alpha \in \Sigma}$, where $(\mathcal U_\alpha,\varphi_\alpha)$ are charts of the set $\mathcal M$, and the two following properties hold:
$(i) \bigcup_{\alpha \in \Sigma} \mathcal U_\alpha = \mathcal M$
and
$(ii)$ for any pair $\alpha,\beta \in \Sigma$ with $\mathcal U_\alpha \cap \mathcal U_\beta \neq \emptyset$, the sets $\varphi_\alpha(\mathcal U_\alpha \cap \mathcal U_\beta)$ and $\varphi_\beta(\mathcal U_\alpha \cap \mathcal U_\beta)$ are open sets in $\mathbb R^d$ and the change of coordinates
$
\varphi_\beta \circ \varphi_\alpha^{-1} : \mathbb R^d \to \mathbb R^d
$
is smooth $C^\infty$ on its domain $\varphi_\alpha(\mathcal U_\alpha \cap \mathcal U_\beta)$.
For a given atlas $\mathcal A$, its \emph{maximal atlas} is
$
\mathcal{A}^+
=
\left\{
(\mathcal{U},\varphi)
\;\middle|\;
\mathcal{A} \cup \{(\mathcal{U},\varphi)\}
\text{ is an atlas}
\right\}.
$
\end{definition}

\noindent
Having defined these elements, we now give a definition for smooth manifold.
\begin{definition}[Smooth Manifold]\label{def:smooth_manifold}
A $d$-dimensional \emph{smooth manifold} $\mathcal{M}$ is a tuple $(\mathcal{M}, \mathcal{A}^+)$, such that the maps in $\mathcal{A}^+$ induce a Hausdorff and second-countable topology for the set $\mathcal{M}$ \citep{absil2008optimizationmatrixmanifolds, docarmo1992riemannian}.
\end{definition}

Definition~\ref{def:smooth_manifold} gives $\mathcal{M}$ enough structure to differentiate, but none to measure lengths, angles, or distances.
For this we need an inner product, and since this inner product acts on tangent vectors, we first define curves in $\mathcal{M}$, then tangent vectors as their velocities at a point $x$, and finally the tangent space $T_x\mathcal{M}$ as the collection of all such velocities.

\begin{definition}[Curve]
A \emph{curve} in $\mathcal{M}$ is a smooth mapping $\gamma: \mathbb{R} \to \mathcal{M}: t \mapsto \gamma(t)$.
\end{definition}

For a general manifold, the definition of tangent vector $\xi_x$ to a manifold $\mathcal M$ at a point $x$ is a mapping from $\mathfrak F_x(\mathcal M)$ to $\mathbb R$ such that there exists a curve $\gamma$ on $\mathcal M$ with $\gamma(0)=x$, satisfying
$
\xi_x f = \dot{\gamma}(0)f
:=
\left.\frac{\mathrm d(f(\gamma(t)))}{\mathrm dt}\right|_{t=0}
$
for all $f \in \mathfrak F_x(\mathcal M)$.
Here $\mathfrak F_x(\mathcal M)$ denotes the set of smooth real-valued functions defined on a neighborhood of x, and $\dot\gamma(0)$ is the \emph{velocity} of the curve $\gamma$ at $t=0$, \citep[Section~3.5.1]{absil2008optimizationmatrixmanifolds}.

However, we center our study on the special case when $\mathcal{M}$ is an \emph{embedded submanifold} of a vector space $\mathcal{V}$, i.e., $\mathcal{M} \subseteq \mathcal{V}$.
In this case, due to the underlying vector space we can subtract points and curves in the manifold, ultimately allowing us to think of a tangent vector as an ``arrow''.
Moreover, when $\mathcal{M}$ is a \textit{matrix submanifold}, i.e. $\mathcal{V} = \mathbb{R}^{n \times p}$, tangent vectors are naturally represented by matrices.
For an embedded submanifold of a vector space, the definition of tangent vector is simplified as follows. 
Note that it is consistent with the abstract definition given above~\citep[Section~3.5.1]{absil2008optimizationmatrixmanifolds}.

\begin{definition}[Tangent vector]\label{def:tangent_vector}
Let $\mathcal{M}$ be an embedded submanifold of a vector space.
Let $\gamma$ be a curve in $\mathcal M$, with $\gamma(0)=x$. A \emph{tangent vector} to the curve $\gamma$ in $x$ is
\[
\xi_x := \gamma'(0) := \lim_{t\to 0} \frac{\gamma(t)-\gamma(0)}{t}.
\]
\end{definition}

\begin{definition}[Tangent space]
Let $\mathcal{M}$ be an embedded submanifold.
The tangent space to $\mathcal M$ at $x$ is the set
$
\{\gamma'(0) : \gamma \text{ is a curve in } \mathcal{M} \text{ starting at } x, \text{ i.e., } \gamma(0) = x\}.
$
\end{definition}

Measurement on $\mathcal{M}$ is recovered by equipping each tangent space with an inner product.
Because $T_x\mathcal{M}$ is a vector space \citep[Chapter 0, Section 2]{docarmo1992riemannian}, an inner product on it assigns lengths $\|\xi_x\| = \sqrt{g_x(\xi_x,\xi_x)}$ to tangent vectors and angles between them, exactly as in $\mathbb{R}^d$.
Letting this choice vary smoothly with the base point $x$ then yields the geometric quantities used throughout this work, curve lengths, geodesics, and the distance of Definition~\ref{def:distance}.

\begin{definition}[Riemannian metric]
Let $\mathcal M$ be a smooth manifold. A \emph{Riemannian metric} on $\mathcal M$ is a smoothly varying choice of inner product
$
g_x : T_x\mathcal M \times T_x\mathcal M \to \mathbb R
$
on each tangent space $T_x\mathcal M$. That is, for every $x\in\mathcal M$, $g_x$ is symmetric, bilinear, and positive definite.
\end{definition}

\begin{remark}
Given a coordinate chart $(\mathcal U,\varphi)$ around $x$, the metric $g_x$ can be represented by a symmetric positive definite matrix $G_x$.
This allows for computing the metric by multiplying tangent vectors to both sides of the bilinear form.
That is, defining tangent vectors in a \textit{coordinate basis} $\{E_i\}_i$ of $T_x\mathcal{M}$,
$\xi_x = \sum_i \xi^i E_i$
and
$\zeta_x = \sum_j \zeta^j E_j$,
then
$
g_x(\xi_x,\zeta_x)
=
\sum_{i,j} g_{ij}(x)\xi^i\zeta^j
=
\xi^\top G_x \zeta,
$
where $G_x = \bigl(g_{ij}(x)\bigr)_{ij}$, $g_{ij}(x) = g_x(E_i,E_j)$.
\end{remark}

We now define one of the central objects of study of our work, Riemannian manifolds.

\begin{definition}[Riemannian manifold]
A smooth manifold $\mathcal{M}$ endowed with a Riemannian metric $g$ is called a \emph{Riemannian manifold}, denoted by $(\mathcal M,g)$.
Whenever there is no ambiguity about the metric we simply denote it by $\mathcal{M}$.
\end{definition}

\noindent
In order to visualize these definitions, Figure~\ref{fig:geodiff} shows a manifold $\mathcal{M}$ and tangent planes $T_{x}\mathcal{M}$ and $T_{y}\mathcal{M}$ at $x$ and $y$, respectively.
Additionally, it shows a tangent vector $\xi$ starting at $x$.

\begin{remark}[Standard metric]
When $\mathcal{M}$ is an embedded submanifold of a matrix space $\mathbb{R}^{n\times p}$, it inherits a canonical Riemannian metric by restricting the ambient inner product to each tangent space, $\langle U,V\rangle_x = \operatorname{tr}(U^\top V)$ for $U,V \in T_x\mathcal{M}$ \citep[Section~3.6.1]{absil2008optimizationmatrixmanifolds}.
\end{remark}

We now ask ourselves how to move along the manifold as directly as possible, leading to the notion of a geodesic.
Geodesics generalize straight lines to the Riemannian setting.
In a vector space, a straight line is a curve with vanishing second derivative, $\ddot\gamma(t)=0$.
On a general manifold this expression is not well defined, since $\dot\gamma(t)\in T_{\gamma(t)}\mathcal{M}$ and $\dot\gamma(t+h)\in T_{\gamma(t+h)}\mathcal{M}$ live in different vector spaces, so they cannot be subtracted.
Affine connections address this issue by operating on smooth vector fields, which we define as follows.

\begin{definition}[Vector field]
A \emph{vector field} $\boldsymbol{\xi}$ on a manifold $\mathcal{M}$ is a smooth map
$
\boldsymbol{\xi} : \mathcal{M} \to \bigcup_{x\in\mathcal{M}} T_x\mathcal{M},
\;
x \mapsto \xi_x \in T_x\mathcal{M},
$
that assigns to each point $x\in\mathcal{M}$ a tangent vector $\xi_x$ in the tangent space at that point.
We write $\mathfrak{X}(\mathcal{M})$ for the set of \emph{smooth vector fields} on $\mathcal{M}$.
\end{definition}

The missing rule is supplied by an \emph{affine connection} $\nabla$, i.e. a map $\nabla : \mathfrak{X}(\mathcal{M})\times\mathfrak{X}(\mathcal{M}) \to \mathfrak{X}(\mathcal{M})$, denoted $(\boldsymbol{\eta},\boldsymbol{\xi})\mapsto\nabla_{\boldsymbol{\eta}}\boldsymbol{\xi}$, that is $\mathfrak{F}(\mathcal{M})$-linear, where $\mathfrak{F}(\mathcal{M})$ is the set of \textit{smooth real-valued functions} on $\mathcal{M}$, in $\boldsymbol{\eta}$, $\mathbb{R}$-linear in $\boldsymbol{\xi}$, and satisfies the Leibniz rule; we refer the reader to Definition~\ref{def:affine_connection} in Appendix~\ref{appendix:background} for the precise statement.
The vector field $\nabla_{\boldsymbol{\eta}}\boldsymbol{\xi}$ is called the \emph{covariant derivative} of $\boldsymbol{\xi}$ with respect to $\boldsymbol{\eta}$, and it measures the rate of change of $\boldsymbol{\xi}$ along the direction $\boldsymbol{\eta}$, with the apparent change due to the varying tangent spaces discounted.

\begin{definition}[Affine connection]\label{def:affine_connection}
\citep[Section 5.2]{absil2008optimizationmatrixmanifolds}.
An \emph{affine connection} $\nabla$ on a manifold $\mathcal{M}$ is a mapping
\[
\nabla : \mathfrak{X}(\mathcal{M}) \times \mathfrak{X}(\mathcal{M}) \to \mathfrak{X}(\mathcal{M}),
\qquad
(\boldsymbol{\eta},\boldsymbol{\xi}) \mapsto \nabla_{\boldsymbol{\eta}}\boldsymbol{\xi},
\]
satisfying, for all $\boldsymbol{\eta},\boldsymbol{\chi},\boldsymbol{\xi},\boldsymbol{\zeta}\in\mathfrak{X}(\mathcal{M})$, $f,g\in\mathfrak{F}(\mathcal{M})$ and $a,b\in\mathbb{R}$,
\begin{enumerate}
    \item[$(i)$] $\mathfrak{F}(\mathcal{M})$-linearity in $\boldsymbol{\eta}$: \quad $\nabla_{f\boldsymbol{\eta}+g\boldsymbol{\chi}}\,\boldsymbol{\xi} = f\nabla_{\boldsymbol{\eta}}\boldsymbol{\xi} + g\nabla_{\boldsymbol{\chi}}\boldsymbol{\xi}$,
    \item[$(ii)$] $\mathbb{R}$-linearity in $\boldsymbol{\xi}$: \quad $\nabla_{\boldsymbol{\eta}}(a\boldsymbol{\xi}+b\boldsymbol{\zeta}) = a\nabla_{\boldsymbol{\eta}}\boldsymbol{\xi} + b\nabla_{\boldsymbol{\eta}}\boldsymbol{\zeta}$,
    \item[$(iii)$] product rule (Leibniz' law): \quad $\nabla_{\boldsymbol{\eta}}(f\boldsymbol{\xi}) = (\boldsymbol{\eta}f)\,\boldsymbol{\xi} + f\,\nabla_{\boldsymbol{\eta}}\boldsymbol{\xi}$,
\end{enumerate}
where $\boldsymbol{\eta}f$ denotes the application of the vector field $\boldsymbol{\eta}$ to the function $f$.
The vector field $\nabla_{\boldsymbol{\eta}}\boldsymbol{\xi}$ is called the \emph{covariant derivative} of $\boldsymbol{\xi}$ with respect to $\boldsymbol{\eta}$ for the affine connection $\nabla$.
\end{definition}

Property $(iii)$ is the manifold counterpart of the usual product rule, that is, rescaling a vector field $\boldsymbol{\xi}$ by a function $f$ changes its covariant derivative by the term $f\nabla_{\boldsymbol{\eta}}\boldsymbol{\xi}$, coming from the field itself, plus the term $(\boldsymbol{\eta}f)\boldsymbol{\xi}$, coming from the variation of $f$ along $\boldsymbol{\eta}$.
Together with $(i)$ and $(ii)$, it is what makes $\nabla_{\boldsymbol{\eta}}\boldsymbol{\xi}$ behave as a directional derivative of $\boldsymbol{\xi}$ along $\boldsymbol{\eta}$, and it reduces to the classical product rule when $\mathcal{M}=\mathbb{R}^n$ and $\nabla$ is the canonical Euclidean connection.

A manifold admits many affine connections.
On a Riemannian manifold $(\mathcal{M},g)$, however, the fundamental theorem of Riemannian geometry \citep[Theorem 5.10]{lee2018riemannian} asserts the existence of a unique connection that is torsion-free, $\nabla_{\boldsymbol{\eta}}\boldsymbol{\xi} - \nabla_{\boldsymbol{\xi}}\boldsymbol{\eta} = [\boldsymbol{\eta},\boldsymbol{\xi}]$, and compatible with the metric, $\boldsymbol{\zeta}\,g(\boldsymbol{\eta},\boldsymbol{\xi}) = g(\nabla_{\boldsymbol{\zeta}}\boldsymbol{\eta},\boldsymbol{\xi}) + g(\boldsymbol{\eta},\nabla_{\boldsymbol{\zeta}}\boldsymbol{\xi})$, for all $\boldsymbol{\eta},\boldsymbol{\xi},\boldsymbol{\zeta}\in\mathfrak{X}(\mathcal{M})$.
This connection is called the \emph{Levi-Civita connection} \citep[Section~5.3]{absil2008optimizationmatrixmanifolds}, which helps define the covariant acceleration of a curve $\gamma$ as $\nabla_{\dot\gamma}\dot\gamma$.
In this work we refer to the Levi-Civita connection with $\nabla$ unless otherwise indicated.
Now, a geodesic is precisely a curve with zero covariant acceleration.

\begin{figure}[t]
    \centering
    \begin{subfigure}[t]{0.48\textwidth}
        \centering
        \resizebox{\linewidth}{!}{%
            \input{figures/latex/basic_diffgeo}
        }
        \caption{
        The logarithmic map sends a point $y\in\mathcal M$ to the tangent vector $\xi=\Log_{x}(y)\in T_{x}\mathcal M$ pointing from $x$ to $y$ along the geodesic. The exponential map does the reverse, given $\xi\in T_{x}\mathcal M$, it returns the manifold point $y=\Exp_{x}(\xi)$ reached by following that geodesic.
        }
        \label{fig:geodiff-exp-log}
    \end{subfigure}
    \hfill
    \begin{subfigure}[t]{0.48\textwidth}
        \centering
        \resizebox{\linewidth}{!}{%
            \input{figures/latex/transport}
        }
        \caption{
        Parallel transport moves a tangent vector $v\in T_{x}\mathcal M$ along the geodesic $\gamma$ from $x$ to $y$ while preserving its length and angle with respect to the connection. The transported vector $P_{x\to y}^{\gamma}v\in T_{y}\mathcal M$ is therefore the corresponding tangent vector at $y$ after carrying $v$ along $\gamma$.
        }
        \label{fig:geodiff-transport}
    \end{subfigure}
    \caption{The exponential and logarithmic maps, and parallel transport along a geodesic.}
    \label{fig:geodiff}
\end{figure}

\begin{definition}[Geodesic]\label{def:geodesic}
A \emph{geodesic} is a curve $\gamma:I\to\mathcal{M}$ with zero covariant acceleration, $\nabla_{\dot\gamma}\dot\gamma = 0$ on $I$.
Writing $\gamma^k := (\varphi\circ\gamma)^k$ for the $k$-th coordinate of $\gamma$ in a chart $(\mathcal U,\varphi)$, this condition reads
\[
\ddot\gamma^k(t) + \sum_{i,j}\Gamma^k_{ij}\bigl(\gamma(t)\bigr)\,\dot\gamma^i(t)\,\dot\gamma^j(t) = 0,
\qquad k = 1,\dots,d,
\]
a system of second-order ODEs whose coefficients $\Gamma^k_{ij}$, the Christoffel symbols, are determined by $g$.
\end{definition}

\begin{definition}[Parallel Transport]\label{def:parallel_transport}
\citep[Definition~10.35]{boumal2023intromanifolds}
Let $\mathcal{M}$ be a Riemannian manifold and $\nabla$ the Levi-Civita connection.
Let $x,y\in\mathcal{M}$ be joined by a geodesic $\gamma:[0,1]\to\mathcal{M}$ with $\gamma(0)=x$ and $\gamma(1)=y$.
A vector field $Z$ along $\gamma$, i.e. a smooth map $t \mapsto Z(t)\in T_{\gamma(t)}\mathcal{M}$, is called \emph{parallel} if it has vanishing covariant derivative along the curve, $\nabla_{\dot\gamma(t)} Z = 0$ for all $t\in[0,1]$.
For every $v \in T_{x}\mathcal{M}$ there exists a unique parallel vector field $Z$ along $\gamma$ with $Z(0) = v$.
The \emph{parallel transport} along the geodesic $\gamma$ is the map
\[
    \mathcal{P}^{\gamma}_{x\to y} : T_{x}\mathcal{M} \to T_{y}\mathcal{M},
    \qquad
    \mathcal{P}^{\gamma}_{x\to y}(v) := Z(1).
\]
\end{definition}

Parallel transport depends in general on the choice of curve joining $x$ and $y$.
Since throughout this work we transport exclusively along geodesics, we drop the superscript and write $\mathcal{P}_{x\to y} := \mathcal{P}^{\gamma}_{x\to y}$.
In some textbooks, parallel transport is also referred to as parallel translation, e.g. in \citet[Section~5.4]{absil2008optimizationmatrixmanifolds}.

Finally we present two fundamental operations in manifold theory, the $\mathrm{Exp}$ and $\mathrm{Log}$ maps, which map points from the tangent space to the manifold and vice-versa, respectively.
Evaluating this geodesic at unit time gives the map used to move from a tangent vector to a point on the manifold.

\begin{definition}[Exponential map]
\citep[Chapter 5.4]{absil2008optimizationmatrixmanifolds}
For every $\xi \in T_x\mathcal{M}$, there exists an interval $I$ about $0$ and a unique geodesic $\gamma(t;x,\xi) : I \to \mathcal{M}$ such that $\gamma(0) = x$ and $\dot\gamma(0) = \xi$.
Moreover, we have the homogeneity property $\gamma(t; x, a\xi) = \gamma(at; x, \xi)$.
Note that we used a slightly different notation to make $\gamma(0)$ and $\dot\gamma(0)$ explicit.
The mapping
\[
  \Exp_x : T_x\mathcal{M} \to \mathcal{M} : \xi \mapsto \Exp_x \xi = \gamma(1; x, \xi)
\]
is called the \emph{exponential map at $x$}.
\end{definition}

In general $\mathrm{Exp}_x$ is only a local diffeomorphism.
To invert it and to guarantee unique minimizing geodesics between points we restrict attention to a suitable neighborhood.

\begin{definition}[Normal neighborhood]
\label{def:normal_neighborhood}
Let $x \in \mathcal{M}$. A neighborhood $\mathcal{U}$ of $x$ is called a \emph{normal neighborhood} of $x$ if there exists a star-shaped, i.e. $\xi\in\widehat{\mathcal{U}}$ implies $t\xi\in\widehat{\mathcal{U}} \;\; \forall t \in [0,1]$,
neighborhood $\widehat{\mathcal{U}}$ of the origin $0_x\in T_x\mathcal{M}$ such that
$\operatorname{Exp}_x\colon \widehat{\mathcal{U}}\to\mathcal{U}$
is a diffeomorphism.
\end{definition}

Now it is natural to ask how large a normal neighborhood can be. A convenient way to measure this is to look at balls of radius $r$, $B_x(r)$, centered at the origin in $T_x\mathcal{M}$.
Every such ball is star-shaped, so it is always a valid candidate for the domain $\widehat{\mathcal{U}}$ in the definition above.
The question then becomes how large the radius can be taken while $\operatorname{Exp}_x$ still restricts to a diffeomorphism on $B_x(r)$.
This largest radius quantifies the size of a normal neighborhood and is called the injectivity radius.

\begin{definition}[Injectivity radius]
\label{def:injectivity-radius}
\citep[Definition 10.19]{boumal2023intromanifolds}.
The \emph{injectivity radius} of a Riemannian manifold $\mathcal{M}$ at a point $x$, denoted by $\operatorname{inj}(x)$, is the supremum over radii $r > 0$ such that $\operatorname{Exp}_x$ is defined and is a diffeomorphism on the open ball
\[
    B_x(r) = \{ v \in \mathrm{T}_x \mathcal{M} : \|v\|_x < r \}.
\]
\end{definition}

Since $\operatorname{Exp}_x$ is a diffeomorphism onto a normal neighborhood, it admits a smooth inverse on that neighborhood.
This inverse is called the logarithmic map.

\begin{definition}[logarithmic map]\label{def:log}
\citep[Section 10.2]{boumal2023intromanifolds}.
Let $\mathcal{U}$ be a convex normal neighborhood and $x,y\in \mathcal{U}$.
The \emph{logarithmic map} at $x$ is the local inverse of the exponential map,
\[
\mathrm{Log}_x := \mathrm{Exp}_x^{-1} : \mathcal{U}\to T_x\mathcal{M},\qquad \mathrm{Exp}_x\bigl(\mathrm{Log}_x(y)\bigr)=y,
\]
so that $\mathrm{Log}_x(y)\in T_x\mathcal{M}$ is the initial velocity of the unique minimizing geodesic from $x$ to $y$.
\end{definition}

Figure~\ref{fig:geodiff-exp-log} provides a visual representation of the maps $\mathrm{Exp}$ and $\mathrm{Log}$.
Where the exponential map takes a tangent vector at $x$ and returns the endpoint of the geodesic leaving $x$ with that initial velocity, the logarithmic map runs this backwards, sending a point $y$ to the tangent vector at $x$ that points toward $y$ along the connecting geodesic.
Its length equals the geodesic distance between the two points, so the logarithmic map records both the direction and the distance from $x$ to $y$ in a single tangent vector.

The next statement is the one used in Section~\ref{sec:method:main_method:merging_setup} to transport the log map between two points into a common tangent space, when deriving the combined formula from the finetuning and merging optimality conditions.

\begin{restatable}{proposition}{transportoflogmap}\label{prop:transport_of_log_map}
Let $\theta, \theta_{\mathrm{LLM}} \in \mathcal{M}$,
$
\mathcal P_{\theta\to\theta_{\mathrm{LLM}}}\Log_{\theta}(\theta_{\mathrm{LLM}})
=
-\Log_{\theta_{\mathrm{LLM}}}(\theta).
$
\end{restatable}

\begin{proof}[Proof (Proposition~\ref{prop:transport_of_log_map})]
The identity follows from the standard characterization of geodesics and the exponential map.
By \citet[Theorem~4.11]{lee2018riemannian}, parallel transport along a smooth curve is defined by the unique parallel vector field extending a prescribed initial tangent vector. Moreover, a geodesic is precisely a curve whose velocity field is parallel along itself. By \cite[Proposition~5.7]{lee2018riemannian}, if $v \in T_p\mathcal M$, then the geodesic with initial velocity $v$ is given by $\gamma_v(s)=\Exp_p(sv)$.

Assume that $\theta$ and $\theta_{\mathrm{LLM}}$ are joined by a chosen geodesic on which the logarithm is well defined. Let $v=\Log_{\theta}(\theta_{\mathrm{LLM}})$ and define $\gamma(s)=\Exp_{\theta}(s v)$ for $s\in[0,1]$. Then $\gamma(0)=\theta$, $\gamma(1)=\theta_{\mathrm{LLM}}$, and $\dot\gamma(0)=v=\Log_{\theta}(\theta_{\mathrm{LLM}})$. Since $\gamma$ is a geodesic, $\dot\gamma(s)$ is parallel along $\gamma$. Hence, by uniqueness of parallel transport,
$\mathcal P_{\theta\to\theta_{\mathrm{LLM}}}\Log_{\theta}(\theta_{\mathrm{LLM}})=\mathcal P_{\gamma(0)\to\gamma(1)}\dot\gamma(0)=\dot\gamma(1)$.

Now define the reversed geodesic $\rho(s)=\gamma(1-s)$ for $s\in[0,1]$. Then $\rho(0)=\theta_{\mathrm{LLM}}$, $\rho(1)=\theta$, and $\dot\rho(0)=-\dot\gamma(1)$. Since $\rho$ is the same geodesic with reversed orientation, its initial velocity is the logarithm from $\theta_{\mathrm{LLM}}$ to $\theta$, namely $\dot\rho(0)=\Log_{\theta_{\mathrm{LLM}}}(\theta)$. Therefore $\Log_{\theta_{\mathrm{LLM}}}(\theta)=-\dot\gamma(1)$, and consequently
$\mathcal P_{\theta\to\theta_{\mathrm{LLM}}}\Log_{\theta}(\theta_{\mathrm{LLM}})=\dot\gamma(1)=-\Log_{\theta_{\mathrm{LLM}}}(\theta)$.
Thus, whenever the logarithms are defined along the chosen geodesic,
$\mathcal P_{\theta\to\theta_{\mathrm{LLM}}}\Log_{\theta}(\theta_{\mathrm{LLM}})=-\Log_{\theta_{\mathrm{LLM}}}(\theta)$.
\end{proof}

Finally, we introduce the notion of distance induced by the Riemannian metric through the length of connecting curves.
Throughout this work, we assume that the manifolds at hand are connected.
Metric compatibility gives $\tfrac{\mathrm{d}}{\mathrm{d}t} g_{\gamma(t)}(\dot\gamma(t),\dot\gamma(t)) = 0$, so geodesics have constant speed, and geodesics are locally length-minimizing, which connects Definition~\ref{def:geodesic} to the Riemannian distance of Definition~\ref{def:distance}.

\begin{definition}[Riemannian distance]\label{def:distance}
\citep[Equation 10.2]{boumal2023intromanifolds}.
The length of a curve $\gamma:[a,b]\to\mathcal{M}$ is $L(\gamma)=\int_a^b \|\dot\gamma(t)\|_{\gamma(t)}\,dt$. The \emph{Riemannian distance} on a connected $(\mathcal{M},g)$ is
\[
d:\mathcal{M}\times\mathcal{M}\to\mathbb{R},\qquad d(x,y)=\inf_{\gamma\in\Gamma}L(\gamma),
\]
where $\Gamma$ is the set of curves joining $x$ and $y$; the infimum defines a metric on $\mathcal{M}$.
\end{definition}

Within a \emph{convex normal neighborhood}, i.e. every pair of points is joined by a unique minimizing geodesic lying entirely within the normal neighborhood, the infimum is attained by the unique minimizing geodesic, and $d(x,y)=\|\mathrm{Log}_x(y)\|_x$.

Finally, we turn to real-valued functions on a manifold, i.e. the elements $f\in\mathfrak F(\mathcal M)$, $f:\mathcal M\to\mathbb R$, which assign a number to every point of $\mathcal M$.
For example, if the parameters of the network lie in a Riemannian manifold, training losses $\bar\ell_t:\mathcal M\to\mathbb R$ are precisely such scalar fields, evaluated at a point $\theta\in\mathcal M$ that encodes the adapted weights.
Note that we denote $\theta$ for neural network weights.
Optimizing them requires first- and second-order derivatives, and the definitions below give the Riemannian counterparts of the Euclidean gradient and Hessian.
Both are built on the differential of $f$, which measures the rate of change of $f$ along a tangent direction and is exactly the action $\xi_x f$ of a tangent vector on a function described at the beginning of this section.

\begin{definition}[Differential]\label{def:differential}
\citep[Section 3.5.6]{absil2008optimizationmatrixmanifolds}.
Let $f\in\mathfrak F(\mathcal M)$ and $x\in\mathcal M$. The \emph{differential} of $f$ at $x$ is the linear map
\[
    \mathrm{D}f(x) : T_x\mathcal M \to \mathbb R,
    \qquad
    \mathrm{D}f(x)[\xi_x]
    :=
    \xi_x f
    =
    \left.\frac{\mathrm d\bigl(f(\gamma(t))\bigr)}{\mathrm dt}\right|_{t=0},
\]
where $\gamma$ is any curve in $\mathcal M$ with $\gamma(0)=x$ and $\dot\gamma(0)=\xi_x$.
\end{definition}

The differential is a linear functional on $T_x\mathcal M$ and therefore carries no notion of direction of steepest ascent on its own.
The gradient is recovered by representing it through the Riemannian metric, which is possible and unique because $g_x$ is an inner product on $T_x\mathcal M$.

\begin{definition}[Riemannian gradient]\label{def:riemannian_gradient}
\citep[Section 3.6]{absil2008optimizationmatrixmanifolds}.
Given a smooth scalar field $f$ on a Riemannian manifold $(\mathcal{M},g)$, the \emph{gradient} of $f$ at $x$, denoted by $\grad f(x)$, is defined as the unique element of $T_x\mathcal{M}$ that satisfies
\[
    g_x\bigl(\grad f(x),\,\xi_x\bigr) = \mathrm{D}f(x)[\xi_x],
    \qquad \forall\, \xi_x \in T_x\mathcal{M}.
\]
\end{definition}

\begin{definition}[Product manifold]\label{def:product_manifold}
Let $\mathcal M_1$ and $\mathcal M_2$ be smooth manifolds of dimensions
$d_1$ and $d_2$, respectively. Their \emph{product manifold} is the Cartesian
product
\[
    \mathcal M_1 \times \mathcal M_2
    =
    \{(x_1,x_2) : x_1 \in \mathcal M_1,\ x_2 \in \mathcal M_2\}.
\]
If $(\mathcal U_1,\varphi_1)$ is a chart of $\mathcal M_1$ and
$(\mathcal U_2,\varphi_2)$ is a chart of $\mathcal M_2$, then
$
    \varphi_1 \times \varphi_2 :
    \mathcal U_1 \times \mathcal U_2
    \longrightarrow
    \mathbb R^{d_1} \times \mathbb R^{d_2}
    \cong \mathbb R^{d_1+d_2}
$
is defined by
$
    (\varphi_1 \times \varphi_2)(x_1,x_2)
    =
    \bigl(\varphi_1(x_1),\varphi_2(x_2)\bigr).
$
The collection of all such product charts forms an atlas on
$\mathcal M_1 \times \mathcal M_2$. With the smooth structure induced by this
atlas, $\mathcal M_1 \times \mathcal M_2$ is a smooth manifold of dimension
$d_1+d_2$, called the product manifold of $\mathcal M_1$ and $\mathcal M_2$.
\end{definition}

The Hessian then generalizes the second derivative by differentiating the gradient vector field with the Levi-Civita connection $\nabla$.

\begin{definition}[Riemannian Hessian]\label{def:riemannian_hessian}
\citep[Definition 5.5.1]{absil2008optimizationmatrixmanifolds}.
Given a real-valued function $f$ on a Riemannian manifold $\mathcal{M}$, the \emph{Riemannian Hessian} of $f$ at a point $x\in\mathcal{M}$ is the linear mapping $\Hess f(x)$ of $T_x\mathcal{M}$ into itself defined by,
\[
    \Hess f(x)[\xi_x] = \nabla_{\xi_x} \grad f,
    \qquad \forall\, \xi_x \in T_x\mathcal{M}.
\]
For notational simplicity, we sometimes write $\Hess f(x) \xi_x$.
\end{definition}

%% file: figures/latex/basic_diffgeo.tex
\begin{tikzpicture}[scale=1.05,line cap=round,line join=round,>=stealth]

\colorlet{manifoldfill}{gray!15}
\colorlet{manifolddraw}{gray!70!black}
\colorlet{geodesiccolor}{magenta!60!black}
\colorlet{tangentfill}{cyan!8}
\colorlet{tangentdraw}{cyan}
\colorlet{tangentlabel}{cyan!70!black}
\colorlet{mapcolor}{red!75!black}

\tikzset{
    manifold/.style={fill=manifoldfill, draw=manifolddraw, thick},
    geodesic/.style={draw=geodesiccolor, very thick},
    projection/.style={draw=geodesiccolor, dotted, thick},
    tangentplane/.style={fill=tangentfill, draw=tangentdraw, thick, opacity=.9},
    maparrow/.style={->, very thick, draw=mapcolor}
}

\filldraw[manifold]
(-3.2,-1.6) .. controls (-3.1,.2) and (-2.1,1.5) .. (-.8,2.1)
.. controls (.8,2.7) and (2.3,2.2) .. (3.3,1.2)
.. controls (4.0,.3) and (3.8,-.9) .. (2.8,-1.8)
.. controls (1.8,-2.4) and (.2,-2.2) .. (-1.2,-1.9)
.. controls (-2.2,-1.7) and (-3.0,-2.0) .. (-3.2,-1.6);

\coordinate (thzero)  at (0.10,1.50);
\coordinate (thmerge) at (1.50,-1.55);

\draw[geodesic]
(thzero) .. controls (0.55,1.00) and (1.0,0.45) .. (thmerge);

\fill (thmerge) circle (2pt);

\node[below right] at (thmerge) {$y$};
\node[below right] at (2.6,-2.05) {$\mathcal M$};

\coordinate (pmerge) at (1.45,0.25);

\draw[projection] (thmerge) -- (pmerge);

\fill[tangentfill,opacity=.9]
(-3.5,0.10) -- (3.6,0.10) -- (4.0,2.55) -- (-2.6,2.55) -- cycle;
\draw[tangentdraw,thick,dashed]
(-3.5,0.10) -- (3.6,0.10) -- (4.0,2.55) -- (-2.6,2.55) -- cycle;
\node[tangentlabel] at (3.10,2.25) {$T_{x}\mathcal M$};

\draw[->,thick] (thzero) -- (pmerge) node[midway,right] {$\xi$};

\coordinate (expstart) at ($(pmerge)+(0.20,0.10)$);
\coordinate (expend)   at ($(thmerge)+(0.20,0.10)$);

\coordinate (logstart) at ($(thmerge)+(-0.25,0.10)$);
\coordinate (logend)   at ($(pmerge)+(-0.25,0.10)$);

\coordinate (cAexp) at (2.30,-0.10);
\coordinate (cBexp) at (2.25,-0.95);

\coordinate (cAlog) at (0.55,-1.05);
\coordinate (cBlog) at (0.55,-0.10);

\draw[->, dashed, black]
(expstart) .. controls (cAexp) and (cBexp) .. (expend)
node[midway,right,text=black] {$\Exp_{x}(\xi)$};

\draw[->, dashed, black]
(logstart) .. controls (cAlog) and (cBlog) .. (logend)
node[midway,left,text=black] {$\Log_{x}(y)$};

\fill[black] (thzero) circle (2.2pt);
\node[above] at (thzero) {$x$};

\end{tikzpicture}

%% file: figures/latex/transport.tex
\begin{tikzpicture}[scale=1.05,line cap=round,line join=round,>=stealth]

\def\veclen{2.2}

\colorlet{manifoldfill}{gray!15}
\colorlet{manifolddraw}{gray!70!black}
\colorlet{geodesiccolor}{black!65}
\colorlet{tangentfill}{cyan!8}
\colorlet{tangentdraw}{cyan}
\colorlet{tangentlabel}{cyan!70!black}
\colorlet{vectorcolor}{black!75}
\colorlet{transportcolor}{black!75!black}

\tikzset{
    manifold/.style={fill=manifoldfill, draw=manifolddraw, thick},
    geodesic/.style={draw=geodesiccolor, very thick},
    tangentplane/.style={fill=tangentfill, opacity=.9},
    tangentborder/.style={draw=tangentdraw, thick, dashed},
    vec/.style={->, very thick, draw=vectorcolor},
    transportedvec/.style={->, very thick, draw=transportcolor},
    fadedvec/.style={->, thick, draw=transportcolor, opacity=.35}
}

\filldraw[manifold]
(-3.2,-1.6) .. controls (-3.1,.2) and (-2.1,1.5) .. (-.8,2.1)
.. controls (.8,2.7) and (2.3,2.2) .. (3.3,1.2)
.. controls (4.0,.3) and (3.8,-.9) .. (2.8,-1.8)
.. controls (1.8,-2.4) and (.2,-2.2) .. (-1.2,-1.9)
.. controls (-2.2,-1.7) and (-3.0,-2.0) .. (-3.2,-1.6);

\coordinate (theta)  at (-1.5,0.7);
\coordinate (thetap) at (2.75,-0.45);

\coordinate (c1) at (1,1.45);
\coordinate (c2) at (1.65,0.55);

\path
(theta) .. controls (c1) and (c2) .. (thetap)
coordinate[pos=.20] (m1)
coordinate[pos=.40] (m2)
coordinate[pos=.60] (m3)
coordinate[pos=.80] (m4);

\fill[tangentplane]
(-3.34,-0.53) -- (-0.59,-0.25) -- (0.12,1.64) -- (-2.63,1.36) -- cycle;
\draw[tangentborder]
(-3.34,-0.53) -- (-0.59,-0.25) -- (0.12,1.64) -- (-2.63,1.36) -- cycle;

\node[tangentlabel] at (-2.55,1.78) {$T_{x}\mathcal M$};

\fill[tangentplane]
(1.2,-0.4) -- (3.64,-2.62) -- (4.1,-0.9) -- (1.78,1.20) -- cycle;
\draw[tangentborder]
(1.2,-0.4) -- (3.64,-2.62) -- (4.1,-0.9) -- (1.78,1.20) -- cycle;

\node[tangentlabel] at (4.3,-0.2) {$T_{y}\mathcal M$};

\draw[geodesic] (theta) .. controls (c1) and (c2) .. (thetap);

\node[below,text=black] at (0.75,0.85) {$\gamma$};

\draw[vec]
(theta) -- ++({\veclen*(0.55)},{\veclen*(0.38)})
node[midway,above,text=vectorcolor] {$\xi$};

\draw[fadedvec] (m1) -- ++({\veclen*(0.60)},{\veclen*(0.24)});
\draw[fadedvec] (m2) -- ++({\veclen*(0.66)},{\veclen*(0.10)});
\draw[fadedvec] (m3) -- ++({\veclen*(0.72)},{\veclen*(-0.04)});
\draw[fadedvec] (m4) -- ++({\veclen*(0.76)},{\veclen*(-0.16)});

\draw[transportedvec]
(thetap) -- ++({\veclen*(0.78)},{\veclen*(-0.22)})
node[midway,below,text=black]
{$\mathcal{P}_{x\to y}^{\gamma}\xi$};

\fill[black] (theta) circle (2.2pt);
\fill[black] (thetap) circle (2.2pt);

\node[above left] at (theta) {$x$};
\node[below] at (thetap) {$y$};

\node[below right] at (1.0,-2.3) {$\mathcal M$};

\end{tikzpicture}

%% file: inputs/appendix/son.tex
\begin{proposition}[Block-diagonal product structure]\label{prop:son_block_identification}
Let $n_\ell=\sum_{b=1}^{B} n_b$. The set of block-diagonal rotations
$
\mathcal{B}_\ell
:=
\left\{
\operatorname{diag}(R_1,\ldots,R_B)
\;\middle|\;
R_b\in\mathrm{SO}(n_b)
\right\}
\subseteq \mathrm{SO}(n_\ell)
$
is naturally identified with the product manifold
$
\prod_{b=1}^{B}\mathrm{SO}(n_b).
$
\end{proposition}

\begin{proof}[Proof (Proposition~\ref{prop:son_block_identification})]
Let $\mathcal{V}:=\bigoplus_{b=1}^{B}\mathbb{R}^{n_b\times n_b}$ and define the linear maps
\begin{align*}
\Phi_\ell&:\mathcal{V}\to\mathbb{R}^{n_\ell\times n_\ell}, &
\Phi_\ell(A_1,\ldots,A_B)&=\operatorname{diag}(A_1,\ldots,A_B),\\
\pi&:\mathbb{R}^{n_\ell\times n_\ell}\to\mathcal{V}, &
\pi(A)&=(A_{11},\ldots,A_{BB}),
\end{align*}
where $A_{bb}$ denotes the $b$-th diagonal block of $A$ under the partition $n_\ell=\sum_b n_b$, so that $\pi\circ\Phi_\ell=\mathrm{id}_{\mathcal{V}}$. Writing $G:=\prod_{b=1}^{B}\mathrm{SO}(n_b)$, it suffices to show:
(i) $\Phi_\ell$ maps $G$ bijectively onto $\mathcal{B}_\ell$,
(ii) $\mathcal{B}_\ell$ is an embedded submanifold of $\mathrm{SO}(n_\ell)$, and
(iii) $\Phi_\ell|_G$ and its inverse are smooth.

\noindent\textit{(i).} For $R=\Phi_\ell(R_1,\ldots,R_B)$ we have $R^\top R=\operatorname{diag}(R_b^\top R_b)_b$ and $\det R=\prod_b\det R_b$, so $R_b\in\mathrm{SO}(n_b)$ for all $b$ implies $R\in\mathrm{SO}(n_\ell)$, whence $\Phi_\ell(G)=\mathcal{B}_\ell$. Injectivity is immediate from $\pi\circ\Phi_\ell=\mathrm{id}_{\mathcal{V}}$.

\noindent\textit{(ii).} The map $\Phi_\ell$ is multiplicative, so by (i) $\mathcal{B}_\ell$ is a subgroup of $\mathrm{SO}(n_\ell)$. It is closed in $\mathrm{SO}(n_\ell)$, being the intersection of $\mathrm{SO}(n_\ell)$ with the zero set of the continuous map $\mathbb{R}^{n_\ell\times n_\ell}\to\mathbb{R}^{n_\ell\times n_\ell}$, $A\mapsto A-\Phi_\ell(\pi(A))$, which vanishes exactly on the block-diagonal matrices. Cartan's closed-subgroup theorem \citep{hall2015lie} gives the claim, and likewise makes $G\subseteq\mathcal{V}$ embedded.

\noindent\textit{(iii).} Both $\Phi_\ell|_G$ and $(\Phi_\ell|_G)^{-1}=\pi|_{\mathcal{B}_\ell}$ are restrictions of linear maps to embedded submanifolds, hence smooth.

\noindent
Therefore $\Phi_\ell|_G$ is a diffeomorphism and an isomorphism of Lie groups $\prod_{b=1}^{B}\mathrm{SO}(n_b)\cong\mathcal{B}_\ell$.
\end{proof}

In practice, Proposition~\ref{prop:son_block_identification} is useful in computational terms, since it allows us to compute geodesics and parallel transport independently per block, and later apply block concatenation.

We now introduce the Lie algebra and tangent spaces of $\mathrm{SO}(n)$, and their identification through left trivialization.

\begin{definition}[Lie algebra $\mathfrak{so}(n)$]\label{def:lie_algebra_son}
\citep{hall2015lie, helgason2001differential}.
The Lie algebra of $\mathrm{SO}(n)$ is the tangent space at the identity, $\mathfrak{so}(n) = T_{I} \mathrm{SO}(n)$, realized as the space of skew-symmetric matrices
\begin{equation}
    \mathfrak{so}(n) = \bigl\{\, \Omega \in \mathbb{R}^{n \times n} \;\big|\; \Omega^\top = -\Omega \,\bigr\},
\end{equation}
equipped with the matrix commutator bracket $[\Omega_1, \Omega_2] = \Omega_1 \Omega_2 - \Omega_2 \Omega_1$.
The exponential map $\exp: \mathfrak{so}(n) \to \mathrm{SO}(n)$, $\Omega \mapsto e^{\Omega}$, is surjective since $\mathrm{SO}(n)$ is compact and connected.
\end{definition}

\begin{proposition}[Tangent space of $\mathrm{SO}(n)$]\label{prop:tangent_space_son}
\citep[Example 3.5.3]{absil2008optimizationmatrixmanifolds}.
For $R \in \mathrm{SO}(n)$, the tangent space is
\begin{equation*}
T_R\mathrm{SO}(n)
=
\{
R\Omega : \Omega \in \mathfrak{so}(n)
\}.
\end{equation*}
\end{proposition}

\begin{proof}[Proof (Proposition~\ref{prop:tangent_space_son})]
($\subseteq$) Let $\gamma$ be a smooth curve in $\mathrm{SO}(n)$ with $\gamma(0) = R$.
Differentiating $\gamma(t)^\top \gamma(t) = I$ at $t = 0$ gives
$\dot\gamma(0)^\top R + R^\top \dot\gamma(0) = 0$, so $A := R^\top \dot\gamma(0)$
is skew-symmetric and $\dot\gamma(0) = RA$.

($\supseteq$) Let $A^\top = -A$. Then $\gamma(t) = R\exp(tA)$ satisfies
$\exp(tA)^\top \exp(tA) = \exp(-tA)\exp(tA) = I$ and
$\det \exp(tA) = e^{t\operatorname{tr} A} = 1$, so $\gamma$ is a curve in $\mathrm{SO}(n)$
with $\gamma(0) = R$ and $\dot\gamma(0) = RA$.
\end{proof}

\begin{definition}[Left trivialization on $\mathrm{SO}(n)$]\label{def:left_trivialization}
\citep{duistermaat1999lie, absil2008optimizationmatrixmanifolds, lezcanocasado2019trivializations}.
Left trivialization is the family of linear isomorphisms
\begin{equation}
    L_R : T_R\,\mathrm{SO}(n) \to \mathfrak{so}(n),
    \qquad \xi \mapsto \Omega = R^{-1} \xi = R^\top \xi.
\end{equation}
Thus every tangent vector $\xi \in T_R\,\mathrm{SO}(n)$ is represented by its
left-trivialized form $\Omega = R^\top \xi \in \mathfrak{so}(n)$, with inverse $\xi = R\Omega$.
This identifies every tangent space $T_R\,\mathrm{SO}(n)$ with the single vector space
$\mathfrak{so}(n) \cong \mathbb{R}^{n(n-1)/2}$, allowing tensors defined pointwise on
$\mathrm{SO}(n)$ (e.g.\ the Hessian or Fisher information at $R$) to be expressed as
operators on $\mathfrak{so}(n)$.
\end{definition}

Finally, we state and prove the geodesic distance on $\mathrm{SO}(n)$.

\begin{proposition}[Geodesic distance on $\mathrm{SO}(n)$]\label{prop:geodesic_distance_son}
Let $\exp$ and $\log$ denote the matrix exponential and matrix logarithm, respectively. Equip $\mathrm{SO}(n)$ with the bi-invariant metric $g_R(U,V)=\tfrac{1}{2}\operatorname{tr}(U^\top V)$. Let $R_0\in\mathrm{SO}(n)$ and let $R_1$ belong to a convex normal neighborhood of $R_0$. Then the unique minimizing geodesic from $R_0$ to $R_1$ is $\gamma(t)=R_0\exp(t\Omega)$, where $\Omega=\log(R_0^\top R_1)\in\mathfrak{so}(n)$, and $d(R_0,R_1)=\tfrac{1}{\sqrt{2}}\|\log(R_0^\top R_1)\|_F$.
\end{proposition}

\begin{proof}[Proof (Proposition~\ref{prop:geodesic_distance_son})]
For a bi-invariant metric, the Levi--Civita connection satisfies $\nabla_XY=\frac12[X,Y]$ for left-invariant vector fields. Hence, for every $\Omega\in\mathfrak{so}(n)$, the one-parameter subgroup $\eta(t)=\exp(t\Omega)$ satisfies $\nabla_{\dot\eta}\dot\eta=\frac12[\Omega,\Omega]=0$ and is therefore the geodesic through $I$ with initial velocity $\Omega$. Since left multiplication by $R_0$ is an isometry, it maps geodesics to geodesics, so the geodesic starting at $R_0$ with initial velocity $R_0\Omega$ is $\gamma(t)=R_0\exp(t\Omega)$.

Because $R_1$ lies in a convex normal neighborhood of $R_0$, the Riemannian logarithm $\operatorname{Log}_{R_0}(R_1)$ is uniquely defined, and the radial geodesic $t\mapsto\operatorname{Exp}_{R_0}(t\operatorname{Log}_{R_0}(R_1))$ is the unique length-minimizing geodesic joining $R_0$ to $R_1$. Since $\operatorname{Exp}_{R_0}(R_0\Omega)=R_0\exp(\Omega)$, the endpoint condition gives $\exp(\Omega)=R_0^\top R_1$, hence $\Omega=\log(R_0^\top R_1)$.

Moreover, $\dot\gamma(t)=\gamma(t)\Omega$, and therefore $g_{\gamma(t)}(\dot\gamma(t),\dot\gamma(t))=\tfrac{1}{2}\operatorname{tr}(\Omega^\top\Omega)=\tfrac{1}{2}\|\Omega\|_F^2$. Thus $\gamma$ has constant speed $\tfrac{1}{\sqrt{2}}\|\Omega\|_F$, so its length is $L(\gamma)=\int_0^1\tfrac{1}{\sqrt{2}}\|\Omega\|_F\,dt=\tfrac{1}{\sqrt{2}}\|\Omega\|_F$. Since $\gamma$ is minimizing, $d(R_0,R_1)=L(\gamma)=\tfrac{1}{\sqrt{2}}\|\log(R_0^\top R_1)\|_F$.
\end{proof}

%% file: inputs/appendix/oft.tex
Orthogonal Finetuning (OFT) \citep{qiu2023controlling} parametrizes task adaptation by constraining weight updates to orthogonal rotations, thereby preserving the geometry of each layer while learning task-specific transformations.
The parameters of our finetune will be elements of the special orthogonal group, see $\mathrm{SO}(n)$.

\begin{restatable}[Special Orthogonal Group $\mathrm{SO}(n)$]{definition}{specialorthogonalgroup}
\label{def:special-orthogonal-group}
\citep{hall2015lie}.
The special orthogonal group is the real matrix Lie group of dimension $d = n(n-1)/2$, embedded in $\mathbb{R}^{n \times n}$,
\begin{equation}
    \mathrm{SO}(n)
    =
    \bigl\{\,
        R \in \mathbb{R}^{n \times n}
        \;\big|\;
        R^\top R = I,\ |R| = 1
    \,\bigr\}.
\end{equation}
\end{restatable}

Let the pretrained neural network contain $L$ layers, and let $\mathcal{A}_\ell$ denote the set of adapted linear modules of layer $\ell$, such as the attention and feed-forward projections. Each adapted matrix is thus indexed by a pair $(\ell,m)$ with $\ell\in\{1,\ldots,L\}$ and $m\in\mathcal{A}_\ell$, and has weights
$
\theta^{(\ell,m)}_{\mathrm{LLM}} \in \mathbb{R}^{n_{\ell,m}\times p_{\ell,m}}.
$
We drop the module index whenever a statement holds for every adapted matrix.

\begin{wrapfigure}[11]{r}{0.35\textwidth}
    \centering
    \vspace{-1em}
    \resizebox{0.3\textwidth}{!}{
        \input{figures/latex/son_matrix}
    }
    \caption{
    $\mathrm{SO}(n_{\ell,m})$ block matrix, with $B^{(\ell,m)}$ blocks.
    }
    \label{fig:son_matrix}
    \vspace{-0.5em}
\end{wrapfigure}
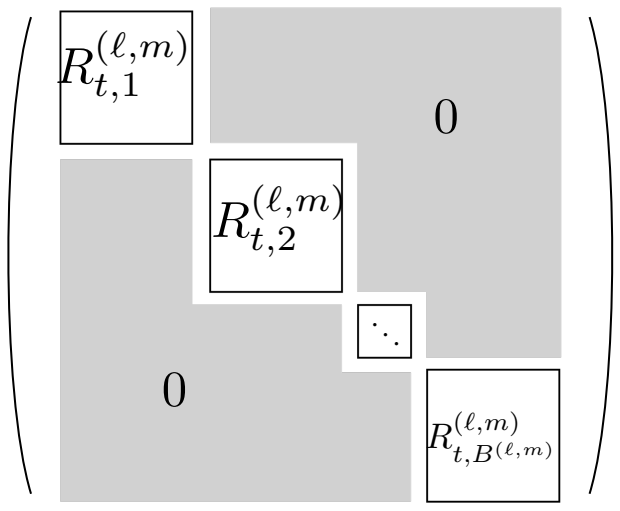
\paragraph{Vanilla OFT.}
Vanilla OFT associates, for a given task $t$, with each adapted matrix $(\ell,m)$ a trainable rotation
$ R^{(\ell,m)}_t\in\mathrm{SO}(n_{\ell,m})$,
which acts on the output dimension of $\theta^{(\ell,m)}_{\mathrm{LLM}}$ by left multiplication,
\begin{equation*}
    \theta^{(\ell,m)}_t = R^{(\ell,m)}_t \theta^{(\ell,m)}_{\mathrm{LLM}},
    \qquad
    R^{(\ell,m)}_t \in \mathrm{SO}(n_{\ell,m}).
\end{equation*}
In practice, we choose $R^{(\ell,m)}_t$ to be block diagonal,
$
R^{(\ell,m)}_t
=
\operatorname{diag}\bigl(R^{(\ell,m)}_{t,1},\ldots,R^{(\ell,m)}_{t,B^{(\ell,m)}}\bigr)
$, with $R^{(\ell,m)}_{t,b}\in\mathrm{SO}\bigl(n^{(\ell,m)}_b\bigr)$ and $\sum_{b=1}^{B^{(\ell,m)}} n^{(\ell,m)}_b = n_{\ell,m}$, so that each block rotates a lower-dimensional subspace independently, see Figure~\ref{fig:son_matrix}.
The number of blocks $B^{(\ell,m)}$ and their sizes $n^{(\ell,m)}_b$ depend on both the layer and the module: a target block size is fixed and every adapted matrix is split into as many blocks as its output dimension allows, so narrower modules carry fewer blocks.
Thus, the complete set of trainable parameters for task $t$ is
$
R_t
=
\bigl(
R^{(\ell,m)}_{t,b}
\bigr)_{\ell,m,b}
\in
\prod_{\ell=1}^{L}
\prod_{m\in\mathcal{A}_\ell}
\prod_{b=1}^{B^{(\ell,m)}}\mathrm{SO}\bigl(n^{(\ell,m)}_b\bigr).
$
This identification of the block-diagonal rotations of a single matrix with a product of small special orthogonal groups is stated precisely in Proposition~\ref{prop:son_block_identification} of Appendix~\ref{appendix:background}.

\paragraph{GSOFT.} Group-and-Shuffle Orthogonal Finetuning (GSOFT) \citep{gorbunov2024group} replaces the single block-diagonal OFT rotation of an adapted matrix by a structured orthogonal matrix obtained from alternating block-diagonal rotations and permutations. For each pretrained matrix $\theta^{(\ell,m)}_{\mathrm{LLM}}$, GSOFT applies
\begin{equation*}
    \theta^{(\ell,m)}_t
    =
    R^{(\ell,m)}_t \theta^{(\ell,m)}_{\mathrm{LLM}},
    \qquad
    R^{(\ell,m)}_t
    =
    (P^{(\ell,m)})^\top R^{(\ell,m)}_{t,\mathrm{left}}
    P^{(\ell,m)}
    R^{(\ell,m)}_{t,\mathrm{right}}
    P^{(\ell,m)}_R
    \in \mathrm{SO}(n_{\ell,m}).
\end{equation*}
Given
$
    R^{(\ell,m)}_{t,\mathrm{left},b},
    R^{(\ell,m)}_{t,\mathrm{right},b}
    \in \mathrm{SO}\bigl(n^{(\ell,m)}_b\bigr),
$
$$
    R^{(\ell,m)}_{t,\mathrm{left}}
    =
    \operatorname{diag}
    \bigl(
    R^{(\ell,m)}_{t,\mathrm{left},1},
    \ldots,
    R^{(\ell,m)}_{t,\mathrm{left},B^{(\ell,m)}}
    \bigr),
    \qquad
    R^{(\ell,m)}_{t,\mathrm{right}}
    =
    \operatorname{diag}
    \bigl(
    R^{(\ell,m)}_{t,\mathrm{right},1},
    \ldots,
    R^{(\ell,m)}_{t,\mathrm{right},B^{(\ell,m)}}
    \bigr).
$$
The permutations shuffle coordinates between the two block-diagonal factors, allowing information to mix across blocks while preserving parameter efficiency. Thus, unlike standard OFT, which keeps the rotation block-wise independent, GSOFT can represent denser orthogonal transformations using a small number of trainable block rotations.

%% file: figures/latex/son_matrix.tex
\begin{tikzpicture}

\node[inner sep=0pt,anchor=south west] (img) at (0,0)
  {\includegraphics[width=0.75\textwidth]{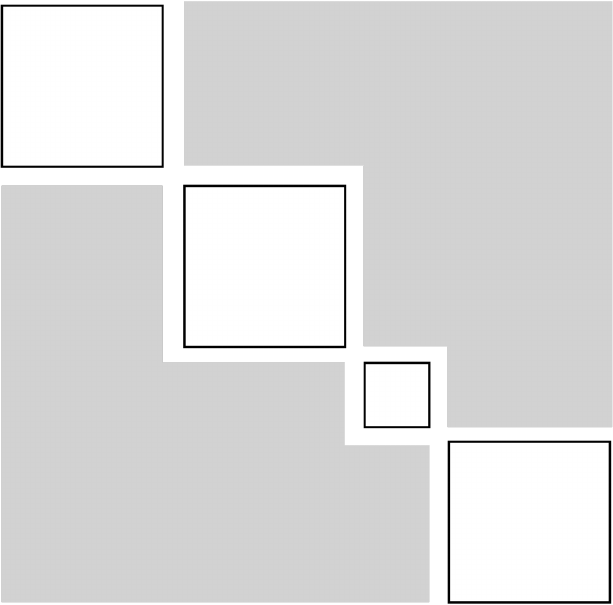}};

\begin{scope}[x={(img.south east)},y={(img.north west)}]

\draw[black,very thick]
  (-0.055,0.98)
  .. controls (-0.115,0.78) and (-0.115,0.22) ..
  (-0.055,0.02);

\draw[black,very thick]
  (1.055,0.98)
  .. controls (1.115,0.78) and (1.115,0.22) ..
  (1.055,0.02);

\node[scale=3] at (0.13,0.88) {$R^{(\ell,m)}_{t,1}$};
\node[scale=3] at (0.44,0.57) {$R^{(\ell,m)}_{t,2}$};
\node[scale=2.1] at (0.86,0.13) {$R^{(\ell,m)}_{t,B^{(\ell,m)}}$};

\node[scale=3] at (0.77,0.78) {$0$};
\node[scale=3] at (0.23,0.23) {$0$};

\node[scale=1.8] at (0.65,0.36) {$\mathbf{\ddots}$};

\end{scope}

\end{tikzpicture}

%% file: inputs/appendix/oft_specs.tex
For each model used in the experiments, we report how the adapter matrices are split into blocks, that is the number of blocks $B^{(\ell,m)}$ and the block sizes $n^{(\ell,m)}_b$ that determine the dimension of the manifold $\mathcal M$.

\paragraph{Language models.} Table~\ref{tab:oft_llm} lists the block structure of the adapters of \textit{Qwen~2.5~3B} and \textit{Llama~3.1~8B}. All blocks have size $32$, and the block count varies across modules: the feed-forward down-projection is wider than the remaining adapted matrices and therefore carries substantially more blocks.

\input{_tables/oft_specs_llm}

\paragraph{Stable Diffusion XL.} Table~\ref{tab:oft_sdxl} lists the same information for \sdxl\unskip, where the adapters are attached only to the attention projections of the U-Net transformer blocks and the block sizes differ across the resolution stages.

\input{_tables/oft_specs_sdxl}

%% file: _tables/oft_specs_llm.tex
\begin{table}[htbp]
\centering
\caption{
Distribution of OFT adapter parameters for LLMs.
Each adapter is a block-diagonal rotation with blocks in $\mathrm{SO}\bigl(n^{(\ell,m)}_b\bigr)$, contributing $B^{(\ell,m)}\,n^{(\ell,m)}_b\bigl(n^{(\ell,m)}_b-1\bigr)/2$ trainable parameters, with the last row reporting the total across all adapters and layers. Note that the block count $B^{(\ell,m)}$ varies across modules.
}
\label{tab:oft_llm}
\small
\setlength{\tabcolsep}{6pt}
\renewcommand{\arraystretch}{1.08}
\begin{tabular}{lcc}
\toprule
& \multicolumn{2}{c}{Shape per layer $\bigl(B^{(\ell,m)},n^{(\ell,m)}_b,n^{(\ell,m)}_b\bigr)$} \\
\cmidrule(lr){2-3}
Adapter & Qwen~2.5~3B & Llama~3.1~8B \\
\midrule
$W_Q^{(\ell)},W_K^{(\ell)},W_V^{(\ell)},W_O^{(\ell)},W_{\mathrm{gate}}^{(\ell)},W_{\mathrm{up}}^{(\ell)}$
                            & $(64,32,32)$  & $(128,32,32)$ \\
$W_{\mathrm{down}}^{(\ell)}$ & $(344,32,32)$ & $(448,32,32)$ \\
\midrule
Transformer layers & 36 & 32 \\
Independent parameters $n^{(\ell,m)}_b\bigl(n^{(\ell,m)}_b-1\bigr)/2$ & 12{,}999{,}168 & 19{,}300{,}352 \\
\bottomrule
\end{tabular}
\end{table}

%% file: _tables/oft_specs_sdxl.tex
\begin{table}[htbp]
\centering
\caption{OFT parameters in the Stable Diffusion~XL Base~1.0 adapter. OFT is attached to
the four attention projections of every transformer block inside the U-Net, in both the
self-attention and the text-conditioned cross-attention modules. $W_Q^{(\ell)},
W_K^{(\ell)}, W_V^{(\ell)}$ produce the attention representations and $W_O^{(\ell)}$ maps
the attended features back to the block dimension. In cross-attention the key and value
projections act on the prompt embedding rather than on the image latents, which is why
$W_K^{(\ell)}$ and $W_V^{(\ell)}$ additionally carry the $(32,64,64)$ shape while
$W_Q^{(\ell)}$ and $W_O^{(\ell)}$ do not. Shapes are $\bigl(B^{(\ell,m)},n^{(\ell,m)}_b,n^{(\ell,m)}_b\bigr)$, the block structure
of the rotation, and each adapted projection also owns one scale vector.}
\label{tab:oft_sdxl}
\small
\setlength{\tabcolsep}{6pt}
\renewcommand{\arraystretch}{1.08}
\begin{tabular}{lcccc}
\toprule
& \multicolumn{3}{c}{Tensors of shape} & \\
\cmidrule(lr){2-4}
Adapter & $(32,64,64)$ & $(32,40,40)$ & $(32,20,20)$ & Total \\
\midrule
$W_Q^{(\ell)},W_O^{(\ell)}$ & --  & 240 & 40 & 280 \\
$W_K^{(\ell)},W_V^{(\ell)}$ & 140 & 120 & 20 & 280 \\
\midrule
\multicolumn{4}{l}{OFT tensors (downsampling 384, middle 160, upsampling 576)} & 1{,}120 \\
\multicolumn{4}{l}{Scale tensors ($480$ of width $1280$, $80$ of width $640$)} & 560 \\
\multicolumn{4}{l}{Expanded entries} & 75{,}100{,}160 \\
\multicolumn{4}{l}{Scale values} & 665{,}600 \\
\bottomrule
\end{tabular}
\end{table}

%% file: inputs/appendix/methodological_background.tex
In this section we dive further into the specific form that the different methods in AI literature take in our work.
This gives a better perspective on how we define a generative model as belonging to a Riemannian manifold. 

\subsubsection{Llama 3.1 8B, Qwen 2.5 3B and Stable Diffusion XL Base 1.0}\label{appendix:preliminaries:methodological_background:llama_qwen_sdxl}

We test our method across two domains that both rely on a transformer backbone \citep{vaswani2017attention}.
In the text domain we use two Large Language Models (LLMs), \textit{Llama~3.1~8B} \citep{grattafiori2024llama3herdmodels} and \textit{Qwen~2.5~3B} \citep{qwen2025qwen25technicalreport}, decoder only transformers that generate text by predicting the next token step after step \citep{radford2018improving} and whose computation is dominated by attention blocks, where dense linear projections map each token into query, key and value representations that mix information across the sequence \citep{vaswani2017attention}.

In the vision domain we use \textit{Stable Diffusion~XL Base~1.0 (SDXL)} \citep{podell2024sdxl}, a latent diffusion model \citep{rombach2021highresolution} that generates images by denoising over many steps \citep{ho2020ddpm} in the compressed latent space of an autoencoder rather than in pixel space, which makes generation far cheaper.
The denoiser is a U-Net \citep{ronneberger2015unet}, a convolutional network whose stages are interleaved with transformer blocks that carry the same kind of attention projections found in the language models and inject the text prompt through cross attention \citep{rombach2021highresolution}.

\paragraph{Attention mechanism \citep{vaswani2017attention} and Gated Feed Forward.}
Both domains share the same transformer building block, sketched in Figure~\ref{fig:model-architectures}.
In the attention module of layer $\ell$, the projections $W_Q^{(\ell)}, W_K^{(\ell)}, W_V^{(\ell)}$ map each token representation $x$ into query, key and value representations, which are combined per head by scaled dot-product attention, with $d_k$ the head dimension.
The output projection $W_O^{(\ell)}$ then recombines the concatenated head outputs, letting each token gather information from the rest of the sequence.
In the language models, a feed-forward module follows, where $W_{\mathrm{gate}}^{(\ell)}$ and $W_{\mathrm{up}}^{(\ell)}$ lift the token to a wider intermediate dimension with a SwiGLU gating, and $W_{\mathrm{down}}^{(\ell)}$ projects back down, with $\odot$ the element-wise product,

\noindent
\begin{minipage}[c]{0.52\textwidth}
\centering
\adjustbox{max width=\linewidth}{$\displaystyle
    \mathrm{Attn}(x) = \mathrm{softmax}\!\left(\frac{\big(x W_Q^{(\ell)}\big)\big(x W_K^{(\ell)}\big)^{\!\top}}{\sqrt{d_k}}\right) x W_V^{(\ell)},
$}
\end{minipage}
\hfill
\begin{minipage}[c]{0.46\textwidth}
\centering
\adjustbox{max width=\linewidth}{$\displaystyle
    \mathrm{FFN}(x) = \Big( \mathrm{SiLU}\big(x W_{\mathrm{gate}}^{(\ell)}\big) \odot x W_{\mathrm{up}}^{(\ell)} \Big) W_{\mathrm{down}}^{(\ell)}.
$}
\end{minipage}

\vspace{0.5em}
\noindent
\llama and \qwen stack such blocks and adapt all seven matrices in every layer $\ell$, whereas in \sdxl adapters are applied only to the attention projections of the UNet transformer blocks.
There, self-attention derives queries, keys and values from the image latents, while cross-attention derives queries from the latents and keys and values from the text prompt embeddings, conditioning generation on the prompt.

\input{figures/latex/models}

To give a sense of the dimension of the $\mathrm{SO(n)}$ manifolds at hand, most adapted matrices of \qwen have block structure $\bigl(B^{(\ell,m)},n^{(\ell,m)}_b,n^{(\ell,m)}_b\bigr)=(64,32,32)$ and those of \llama $(128,32,32)$, the exception being the wider feed-forward down-projection, which carries more blocks. Complete block counts and sizes for both LLMs and for SDXL are in Table~\ref{tab:oft_llm} and Table~\ref{tab:oft_sdxl} of Appendix~\ref{appendix:oft_specs}.

\paragraph{Product Manifolds.}
So far we have described the adapted projections one matrix at a time, but fine-tuning acts on all of them jointly. To treat the collection of adapted matrices as a single geometric object, we use the notion of a product manifold, which equips the Cartesian product of the individual manifolds with a smooth structure whose topology is the product topology, see Definition~\ref{def:product_manifold} in Appendix~\ref{appendix:background}.

The construction extends by induction to any finite number of factors, which lets us describe the full set of adapted matrices at once. In the language models, the adapted modules of layer $\ell$ are
$
    \mathcal{A}_\ell
    =
    \bigl\{
        W_Q, W_K, W_V, W_O,
        W_{\mathrm{gate}}, W_{\mathrm{up}}, W_{\mathrm{down}}
    \bigr\},
$
while in \sdxl $\mathcal{A}_\ell$ contains only the attention projections $\bigl\{W_Q, W_K, W_V, W_O\bigr\}$ of the UNet transformer blocks. Since these modules have different output dimensions, their block counts $B^{(\ell,m)}$ differ as well.

For the cases OFT and GSOFT, Proposition~\ref{prop:son_block_identification} identifies the block-diagonal rotations of a single matrix with a product of small special orthogonal groups, and Definition~\ref{def:product_manifold} then assembles these across matrices and layers.
The permutation matrices $P^{(\ell,m)}$ are fixed and therefore do not contribute additional trainable parameters.
Merging finetuned models then amounts to combining points on $\mathcal M$, and since each rotation is a separate factor of the product, the operation respects the geometry of every projection individually.

\noindent
\begin{minipage}[c]{0.48\linewidth}
  \centering
  \textit{(OFT)}\quad
  $\displaystyle
  \prod_{\ell=1}^{L}
  \prod_{m\in\mathcal{A}_\ell}
  \prod_{b=1}^{B^{(\ell,m)}}\mathrm{SO}\bigl(n^{(\ell,m)}_b\bigr)$,
\end{minipage}
\hfill
\begin{minipage}[c]{0.48\linewidth}
  \centering
  \textit{(GSOFT)}\quad
  $\displaystyle
  \prod_{\ell=1}^{L}
  \prod_{m\in\mathcal{A}_\ell}
  \left(
  \prod_{b=1}^{B^{(\ell,m)}}\mathrm{SO}\bigl(n^{(\ell,m)}_b\bigr)
  \right)^{2}$.
\end{minipage}

%% file: figures/latex/models.tex
\definecolor{llamablue}{RGB}{226,239,252}
\definecolor{llamastroke}{RGB}{72,128,184}
\definecolor{qwgreen}{RGB}{235,246,225}
\definecolor{qwstroke}{RGB}{104,153,65}
\definecolor{sdpurple}{RGB}{241,232,249}
\definecolor{sdstroke}{RGB}{132,87,169}
\definecolor{sdblue}{RGB}{208,232,247}
\definecolor{sdyellow}{RGB}{250,232,179}

\tikzset{
    block/.style={
        draw,
        rounded corners=2pt,
        minimum width=3.3cm,
        minimum height=0.8cm,
        text width=2.9cm,
        align=center,
        font=\small,
        inner sep=3pt
    },
    smallblock/.style={
        draw,
        rounded corners=2pt,
        minimum width=3.5cm,
        minimum height=1.35cm,
        text width=3.2cm,
        align=center,
        font=\scriptsize,
        inner sep=3pt
    },
    layerbox/.style={
        draw,
        rounded corners=3pt,
        minimum width=1.75cm,
        minimum height=0.75cm,
        align=center,
        font=\small,
        inner sep=3pt
    },
    flow/.style={
        -{Latex[length=2mm]},
        thick
    },
    residual/.style={
        -{Latex[length=2mm]},
        thick,
        rounded corners=3pt
    },
    oftbadge/.style={
        draw=sdstroke,
        fill=sdyellow,
        minimum size=0.24cm,
        inner sep=0pt
    },
    oftmat/.pic={
        \draw[draw=sdstroke, fill=sdyellow]
        (-0.24,-0.24) rectangle (0.24,0.24);

        \fill[sdstroke!70]
        (-0.20,0.04) rectangle (-0.04,0.20);

        \fill[sdstroke!70]
        (-0.08,-0.08) rectangle (0.08,0.08);

        \fill[sdstroke!70]
        (0.04,-0.20) rectangle (0.20,-0.04);
    },
    permutedoftmat/.pic={
        \draw[draw=sdstroke, fill=white]
        (-1.42,-0.24) rectangle (-0.94,0.24);

        \fill[sdstroke!70]
        (-1.38,-0.20) rectangle (-1.30,-0.12);

        \fill[sdstroke!70]
        (-1.26,0.12) rectangle (-1.18,0.20);

        \fill[sdstroke!70]
        (-1.14,-0.08) rectangle (-1.06,0);

        \fill[sdstroke!70]
        (-1.06,0.04) rectangle (-0.98,0.12);

        \draw[draw=sdstroke, fill=sdyellow]
        (-0.82,-0.24) rectangle (-0.34,0.24);

        \fill[sdstroke!70]
        (-0.78,0.04) rectangle (-0.62,0.20);

        \fill[sdstroke!70]
        (-0.66,-0.08) rectangle (-0.50,0.08);

        \fill[sdstroke!70]
        (-0.54,-0.20) rectangle (-0.38,-0.04);

        \draw[draw=sdstroke, fill=white]
        (-0.24,-0.24) rectangle (0.24,0.24);

        \fill[sdstroke!70]
        (-0.20,-0.20) rectangle (-0.12,-0.12);

        \fill[sdstroke!70]
        (-0.08,0.12) rectangle (0,0.20);

        \fill[sdstroke!70]
        (0.04,-0.08) rectangle (0.12,0);

        \fill[sdstroke!70]
        (0.12,0.04) rectangle (0.20,0.12);

        \draw[draw=sdstroke, fill=sdyellow]
        (0.34,-0.24) rectangle (0.82,0.24);

        \fill[sdstroke!70]
        (0.38,0.04) rectangle (0.54,0.20);

        \fill[sdstroke!70]
        (0.50,-0.08) rectangle (0.66,0.08);

        \fill[sdstroke!70]
        (0.62,-0.20) rectangle (0.78,-0.04);

        \draw[draw=sdstroke, fill=white]
        (0.94,-0.24) rectangle (1.42,0.24);

        \fill[sdstroke!70]
        (0.98,0.12) rectangle (1.06,0.20);

        \fill[sdstroke!70]
        (1.10,-0.20) rectangle (1.18,-0.12);

        \fill[sdstroke!70]
        (1.22,0.04) rectangle (1.30,0.12);

        \fill[sdstroke!70]
        (1.30,-0.08) rectangle (1.38,0);
    },
    lqmat/.pic={
        \draw[draw=qwstroke, fill=qwgreen]
        (-0.24,-0.24) rectangle (0.24,0.24);

        \fill[llamastroke]
        (-0.20,0.04) rectangle (-0.04,0.20);

        \fill[llamastroke]
        (-0.08,-0.08) rectangle (0.08,0.08);

        \fill[llamastroke]
        (0.04,-0.20) rectangle (0.20,-0.04);
    },
    wmat/.style={
        draw,
        fill=white,
        minimum width=0.62cm,
        minimum height=0.5cm,
        inner sep=1pt,
        font=\tiny
    }
}

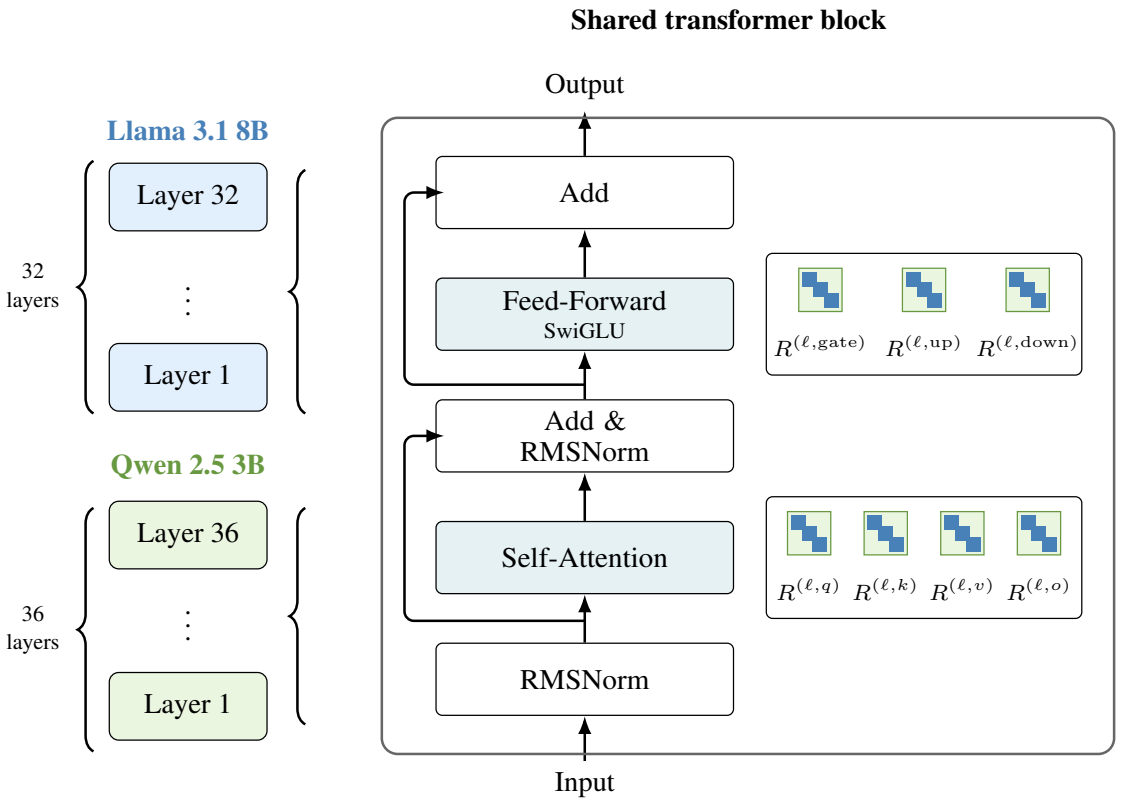
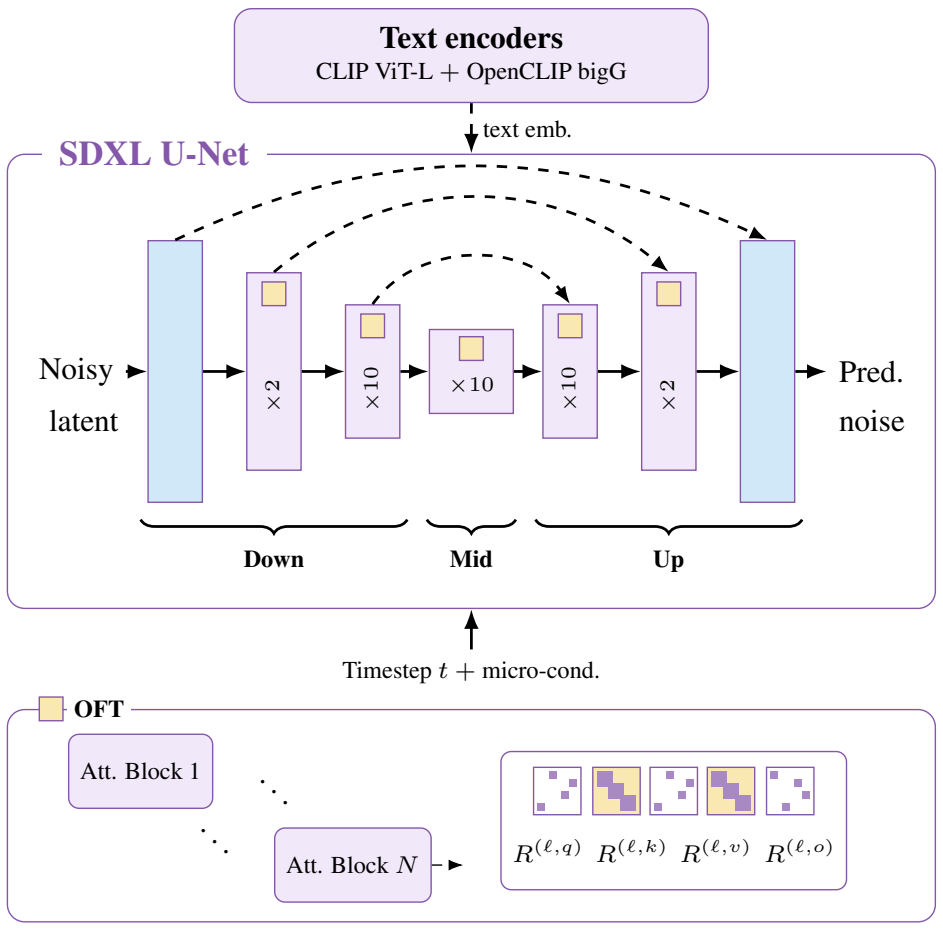
\begin{figure}[t]
\centering

\begin{subfigure}[b]{0.53\textwidth}
\centering
\resizebox{\linewidth}{!}{%
\begin{tikzpicture}[font=\small, x=1cm, y=1cm]

\draw[
    decorate,
    decoration={brace, amplitude=5pt},
    thick
]
(1.30,3.75) -- (1.30,6.45);

\draw[
    decorate,
    decoration={brace, amplitude=5pt},
    thick
]
(1.30,0.30) -- (1.30,2.70);

\node[layerbox, fill=qwgreen] (l1b) at (0,0.5)
{Layer 1};

\node at (0,1.5)
{$\vdots$};

\node[layerbox, fill=qwgreen] (l36b) at (0,2.4)
{Layer 36};

\draw[
    decorate,
    decoration={brace, amplitude=5pt},
    thick
]
(-1.05,0) -- (-1.05,2.70)
node[midway,left=7pt,align=center]
{\scriptsize 36\\[-1pt]\scriptsize layers};

\node[
    font=\bfseries\small,
    text=qwstroke,
    anchor=south
] at (0,2.90)
{Qwen 2.5 3B};

\node[layerbox, fill=llamablue] (l1a) at (0,4.15)
{Layer 1};

\node at (0,5.1)
{$\vdots$};

\node[layerbox, fill=llamablue] (l32a) at (0,6.15)
{Layer 32};

\draw[
    decorate,
    decoration={brace, amplitude=5pt},
    thick
]
(-1.05,3.75) -- (-1.05,6.55)
node[midway,left=7pt,align=center]
{\scriptsize 32\\[-1pt]\scriptsize layers};

\node[
    font=\bfseries\small,
    text=llamastroke,
    anchor=south
] at (0,6.65)
{Llama 3.1 8B};

\node[block, fill=white] (norm0) at (4.4,0.8)
{RMSNorm};

\node[block, fill=llamablue!65!qwgreen] (attn) at (4.4,2.15)
{Self-Attention};

\node[block, fill=white] (norm1) at (4.4,3.50)
{Add \& \\RMSNorm};

\node[block, fill=llamablue!65!qwgreen] (mlp) at (4.4,4.85)
{
    Feed-Forward\\[-1pt]
    \scriptsize SwiGLU
};

\node[block, fill=white] (norm2) at (4.4,6.20)
{Add};

\node[
    smallblock,
    fill=white,
    right=0.35cm of attn
] (attnmat) {};

\pic at ($(attnmat.center)+(-1.275,0.27)$)
{lqmat};

\node[font=\scriptsize]
at ($(attnmat.center)+(-1.275,-0.35)$)
{$R^{(\ell,q)}$};

\pic at ($(attnmat.center)+(-0.425,0.27)$)
{lqmat};

\node[font=\scriptsize]
at ($(attnmat.center)+(-0.425,-0.35)$)
{$R^{(\ell,k)}$};

\pic at ($(attnmat.center)+(0.425,0.27)$)
{lqmat};

\node[font=\scriptsize]
at ($(attnmat.center)+(0.425,-0.35)$)
{$R^{(\ell,v)}$};

\pic at ($(attnmat.center)+(1.275,0.27)$)
{lqmat};

\node[font=\scriptsize]
at ($(attnmat.center)+(1.275,-0.35)$)
{$R^{(\ell,o)}$};

\node[
    smallblock,
    fill=white,
    right=0.35cm of mlp
] (mlpmat) {};

\pic at ($(mlpmat.center)+(-1.15,0.27)$)
{lqmat};

\node[font=\scriptsize]
at ($(mlpmat.center)+(-1.15,-0.35)$)
{$R^{(\ell,\mathrm{gate})}$};

\pic at ($(mlpmat.center)+(0,0.27)$)
{lqmat};

\node[font=\scriptsize]
at ($(mlpmat.center)+(0,-0.35)$)
{$R^{(\ell,\mathrm{up})}$};

\pic at ($(mlpmat.center)+(1.15,0.27)$)
{lqmat};

\node[font=\scriptsize]
at ($(mlpmat.center)+(1.15,-0.35)$)
{$R^{(\ell,\mathrm{down})}$};

\node[font=\small, below=0.50cm of norm0] (input)
{Input};

\node[font=\small, above=0.50cm of norm2] (output)
{Output};

\draw[flow] (input) -- (norm0);
\draw[flow] (norm0) -- (attn)
    coordinate[pos=0.45] (attnbranch);
\draw[flow] (attn) -- (norm1);
\draw[flow] (norm1) -- (mlp)
    coordinate[pos=0.45] (mlpbranch);
\draw[flow] (mlp) -- (norm2);
\draw[flow] (norm2) -- (output);

\draw[residual]
(attnbranch)
-- ++(-2.0,0)
|- ($(norm1.west)+(0.10,0)$);

\draw[residual]
($(mlpbranch)+(0,-0.08)$)
-- ++(-2.0,0)
|- ($(norm2.west)+(0.10,0)$);

\coordinate (resL) at (2.50,3.50);

\node[
    draw=black!60,
    rounded corners=5pt,
    thick,
    fit={
        (norm0)
        (attn)
        (norm1)
        (mlp)
        (norm2)
        (attnmat)
        (mlpmat)
        (resL)
    },
    inner xsep=10pt,
    inner ysep=12pt
] (transformerbox) {};

\node[
    font=\bfseries\small,
    anchor=south
] at ($(output.north)+(1.6,0.25)$)
{Shared transformer block};

\end{tikzpicture}%
}
\caption{LLM architecture.}
\label{fig:llama-qwen-shared}
\end{subfigure}%
\hfill
\begin{subfigure}[b]{0.44\textwidth}
\centering
\resizebox{\linewidth}{!}{%
\begin{tikzpicture}[font=\small, x=1cm, y=1cm]

\node[
    draw=sdstroke,
    fill=sdpurple,
    rounded corners=5pt,
    minimum width=4.8cm,
    minimum height=0.95cm,
    align=center,
    inner sep=4pt
] (textenc) at (0,6.55)
{
    \textbf{Text encoders}\\[-1pt]
    \scriptsize CLIP ViT-L $+$ OpenCLIP bigG
};

\node[
    draw=sdstroke,
    rounded corners=5pt,
    minimum width=9.4cm,
    minimum height=4.6cm
] (unetbox) at (0,3.25) {};

\node[
    text=sdstroke,
    font=\bfseries,
    fill=white,
    inner xsep=5pt,
    anchor=west
] at ($(unetbox.north west)+(0.35,0)$)
{SDXL U-Net};

\draw[dashed, thick, -{Latex[length=2mm]}]
(textenc.south)
--
node[
    right=2pt,
    font=\scriptsize,
    fill=white,
    inner sep=1pt
]
{text emb.}
(unetbox.north);

\node[
    draw=sdstroke,
    fill=sdblue,
    minimum width=0.55cm,
    minimum height=2.65cm
] (d1) at (-3.0,3.35) {};

\node[
    draw=sdstroke,
    fill=sdpurple,
    minimum width=0.55cm,
    minimum height=2.0cm
] (d2) at (-2.0,3.35) {};

\node[
    draw=sdstroke,
    fill=sdpurple,
    minimum width=0.55cm,
    minimum height=1.35cm
] (d3) at (-1.0,3.35) {};

\node[
    draw=sdstroke,
    fill=sdpurple,
    minimum width=0.85cm,
    minimum height=0.85cm
] (mid) at (0,3.35) {};

\node[
    draw=sdstroke,
    fill=sdpurple,
    minimum width=0.55cm,
    minimum height=1.35cm
] (u3) at (1.0,3.35) {};

\node[
    draw=sdstroke,
    fill=sdpurple,
    minimum width=0.55cm,
    minimum height=2.0cm
] (u2) at (2.0,3.35) {};

\node[
    draw=sdstroke,
    fill=sdblue,
    minimum width=0.55cm,
    minimum height=2.65cm
] (u1) at (3.0,3.35) {};

\draw[flow] (d1) -- (d2);
\draw[flow] (d2) -- (d3);
\draw[flow] (d3) -- (mid);
\draw[flow] (mid) -- (u3);
\draw[flow] (u3) -- (u2);
\draw[flow] (u2) -- (u1);

\draw[
    dashed,
    thick,
    -{Latex[length=1.8mm]}
]
(d1.north) to[out=25,in=155] (u1.north);

\draw[
    dashed,
    thick,
    -{Latex[length=1.8mm]}
]
(d2.north) to[out=40,in=140] (u2.north);

\draw[
    dashed,
    thick,
    -{Latex[length=1.8mm]}
]
(d3.north) to[out=55,in=125] (u3.north);

\node[oftbadge] at ($(d2.north)+(0,-0.22)$) {};
\node[oftbadge] at ($(d3.north)+(0,-0.22)$) {};
\node[oftbadge] at ($(mid.north)+(0,-0.20)$) {};
\node[oftbadge] at ($(u3.north)+(0,-0.22)$) {};
\node[oftbadge] at ($(u2.north)+(0,-0.22)$) {};

\node[rotate=90, font=\tiny]
at ($(d2.center)+(0,-0.25)$)
{$\times 2$};

\node[rotate=90, font=\tiny]
at ($(d3.center)+(0,-0.18)$)
{$\times 10$};

\node[font=\tiny]
at ($(mid.center)+(0,-0.14)$)
{$\times 10$};

\node[rotate=90, font=\tiny]
at ($(u3.center)+(0,-0.18)$)
{$\times 10$};

\node[rotate=90, font=\tiny]
at ($(u2.center)+(0,-0.25)$)
{$\times 2$};

\draw[
    decorate,
    decoration={brace, mirror, amplitude=4pt},
    thick
]
(-3.35,1.85) -- (-0.65,1.85)
node[midway, below=5pt, font=\scriptsize\bfseries]
{Down};

\draw[
    decorate,
    decoration={brace, mirror, amplitude=4pt},
    thick
]
(-0.45,1.85) -- (0.45,1.85)
node[midway, below=5pt, font=\scriptsize\bfseries]
{Mid};

\draw[
    decorate,
    decoration={brace, mirror, amplitude=4pt},
    thick
]
(0.65,1.85) -- (3.35,1.85)
node[midway, below=5pt, font=\scriptsize\bfseries]
{Up};

\node[anchor=east, font=\small] (noise) at (-3.5,3.35)
{Noisy};
\node[anchor=east, font=\small] (noise2) at (-3.45,2.85)
{latent};

\node[anchor=west, font=\small] (denoise) at (3.6,3.35)
{Pred.};
\node[anchor=west, font=\small] (denoise2) at (3.6,2.85)
{noise};

\draw[flow] (noise) -- (d1);
\draw[flow] (u1) -- (denoise);

\node[font=\scriptsize] (time) at (0,0.3)
{Timestep $t$ $+$ micro-cond.};

\draw[flow] (time) -- (unetbox.south);

\node[
    draw=sdstroke,
    rounded corners=5pt,
    minimum width=9.4cm,
    minimum height=2.15cm
] (oftbox) at (0,-1.15) {};

\node[oftbadge] (leg)
at ($(oftbox.north west)+(0.45,0)$) {};

\node[
    anchor=west,
    font=\scriptsize\bfseries,
    fill=white,
    inner sep=2pt
]
at ($(leg.east)+(0.03,0)$)
{OFT};

\node[
    draw=sdstroke,
    fill=sdpurple,
    rounded corners=3pt,
    minimum width=1.35cm,
    minimum height=0.75cm,
    font=\scriptsize
] (blk1) at (-3.35,-0.7)
{Att. Block 1};

\node[font=\small] at (-2.6,-1.3)
{$\ddots$};

\node[font=\small] at (-2,-0.8)
{$\ddots$};

\node[
    draw=sdstroke,
    fill=sdpurple,
    rounded corners=3pt,
    minimum width=1.35cm,
    minimum height=0.75cm,
    font=\scriptsize
] (blkn) at (-1.2,-1.65)
{Att. Block $N$};

\draw[
    dashed,
    -{Latex[length=1.5mm]}
]
(blkn.east) -- ++(0.32,0);

\node[
    draw=sdstroke,
    fill=white,
    rounded corners=3pt,
    minimum width=3.50cm,
    minimum height=1.4cm
] (rmatbox) at (2.05,-1.2) {};

\node[font=\scriptsize] at (0.78,-1.5)
{$R^{(\ell,q)}$};

\node[font=\scriptsize] at (1.63,-1.5)
{$R^{(\ell,k)}$};

\node[font=\scriptsize] at (2.48,-1.5)
{$R^{(\ell,v)}$};

\node[font=\scriptsize] at (3.33,-1.5)
{$R^{(\ell,o)}$};

\pic at (2.05,-0.9)
{permutedoftmat};

\end{tikzpicture}%
}
\caption{\sdxl architecture.}
\label{fig:sdxl-arch}
\end{subfigure}

\caption{\textit{Llama 3.1 8B}, \qwen and \sdxl architectures and used OFT configuration.}
\label{fig:model-architectures}

\end{figure}

%% file: inputs/appendix/closed_form_merge.tex
\paragraph{Deriving stationary conditions.}
We first present a result that will be useful for deriving stationary conditions for objectives  \eqref{eq:finetune} and \eqref{eq:merge-obj}. 
\begin{proposition}\label{prop:grad_d2_log}
Let $\theta,\theta_{\mathrm{LLM}}\in\mathcal{M}$, and assume that
$\theta_{\mathrm{LLM}}$ lies in a normal neighborhood of $\theta$.
Then,
\begin{equation*}  
    \grad_\theta\!\left(\frac{1}{2}d^2(\theta,\theta_{\mathrm{LLM}})\right)
    =
    -\Log_\theta(\theta_{\mathrm{LLM}}).
\end{equation*}
\end{proposition}
\begin{proof}[Proof (Proposition~\ref{prop:grad_d2_log})]
See Theorem 1 from \cite{Subbarao2009}.
\end{proof}

\noindent
For each \(t\), the first-order optimality condition for \eqref{eq:finetune} is
\begin{equation*}
\grad \bar\ell_t(\theta_t)
+
\grad_\theta\!\left(\frac{\lambda}{2}d^2(\theta,\theta_{\mathrm{LLM}})\right)\Big|_{\theta=\theta_t}
=0
\qquad \forall t.
\end{equation*}

\noindent
Using Proposition~\ref{prop:grad_d2_log} we have that
$
\grad \bar\ell_t(\theta_t)
-
\lambda\,\Log_{\theta_t}(\theta_{\mathrm{LLM}})
=0
\; \forall t,
$
that is,
\begin{equation}\label{eq:finetune-stat}
\grad \bar\ell_t(\theta_t)
=
\lambda\,\Log_{\theta_t}(\theta_{\mathrm{LLM}})
\; \forall t.
\end{equation}

\noindent
Likewise, the first-order optimality condition for \eqref{eq:merge-obj} is
\begin{equation*}
\sum_{t=1}^T \alpha_t\,\grad \bar\ell_t(\theta_{1:T})
+
\grad_\theta\!\left(\frac{\lambda}{2}d^2(\theta,\theta_{\mathrm{LLM}})\right)\Big|_{\theta=\theta_{1:T}}
=0.
\end{equation*}
Once again, using Proposition~\ref{prop:grad_d2_log} we get
$
\sum_{t=1}^T \alpha_t\,\grad \bar\ell_t(\theta_{1:T})
-
\lambda\,\Log_{\theta_{1:T}}(\theta_{\mathrm{LLM}})
=0,
$
that is,
\begin{equation}\label{eq:merge-stat}
\sum_{t=1}^T \alpha_t\,\grad \bar\ell_t(\theta_{1:T})
=
\lambda\,\Log_{\theta_{1:T}}(\theta_{\mathrm{LLM}}).
\end{equation}

\paragraph{Deriving a combined formula.}
Following the steps in \cite{daheim2024modelmerginggradientmatching}, the idea is to now combine Equations~\eqref{eq:finetune-stat} and \eqref{eq:merge-stat} to obtain a common formula.
However, the objects live in different tangent planes, hence we need to transport both sides of both equations to the common tangent space
\(T_{\theta_{\mathrm{LLM}}}\mathcal M\).
The following result will be useful in order to transport the right hand sides.

\transportoflogmap*

\begin{proof}[Proof (Proposition~\ref{prop:transport_of_log_map})]
We defer the proof to Appendix~\ref{appendix:background}.
\end{proof}
We now parallel transport $\mathcal{P}_{\theta_t\to\theta_{\mathrm{LLM}}}$ Equations \eqref{eq:merge-stat} and \eqref{eq:finetune-stat} and apply Proposition~\ref{prop:transport_of_log_map}.
\begin{equation}\label{eq:transported-finetune-stat}
\mathcal{P}_{\theta_t\to\theta_{\mathrm{LLM}}}
\grad \bar\ell_t(\theta_t)
=
\lambda
\mathcal{P}_{\theta_t\to\theta_{\mathrm{LLM}}}
\Log_{\theta_t}(\theta_{\mathrm{LLM}})
=
-\lambda
\Log_{\theta_{\mathrm{LLM}}}(\theta_t)
\; \forall t.
\end{equation}
\begin{equation}\label{eq:transported-merge-stat}
\mathcal{P}_{\theta_{1:T}\to\theta_{\mathrm{LLM}}}
\Big(
\sum_{t=1}^T \alpha_t \grad \bar\ell_t(\theta_{1:T})
\Big)
=
\lambda
\mathcal{P}_{\theta_{1:T}\to\theta_{\mathrm{LLM}}}
\Log_{\theta_{1:T}}(\theta_{\mathrm{LLM}})
=
-\lambda
\Log_{\theta_{\mathrm{LLM}}}(\theta_{1:T}).
\end{equation}
Subtracting \(\sum_{t=1}^T \alpha_t\) times \eqref{eq:transported-finetune-stat} from \eqref{eq:transported-merge-stat} and by linearity of parallel transport, we arrive at
\begin{equation}
\label{eq:exact-mismatch}
\resizebox{\textwidth}{!}{$
\lambda\Bigl(
\Log_{\theta_{\mathrm{LLM}}}(\theta_{1:T})
-
\sum_{t=1}^T \alpha_t\,\Log_{\theta_{\mathrm{LLM}}}(\theta_t)
\Bigr)
=
-\sum_{t=1}^T \alpha_t
\Bigl[
\mathcal P_{\theta_{1:T}\to\theta_{\mathrm{LLM}}}\grad \bar\ell_t(\theta_{1:T})
-
\mathcal P_{\theta_t\to\theta_{\mathrm{LLM}}}\grad \bar\ell_t(\theta_t)
\Bigr].
$}
\end{equation}
Equation~\eqref{eq:exact-mismatch} states that the difference in tangent space task vectors can be expressed as the difference in the transported gradients of the losses.
The gradient mismatch interpretation is hence analogous to Equation 10 of \cite{daheim2024modelmerginggradientmatching}, which states that reducing the discrepancy in the gradients of the right-hand side reduces the error derived from representing $\theta_{1:T}$ by the weighted sum of the individual models $\theta_t$, in the tangent space of $\theta_{\mathrm{LLM}}$.
Remember that $\theta_{1:T}$ is the model we would have obtained by finetuning on all datasets, which is unavailable to us due to expensive training cost.

\subsection{Expansion around the finetuned models}
Equation~\eqref{eq:exact-mismatch} is exact, but it is not yet a recipe for computing the merged model.
Its right-hand side still evaluates the task gradients \(\grad\bar\ell_t\) at the merged point \(\theta_{1:T}\), which is precisely the quantity we are trying to solve for.
The goal of what follows is therefore to develop the right-hand side of Equation~\eqref{eq:exact-mismatch} into quantities that are available at the finetuned checkpoints \(\theta_t\), so that the implicit condition becomes an explicit, closed-form expression for \(\theta_{1:T}\).

\covtaylorbroken*
\begin{proof}[Proof (Lemma~\ref{lemma:covariant_taylor_broken})]
Fix $t$ and let
$
\eta_t := \Log_{\theta_t}(\theta_{1:T}) \in T_{\theta_t}\mathcal M.
$
Let $\gamma_t(s) = \Exp_{\theta_t}(s\,\eta_t)$, $s\in[0,1]$, be the geodesic
from $\theta_t$ to $\theta_{1:T}$,
so that $\gamma_t(0)=\theta_t$, $\dot{\gamma}_t(0)=\eta_t$, and
$\gamma_t(1)=\theta_{1:T}$.
Applying the covariant Taylor expansion \citep[Equation 2.21]{Avramidi2000} \citep[Section~6.9]{Schutz1980} of
$\grad\bar\ell_t$ along $\gamma_t$ yields
\begin{equation}
\mathcal P_{\gamma_t(s)\to\theta_t}\grad \bar\ell_t(\gamma_t(s))
=
\grad \bar\ell_t(\theta_t)
+
s\,\nabla_{\dot{\gamma}_t(0)}\grad \bar\ell_t(\theta_t)
+
O\!\bigl(s^2\norm{\eta_t}^2\bigr).
\end{equation}
Since \(\dot{\gamma}_t(0)=\eta_t\) and, under the Levi-Civita connection,
$
\nabla_{\eta_t}\grad \bar\ell_t(\theta_t)
=
\Hess \bar\ell_t(\theta_t)[\eta_t],
$
this becomes
\begin{equation}
\mathcal P_{\gamma_t(s)\to\theta_t}\grad \bar\ell_t(\gamma_t(s))
=
\grad \bar\ell_t(\theta_t)
+
s\Hess \bar\ell_t(\theta_t)[\eta_t]
+
O\!\bigl(s^2\norm{\eta_t}^2\bigr),
\end{equation}
where the constant in the remainder is $\tfrac12\sup_t\sup_{s\in[0,1]}\norm{\nabla^2\grad\bar\ell_t(\gamma_t(s))}$, hence independent of $t$.
Evaluating at \(s=1\), so that \(\gamma_t(1)=\theta_{1:T}\), and using
\(\norm{\eta_t}\le\nu\) for every \(t\), we obtain
\begin{equation}\label{eq:covariant-taylor}
\mathcal P_{\theta_{1:T} \to \theta_t}\grad \bar\ell_t(\theta_{1:T})
=
\grad \bar\ell_t(\theta_t)
+
\Hess \bar\ell_t(\theta_t)[\eta_t]
+
O(\nu^2)
\;\; \forall  t.
\end{equation}
Applying \(\mathcal P_{\theta_t\to\theta_{\mathrm{LLM}}}\) to \eqref{eq:covariant-taylor} to transport both sides from \(T_{\theta_t}\mathcal M\) to \(T_{\theta_{\mathrm{LLM}}}\mathcal M\), and using that parallel transport is a linear isometry so the remainder norm is unchanged, yields
\begin{equation}
\label{eq:two-leg-taylor}
\mathcal P_{\theta_t\to\theta_{\mathrm{LLM}}}
\circ
\mathcal P_{\theta_{1:T}\to\theta_t}\,\grad\bar\ell_t(\theta_{1:T})
=
\mathcal P_{\theta_t\to\theta_{\mathrm{LLM}}}\,\grad\bar\ell_t(\theta_t)
+
\mathcal P_{\theta_t\to\theta_{\mathrm{LLM}}}
\Hess\bar\ell_t(\theta_t)[\eta_t]
+
O\!\bigl(\nu^2\bigr).
\end{equation}
\end{proof}

\begin{remark}[Notation for the transported Hessian operator]
Since $\bar\ell_t:\mathcal M\to\mathbb R$ is scalar-valued, its gradient satisfies
$\grad\bar\ell_t(\theta_t)\in T_{\theta_t}\mathcal M$. The Riemannian Hessian at
$\theta_t$ is the linear operator
$\Hess\bar\ell_t(\theta_t):T_{\theta_t}\mathcal M\to T_{\theta_t}\mathcal M$,
defined by
$\Hess\bar\ell_t(\theta_t)[\eta_t]
=
\nabla_{\eta_t}\grad\bar\ell_t(\theta_t)$.
Thus, when applied to
$\eta_t\in T_{\theta_t}\mathcal M$, it produces another tangent vector in
$T_{\theta_t}\mathcal M$. Parallel transport
$\mathcal P_{\theta_t\to\theta_{\mathrm{LLM}}}:T_{\theta_t}\mathcal M\to
T_{\theta_{\mathrm{LLM}}}\mathcal M$ then moves this vector to the common
tangent space at $\theta_{\mathrm{LLM}}$. For this reason, and to emphasize that
we work with the transported Hessian operator in practice, we write the term as
$
\bigl(
\mathcal P_{\theta_t\to\theta_{\mathrm{LLM}}}
\circ
\Hess\bar\ell_t(\theta_t)
\bigr)[\eta_t],
$
where
$
\mathcal P_{\theta_t\to\theta_{\mathrm{LLM}}}
\circ
\Hess\bar\ell_t(\theta_t)
:
T_{\theta_t}\mathcal M
\to
T_{\theta_{\mathrm{LLM}}}\mathcal M.
$
This is equivalent to first applying the Hessian to $\eta_t$ and then
transporting the resulting vector, but the composition notation makes explicit
that the Hessian contribution is represented in the transported tangent space.
\end{remark}

However, the left-hand side of Lemma~\ref{lemma:covariant_taylor_broken} uses the two-leg broken path $\theta_{1:T}\to\theta_t\to\theta_{\mathrm{LLM}}$, whereas Equation~\eqref{eq:exact-mismatch} requires the direct transport $\theta_{1:T}\to\theta_{\mathrm{LLM}}$.
To match \eqref{eq:two-leg-taylor} to Equation~\eqref{eq:exact-mismatch} we therefore need to quantify the discrepancy between the two-leg and the direct transport, which is precisely the holonomy of the geodesic triangle.

\paragraph{Path decomposition and holonomy error.}
\begin{wrapfigure}[6]{r}
{0.3\textwidth}
    \centering
      \vspace{-13pt}
    \resizebox{0.3\textwidth}{!}{
\input{figures/latex/holonomy_sketch}}
    \label{fig:tangent-task-vectors}
\end{wrapfigure}
We compare the direct parallel transport
$\mathcal{P}_{\theta_{1:T}\to\theta_{\mathrm{LLM}}}$
with the two-leg transport
$\mathcal{P}_{\theta_t\to\theta_{\mathrm{LLM}}}
\circ\mathcal{P}_{\theta_{1:T}\to\theta_t}$.
Consider the geodesic triangle $\triangle_{\xi_t,\xi_{1:T}}$ in $\mathcal{M}$ with vertices
$\theta_{\mathrm{LLM}},\,\theta_t,\,\theta_{1:T}$, whose sides are the unique
minimizing geodesics connecting each pair of vertices (existence and uniqueness
guaranteed by the convex normal neighborhood assumption).
Define the \emph{holonomy} of this triangle, based at $\theta_{\mathrm{LLM}}$
and traversed in the order
$\theta_{\mathrm{LLM}}\to\theta_t\to\theta_{1:T}\to\theta_{\mathrm{LLM}}$,
as the linear automorphism
\begin{equation}\label{eq:holonomy-def}
  \Lambda(\triangle_{\xi_t,\xi_{1:T}})
  \;:=\;
  \mathcal{P}_{\theta_{1:T}\to\theta_{\mathrm{LLM}}}
  \circ\mathcal{P}_{\theta_t\to\theta_{1:T}}
  \circ\mathcal{P}_{\theta_{\mathrm{LLM}}\to\theta_t}
  \;:\;
  T_{\theta_{\mathrm{LLM}}}\!\mathcal{M}
  \;\to\;
  T_{\theta_{\mathrm{LLM}}}\!\mathcal{M}.
\end{equation}
Remember that composition is read right-to-left, that is, a tangent vector at
$\theta_{\mathrm{LLM}}$ is first transported to $\theta_t$, then to
$\theta_{1:T}$, and finally back to $\theta_{\mathrm{LLM}}$.
Since each leg is parallel transport under the Levi-Civita connection (which
preserves the Riemannian metric), $\Lambda(\triangle_{\xi_t,\xi_{1:T}})$ is an
orthogonal automorphism of
$(T_{\theta_{\mathrm{LLM}}}\!\mathcal{M},\,
g_{\theta_{\mathrm{LLM}}})$.

The \emph{Riemann curvature endomorphism} is the map $R : \mathfrak{X}(\mathcal{M})\times\mathfrak{X}(\mathcal{M})\times\mathfrak{X}(\mathcal{M}) \to \mathfrak{X}(\mathcal{M})$, denoted $(X,Y,Z)\mapsto R(X,Y)Z$, for which we adopt the sign convention
\begin{equation}\label{eq:riemann-convention}
  R(X,Y)Z
  \;=\;
  \nabla_X\nabla_Y Z - \nabla_Y\nabla_X Z - \nabla_{[X,Y]}Z,
\end{equation}
and we denote $R(\cdot, X, Y) = R(X,Y)(\cdot)$.
Although defined through the connection, $R$ is $\mathfrak{F}(\mathcal{M})$-linear in each of its three arguments \citep[Proposition 7.3]{lee2018riemannian}, so the value of $R(X,Y)Z$ at a point $x$ depends only on $X_x,Y_x,Z_x\in T_x\mathcal{M}$.
Consequently, for fixed tangent vectors $u,v\in T_x\mathcal{M}$ the curvature acts as a linear endomorphism $R(u,v) : T_x\mathcal{M}\to T_x\mathcal{M}$ of a single tangent space, which is the form in which it enters the holonomy expansion below.

Here and throughout, $I$ denotes the \textit{identity map} of the relevant tangent space $T_\theta\mathcal M$, and likewise the identity operator whenever it is added to an operator on $T_\theta\mathcal M$, such as $\lambda I$ below. Since $\mathcal M$ is the product manifold of Section~\ref{appendix:preliminaries:methodological_background:llama_qwen_sdxl}, this is in general not a single matrix: the tangent space splits as the direct sum of the tangent spaces of the factors, one per block of every adapted matrix and layer, and $I$ acts as the identity on each factor.

\begin{proposition}\label{prop:triangle_holonomy}
Recall that we denoted $\xi_t$ for the tangent space task vector of task $t$, $\Log_{\theta_\textrm{LLM}}(\theta_t)$.
The holonomy of parallel transport around the triangle $\theta_{\mathrm{LLM}}\to\theta_t\to\theta_{1:T}\to\theta_{\mathrm{LLM}}$ is
\begin{equation*}\label{eq:holonomy-expansion}
  (i)\:\:
  \Lambda(\triangle_{\xi_t,\xi_{1:T}})
  \;=\;
  I
  \;+\;
  \tfrac{1}{2}\,R(\,\cdot\,,\xi_{1:T},\xi_t)
  \;+\;
  O\!\bigl(\lVert(\xi_t,\xi_{1:T})\rVert^3\bigr),
\end{equation*}
\begin{equation*}
(ii)\:\:
\Lambda(\triangle_{\xi_t,\xi_{1:T}})^{-1}
=
I
-
\tfrac{1}{2}R(\,\cdot\,,\xi_{1:T},\xi_t)
+
O\!\bigl(\|(\xi_t,\xi_{1:T})\|^3\bigr),
\end{equation*}
where
$\lVert(\xi_t,\xi_{1:T})\rVert
= (\lVert\xi_t\rVert^2+\lVert\xi_{1:T}\rVert^2)^{1/2}$.
\end{proposition}

\begin{proof}[Proof (Proposition~\ref{prop:triangle_holonomy})]
Identity (i) follows Equation~30 in \cite{vines2016affinetransport}, where we refer the reader for explicit higher-order corrections.
We now prove identity (ii).
The inverse holonomy is the holonomy along the same triangle with the opposite orientation. Hence
$
\Lambda(\triangle_{\xi_t,\xi_{1:T}})^{-1}
=
\Lambda(\triangle_{\xi_{1:T},\xi_t}).
$
Applying the holonomy expansion to the reversed triangle gives
\[
\Lambda(\triangle_{\xi_{1:T},\xi_t})
=
I
+
\tfrac{1}{2}R(\,\cdot\,,\xi_t,\xi_{1:T})
+
O\!\bigl(\|(\xi_t,\xi_{1:T})\|^3\bigr).
\]
By antisymmetry of the curvature tensor in its last two arguments, which follows from the definition \eqref{eq:riemann-convention} \citep[see discussion after Proposition 7.3]{lee2018riemannian},
$
R(\,\cdot\,,\xi_t,\xi_{1:T})
=
-
R(\,\cdot\,,\xi_{1:T},\xi_t).
$
Therefore,
\[
\Lambda(\triangle_{\xi_t,\xi_{1:T}})^{-1}
=
I
-
\tfrac{1}{2}R(\,\cdot\,,\xi_{1:T},\xi_t)
+
O\!\bigl(\|(\xi_t,\xi_{1:T})\|^3\bigr).
\]
\end{proof}

\begin{remark}[Notation and equivalence of the error bound]
\cite{vines2016affinetransport} work in index notation with the Einstein summation convention, in which a repeated upper and lower index is implicitly summed over and an index labels components with respect to a basis $\{e_a\}$ of the tangent space at the relevant point, whereas we state our results in index-free form.
They start at a base point $p$ with two vectors $u^a$ and $v^a$, which they take as the initial tangents of the two geodesic legs generating the triangle $\triangle_{u,v}$. Truncating their expansion of the linear holonomy at leading order gives $\Lambda^a{}_b(\triangle_{u,v})=\delta^a_b+\tfrac{1}{2}R^a{}_{bcd}v^c u^d+O(3)$, where the index $b$ is the input-vector index.
Thus, when the holonomy acts on a vector $w=w^b e_b\in T_p\mathcal M$, the curvature term is $\tfrac{1}{2}R^a{}_{bcd}w^b v^c u^d$, which corresponds to the curvature endomorphism $w\mapsto \tfrac{1}{2}R(v,u)w$. Therefore, under the identification $u=\xi_t$ and $v=\xi_{1:T}$, their formula becomes $\Lambda(\triangle_{\xi_t,\xi_{1:T}})=I+\tfrac{1}{2}R(\xi_{1:T},\xi_t)+O(3)$, where $R(\xi_{1:T},\xi_t)$ denotes the endomorphism $w\mapsto R(\xi_{1:T},\xi_t)w$.
Their notation $O(3)$ means terms with three or more total factors of the small vectors $u$ and $v$. Let $\rho=\|(\xi_t,\xi_{1:T})\|=(\|\xi_t\|^2+\|\xi_{1:T}\|^2)^{1/2}$. Since $u=\xi_t$ and $v=\xi_{1:T}$, we have $\|u\|\le \rho$ and $\|v\|\le \rho$. Hence for $a$ and $b$ such that $a+b=3$, we have $\|u\|^a\|v\|^b\le \rho^{a+b}=\rho^3$ and their remainder $O(3)$ is equivalently written in our notation as $O(\|(\xi_t,\xi_{1:T})\|^3)$.
\end{remark}

The next result bounds a difference of transport operators in terms of the curvature, so we first fix the two norms measuring them, writing $\lVert u\rVert_x := \sqrt{g_x(u,u)}$ for the metric-induced norm on $T_x\mathcal M$ and dropping the base point when clear.
The \textit{operator norm} of a linear map $A : T_x\mathcal M\to T_y\mathcal M$ is
$
  \lVert A\rVert_{\mathrm{op}}
  :=
  \sup_{\lVert u\rVert_x = 1} \lVert Au\rVert_y,
$
the smallest constant with $\lVert Au\rVert_y \le \lVert A\rVert_{\mathrm{op}}\lVert u\rVert_x$.
Isometries such as parallel transport have $\lVert\mathcal P_{x\to y}\rVert_{\mathrm{op}}=1$.
The \textit{supremum norm} of a pointwise-defined quantity is the supremum of its pointwise norm over the convex normal neighborhood $\mathcal{U}$.
Since at fixed $x$ the curvature is the bilinear map $(u,v)\mapsto R(\,\cdot\,,u,v)$ into endomorphisms of $T_x\mathcal M$, its pointwise norm is the operator norm normalized by the lengths of the two contracted vectors, and so
\begin{equation}\label{eq:inf-norm-def}
  \lVert R\rVert_\infty
  \;:=\;
  \sup_{x\in \mathcal{U}}\;
  \sup_{u,v\neq 0}
  \frac{\bigl\lVert R(\,\cdot\,,u,v)\bigr\rVert_{\mathrm{op}}}{\lVert u\rVert_x\,\lVert v\rVert_x},
  \qquad\text{so}\qquad
  \bigl\lVert R(\,\cdot\,,u,v)\bigr\rVert_{\mathrm{op}}
  \le
  \lVert R\rVert_\infty\lVert u\rVert\lVert v\rVert .
\end{equation}

\holonomybound*

\begin{proof}[Proof (Lemma~\ref{lemma:holonomy-bound})]
From~\eqref{eq:holonomy-def}, the two-leg transport decomposes as
\begin{equation}    
    \mathcal{P}_{\theta_t\to\theta_{\mathrm{LLM}}}
    \circ\mathcal{P}_{\theta_{1:T}\to\theta_t}
    \;=\;
    \Lambda(\triangle_{\xi_t,\xi_{1:T}})^{-1}
    \circ
    \mathcal{P}_{\theta_{1:T}\to\theta_{\mathrm{LLM}}}.
    \end{equation}
Hence the discrepancy between the direct and two-leg transports is
\begin{equation}\label{eq:transport-diff}
    \mathcal{P}_{\theta_{1:T}\to\theta_{\mathrm{LLM}}}
    -
    \mathcal{P}_{\theta_t\to\theta_{\mathrm{LLM}}}
    \circ\mathcal{P}_{\theta_{1:T}\to\theta_t}
    \;=\;
    \bigl(
    I - \Lambda(\triangle_{\xi_t,\xi_{1:T}})^{-1}
    \bigr)
    \circ
    \mathcal{P}_{\theta_{1:T}\to\theta_{\mathrm{LLM}}}.
\end{equation}
By Proposition~\ref{prop:triangle_holonomy} (ii),
Equation~\eqref{eq:transport-diff} becomes
\begin{equation}        
    \mathcal{P}_{\theta_{1:T}\to\theta_{\mathrm{LLM}}}
    -
    \mathcal{P}_{\theta_t\to\theta_{\mathrm{LLM}}}
    \circ\mathcal{P}_{\theta_{1:T}\to\theta_t}
    \;=\;
    \tfrac{1}{2}\,
    R(\,\cdot\,,\xi_{1:T},\xi_t)
    \circ
    \mathcal{P}_{\theta_{1:T}\to\theta_{\mathrm{LLM}}}
    \;+\;
    O\!\bigl(\|(\xi_t,\xi_{1:T})\|^3\bigr).
\end{equation}
Note that we used the property that parallel transport is an isometry to keep the error untouched.
The statements follows from taking operator norms and using that Levi-Civita parallel transport is an isometry,
$\lVert R(\,\cdot\,,u,v)\rVert_{\mathrm{op}}\leq \lVert R\rVert_\infty \lVert u\rVert\lVert v\rVert$ for all relevant tangent vectors $u,v$.
Thus,
$
\bigl\lVert R(\,\cdot\,,\xi_{1:T},\xi_t)\bigr\rVert_{\mathrm{op}}
\le
\lVert R\rVert_{\infty}\,
\lVert\xi_t\rVert\,
\lVert\xi_{1:T}\rVert,
$
where $\lVert R\rVert_\infty$ denotes the supremum of the curvature endomorphism norm over the convex normal neighborhood.
\end{proof}

\begin{remark}[Euclidean reduction]\label{rmk:euclidean}
  In Euclidean space, and more generally on any flat Riemannian manifold,
  $R\equiv 0$ identically, so
  $\Lambda(\triangle_{\xi_t,\xi_{1:T}})=I$, i.e. the holonomy is trivial and the
  two-leg decomposition is exact.
  This recovers the standard gradient-mismatch setting of
  \cite{daheim2024modelmerginggradientmatching} as a special case, except for the fact that they allow for a matrix $H_0$ to define closeness to the pretrained model during finetuning. By contrast, we choose a hyperparameter $\lambda$, which still covers all their generalized methods in Table~1 of \cite{daheim2024modelmerginggradientmatching}.
\end{remark}

Before proving Theorem~\ref{thm:fix_broken_leg_transport}, we bound the displacement $\eta_t$ in terms of the task vectors so that its Taylor remainder can be expressed uniformly in $t$.

\begin{proposition}[Linear control of the broken-leg displacement]\label{prop:eta_triangle_bound}
Let $\mathcal U\subseteq\M$ be a convex normal neighborhood containing $\LLM$, $\theta_t$ and $\theta_{1:T}$, and write
$\xi_t=\Log_{\LLM}(\theta_t)$, $\xi_{1:T}=\Log_{\LLM}(\theta_{1:T})$ and $\eta_t=\Log_{\theta_t}(\theta_{1:T})$.
Then
\begin{equation}\label{eq:eta-triangle-bound}
\norm{\eta_t}_{\theta_t}
\;\le\;
\norm{\xi_t}_{\LLM}+\norm{\xi_{1:T}}_{\LLM}
\;\le\;
\sqrt2\,\bigl\|(\xi_t,\xi_{1:T})\bigr\|,
\qquad
\bigl\|(\xi_t,\xi_{1:T})\bigr\|
:=
\bigl(\norm{\xi_t}^2+\norm{\xi_{1:T}}^2\bigr)^{1/2}.
\end{equation}
In particular $\eta_t=O\bigl(\|(\xi_t,\xi_{1:T})\|\bigr)$ and $O\bigl(\norm{\eta_t}^2\bigr)=O\bigl(\|(\xi_t,\xi_{1:T})\|^2\bigr)$, with absolute constants $\sqrt2$ and $2$ respectively, uniformly over $t$ and over $\mathcal U$.
\end{proposition}

\begin{proof}[Proof (Proposition~\ref{prop:eta_triangle_bound})]
Since $\mathcal U$ is a convex normal neighborhood, any two of its points are joined by a unique geodesic contained in $\mathcal U$, and that geodesic is minimizing. Hence for $x,y\in\mathcal U$ the logarithm $\Log_x(y)$ is well defined and is the initial velocity of that minimizing geodesic, which is traversed on $[0,1]$, so its norm is exactly the geodesic distance,
\[
\norm{\Log_x(y)}_x=\dist(x,y).
\]
Applying this to the three pairs of points at hand gives
\[
\norm{\eta_t}_{\theta_t}=\dist(\theta_t,\theta_{1:T}),
\qquad
\norm{\xi_t}_{\LLM}=\dist(\LLM,\theta_t),
\qquad
\norm{\xi_{1:T}}_{\LLM}=\dist(\LLM,\theta_{1:T}).
\]
The Riemannian distance is a metric on $\M$, so the triangle inequality applied to the path $\theta_t\to\LLM\to\theta_{1:T}$ yields
\[
\norm{\eta_t}_{\theta_t}
=
\dist(\theta_t,\theta_{1:T})
\le
\dist(\theta_t,\LLM)+\dist(\LLM,\theta_{1:T})
=
\norm{\xi_t}_{\LLM}+\norm{\xi_{1:T}}_{\LLM},
\]
which is the first inequality in \eqref{eq:eta-triangle-bound}.

For the second inequality, the Cauchy--Schwarz inequality in $\mathbb R^2$ applied to the vectors $(1,1)$ and $(\norm{\xi_t},\norm{\xi_{1:T}})$ gives
\[
\norm{\xi_t}+\norm{\xi_{1:T}}
\le
\sqrt2\,\bigl(\norm{\xi_t}^2+\norm{\xi_{1:T}}^2\bigr)^{1/2}
=
\sqrt2\,\bigl\|(\xi_t,\xi_{1:T})\bigr\|.
\]
Squaring \eqref{eq:eta-triangle-bound} gives $\norm{\eta_t}^2\le 2\,\|(\xi_t,\xi_{1:T})\|^2$, so any quantity bounded by $C\norm{\eta_t}^2$ is bounded by $2C\|(\xi_t,\xi_{1:T})\|^2$. The constants $\sqrt2$ and $2$ do not depend on $t$, on the loss, or on the point of $\mathcal U$ at which the vectors are based, so the conversion is uniform in $t$, as required by Lemma~\ref{lemma:covariant_taylor_broken}.
\end{proof}

\fixbrokenleg*

\begin{proof}[Proof (Theorem~\ref{thm:fix_broken_leg_transport})]
We compare the direct transport of the gradient from $\theta_{1:T}$ to $\theta_{\mathrm{LLM}}$ with the two-leg transport through $\theta_t$. Applying Lemma~\ref{lemma:holonomy-bound} to the gradient of the loss, and using that Levi-Civita parallel transport is an isometry, we have
\begin{equation}\label{eq:holonomy-grad-error}
\mathcal P_{\theta_{1:T}\to\theta_{\mathrm{LLM}}}\grad\bar\ell_t(\theta_{1:T})
-
\mathcal P_{\theta_t\to\theta_{\mathrm{LLM}}}
\circ
\mathcal P_{\theta_{1:T}\to\theta_t}
\grad\bar\ell_t(\theta_{1:T})
=
O\bigl(
\lVert\xi_t\rVert\,\lVert\xi_{1:T}\rVert
+
\|(\xi_t,\xi_{1:T})\|^3
\bigr).
\end{equation}
Since $\lVert\xi_t\rVert\,\lVert\xi_{1:T}\rVert\leq \tfrac12\|(\xi_t,\xi_{1:T})\|^2$, this becomes
\begin{equation}\label{eq:holonomy-grad-error-simplified}
\mathcal P_{\theta_{1:T}\to\theta_{\mathrm{LLM}}}\grad\bar\ell_t(\theta_{1:T})
=
\mathcal P_{\theta_t\to\theta_{\mathrm{LLM}}}
\circ
\mathcal P_{\theta_{1:T}\to\theta_t}
\grad\bar\ell_t(\theta_{1:T})
+
O\!\bigl(\|(\xi_t,\xi_{1:T})\|^2\bigr).
\end{equation}
From Lemma~\ref{lemma:covariant_taylor_broken}, with
$\eta_t:=\Log_{\theta_t}(\theta_{1:T})$, we obtain
\begin{equation}\label{eq:two-leg-taylor-transported}
\mathcal P_{\theta_t\to\theta_{\mathrm{LLM}}}
\circ
\mathcal P_{\theta_{1:T}\to\theta_t}
\grad\bar\ell_t(\theta_{1:T})
=
\mathcal P_{\theta_t\to\theta_{\mathrm{LLM}}}
\grad\bar\ell_t(\theta_t)
+
\mathcal P_{\theta_t\to\theta_{\mathrm{LLM}}}
\circ
\Hess\bar\ell_t(\theta_t)[\eta_t]
+
O\!\bigl(\|\eta_t\|^2\bigr).
\end{equation}
Since $\theta_{\mathrm{LLM}},\theta_t,\theta_{1:T}$ lie in the convex normal neighborhood $\mathcal{U}$, we have that $\eta_t=O(\|(\xi_t,\xi_{1:T})\|)$, by Proposition~\ref{prop:eta_triangle_bound}, with constants uniform in $t$.
Combining \eqref{eq:holonomy-grad-error-simplified} and \eqref{eq:two-leg-taylor-transported}, we obtain
\begin{equation}\label{eq:grad-mismatch-before-eta}
\mathcal P_{\theta_{1:T}\to\theta_{\mathrm{LLM}}}\grad\bar\ell_t(\theta_{1:T})
-
\mathcal P_{\theta_t\to\theta_{\mathrm{LLM}}}\grad\bar\ell_t(\theta_t)
=
\mathcal P_{\theta_t\to\theta_{\mathrm{LLM}}}
\circ
\Hess\bar\ell_t(\theta_t)[\eta_t]
+
O\!\bigl(\|(\xi_t,\xi_{1:T})\|^2\bigr).
\end{equation}

Lastly, we approximate $\eta_t$ by expressing it as a subtraction of logarithms based at $\theta_{\mathrm{LLM}}$. To first order in $\mathcal{U}$,
$
\eta_t
=
\mathcal P_{\theta_{\mathrm{LLM}}\to\theta_t}
\bigl(\xi_{1:T}-\xi_t\bigr)
+
O\!\bigl(\|(\xi_t,\xi_{1:T})\|^2\bigr)
$
\citep[Theorem 3]{pennec2019curvatureeffectsempiricalmean}.
Using this approximation in Equation~\eqref{eq:grad-mismatch-before-eta}, and using the uniform boundedness of $\Hess\bar\ell_t(\theta_t)$, gives
\begin{equation}
\mathcal P_{\theta_t\to\theta_{\mathrm{LLM}}}
\circ
\Hess\bar\ell_t(\theta_t)[\eta_t]
=
\big(
\mathcal P_{\theta_t\to\theta_{\mathrm{LLM}}}
\circ
\Hess\bar\ell_t(\theta_t)
\circ
\mathcal P_{\theta_{\mathrm{LLM}}\to\theta_t}
\big)
\bigl[\xi_{1:T}-\xi_t\bigr]
+
O\!\bigl(\|(\xi_t,\xi_{1:T})\|^2\bigr).
\end{equation}
By the definition of the transported Hessian we conclude that
\begin{equation}
\mathcal P_{\theta_{1:T}\to\theta_{\mathrm{LLM}}}\,\grad\bar\ell_t(\theta_{1:T})
-
\mathcal P_{\theta_t\to\theta_{\mathrm{LLM}}}\,\grad\bar\ell_t(\theta_t)
=
\widetilde{H}_t\bigl[\xi_{1:T}-\xi_t\bigr]
+
O\!\bigl(\|(\xi_t,\xi_{1:T})\|^2\bigr).
\end{equation}
\end{proof}

\paragraph{Substitution into the stationary condition.}
Recall Equation~\eqref{eq:exact-mismatch},\\
\resizebox{\textwidth}{!}{$
\lambda\Bigl(
\Log_{\theta_{\mathrm{LLM}}}(\theta_{1:T})
-
\sum_{t=1}^T \alpha_t\,\Log_{\theta_{\mathrm{LLM}}}(\theta_t)
\Bigr)
=
-\sum_{t=1}^T \alpha_t
\Bigl[
\mathcal P_{\theta_{1:T}\to\theta_{\mathrm{LLM}}}\grad \bar\ell_t(\theta_{1:T})
-
\mathcal P_{\theta_t\to\theta_{\mathrm{LLM}}}\grad \bar\ell_t(\theta_t)
\Bigr].
$}\\
Combining this with Theorem~\ref{thm:fix_broken_leg_transport} and writing
$\rho := \max_{1\le t\le T}\lVert(\xi_t,\xi_{1:T})\rVert$ for the largest displacement scale, so that the remainder no longer carries a finetune index $t$, gives,
\begin{equation}\label{eq:pre-collect}
\lambda\Bigl(\xi_{1:T} - \sum_{t=1}^T \alpha_t\,\xi_t\Bigr)
=
-\sum_{t=1}^T \alpha_t\,\widetilde{H}_t\bigl[\xi_{1:T}-\xi_t\bigr]
+ O\!\bigl(\rho^2\bigr).
\end{equation}
We remind that 
$
\widetilde{H}_t
:=
\mathcal P_{\theta_t\to\theta_{\mathrm{LLM}}}
\circ\, \Hess\bar\ell_t(\theta_t)
\circ\, \mathcal P_{\theta_{\mathrm{LLM}}\to\theta_t}.
$
Collecting terms in \(\xi_{1:T}\),
\begin{equation}\label{eq:collected}
\Bigl(\lambda I + \sum_{t=1}^T \alpha_t\,\widetilde{H}_t\Bigr)\xi_{1:T}
=
\sum_{t=1}^T \alpha_t\bigl(\lambda I + \widetilde{H}_t\bigr)\xi_t
+ O\!\bigl(\rho^2\bigr).
\end{equation}
Neglecting the $O(\rho^2)$ remainder yields the first-order approximation
\begin{equation}\label{eq:xi-approx}
\hat\xi_{1:T}
=
\Bigl(\lambda I + \sum_{t=1}^T \alpha_t\,\widetilde{H}_t\Bigr)^{-1}
\sum_{t=1}^T \alpha_t\bigl(\lambda I + \widetilde{H}_t\bigr)\xi_t.
\end{equation}
Therefore,
\begin{equation}\label{eq:merge-hessian}
    \hat\theta_{1:T}
    =
    \Exp_{\theta_{\mathrm{LLM}}}\!\left[
    \Bigl(\lambda I + \sum_{t=1}^T \alpha_t\,\widetilde{H}_t\Bigr)^{-1}
    \sum_{t=1}^T \alpha_t\bigl(\lambda I + \widetilde{H}_t\bigr)
    \Log_{\theta_{\mathrm{LLM}}}(\theta_t)
    \right].
\end{equation}
Equation~\eqref{eq:merge-hessian} gives a closed form merge approximation that, given $T$ finetuned models, yields a merging rule sensitive to the transported loss curvature of the tasks.

\subsection{Expansion around the pretrained model}\label{appendix:anchor}
Equation~\eqref{eq:exact-mismatch} also allows us to expand both task gradients around the pretrained model $\theta_{\mathrm{LLM}}$.
The goal is again to express the gradient mismatch in terms of the task vectors, now using the Hessian at the pretrained model instead of the transported Hessian at each finetune.
Both expansions then lie in the same tangent space, so no holonomy correction is needed.
As in the previous section, all points lie in the convex normal neighborhood $\mathcal U$.
Denote
$
H_t^{\mathrm{LLM}}=\Hess\bar\ell_t(\theta_{\mathrm{LLM}}).
$

We now give analogous results to the expansion around the finetuned model.
To this end, Lemma \ref{lemma:anchor_taylor} gives the covariant Taylor expansion at the pretrained model and Theorem \ref{thm:anchor_grad_mismatch} gives the analogous of Theorem \ref{thm:fix_broken_leg_transport} but for the expansion around the pretrained model..

\begin{lemma}\label{lemma:anchor_taylor}
Assume that the Riemannian Hessians and their first covariant derivatives are uniformly bounded on $\mathcal U$, i.e., there exist constants $C_H,C_3<\infty$, independent of $t$, such that $\lVert\Hess\bar\ell_t(\theta)\rVert_{\mathrm{op}}\le C_H$ and $\lVert\nabla\Hess\bar\ell_t(\theta)\rVert_{\mathrm{op}}\le C_3$ for all $\theta\in\mathcal U$ and all $t$.
Let $\theta\in\mathcal U$ and $\xi=\Log_{\theta_{\mathrm{LLM}}}(\theta)$.
The covariant Taylor expansion around $\theta_{\mathrm{LLM}}$ is
\begin{equation}\label{eq:anchor-taylor-app}
\mathcal P_{\theta\to\theta_{\mathrm{LLM}}}\grad\bar\ell_t(\theta)
=
\grad\bar\ell_t(\theta_{\mathrm{LLM}})
+
H_t^{\mathrm{LLM}}[\xi]
+
O\!\bigl(\lVert\xi\rVert^2\bigr).
\end{equation}
\end{lemma}

\begin{proof}[Proof (Lemma~\ref{lemma:anchor_taylor})]
Fix $t$ and let $\gamma(s)=\Exp_{\theta_{\mathrm{LLM}}}(s\,\xi)$, $s\in[0,1]$, be the geodesic from $\theta_{\mathrm{LLM}}$ to $\theta$.
Applying the covariant Taylor expansion as in Lemma~\ref{lemma:covariant_taylor_broken}, and using $\dot\gamma(0)=\xi$ and $\nabla_\xi\grad\bar\ell_t(\theta_{\mathrm{LLM}})=H_t^{\mathrm{LLM}}[\xi]$, yields
\[
\mathcal P_{\gamma(s)\to\theta_{\mathrm{LLM}}}\grad\bar\ell_t(\gamma(s))
=
\grad\bar\ell_t(\theta_{\mathrm{LLM}})
+
sH_t^{\mathrm{LLM}}[\xi]
+
O\!\bigl(s^2\lVert\xi\rVert^2\bigr).
\]
The remainder constant is bounded by $\tfrac12\sup_t\sup_{\theta\in\mathcal U}\lVert\nabla^2\grad\bar\ell_t(\theta)\rVert_{\mathrm{op}}$, hence independent of $t$.
Evaluating at $s=1$, so that $\gamma(1)=\theta$, gives Equation~\eqref{eq:anchor-taylor-app}.
\end{proof}

\begin{theorem}[Gradient mismatch at the pretrained model]\label{thm:anchor_grad_mismatch}
Assume that $\grad\bar\ell_t$ and $\Hess\bar\ell_t$ are uniformly bounded on the convex normal neighborhood $\mathcal{U}$, i.e., there exist constants $C_G,C_H<\infty$ such that $\|\grad\bar\ell_t(\theta)\|\le C_G$ and $\|\Hess\bar\ell_t(\theta)\|_{\mathrm{op}}\le C_H$ for all $\theta\in \mathcal{U}$.
For every $t$,
\begin{equation}\label{eq:anchor-grad-diff-app}
\mathcal P_{\theta_{1:T}\to\theta_{\mathrm{LLM}}}\grad\bar\ell_t(\theta_{1:T})
-
\mathcal P_{\theta_t\to\theta_{\mathrm{LLM}}}\grad\bar\ell_t(\theta_t)
=
H_t^{\mathrm{LLM}}\bigl[\xi_{1:T}-\xi_t\bigr]
+
O\!\bigl(\lVert(\xi_t,\xi_{1:T})\rVert^2\bigr).
\end{equation}
\end{theorem}

\begin{proof}[Proof (Theorem~\ref{thm:anchor_grad_mismatch})]
Applying Lemma~\ref{lemma:anchor_taylor} to $\theta_{1:T}$ and $\theta_t$ gives
\begin{align*}
\mathcal P_{\theta_{1:T}\to\theta_{\mathrm{LLM}}}\grad\bar\ell_t(\theta_{1:T})
&=\grad\bar\ell_t(\theta_{\mathrm{LLM}})
+H_t^{\mathrm{LLM}}[\xi_{1:T}]+O\!\bigl(\lVert\xi_{1:T}\rVert^2\bigr),\\
\mathcal P_{\theta_t\to\theta_{\mathrm{LLM}}}\grad\bar\ell_t(\theta_t)
&=\grad\bar\ell_t(\theta_{\mathrm{LLM}})
+H_t^{\mathrm{LLM}}[\xi_t]+O\!\bigl(\lVert\xi_t\rVert^2\bigr).
\end{align*}
Subtracting the two expansions cancels the pretrained gradient and combines the Hessian terms into $H_t^{\mathrm{LLM}}[\xi_{1:T}-\xi_t]$.
Since $\lVert\xi_t\rVert^2+\lVert\xi_{1:T}\rVert^2=\lVert(\xi_t,\xi_{1:T})\rVert^2$, the combined remainder is $O\!\bigl(\lVert(\xi_t,\xi_{1:T})\rVert^2\bigr)$, uniformly in $t$.
\end{proof}

Both gradients have been expanded in $T_{\theta_{\mathrm{LLM}}}\mathcal M$, so neither the holonomy bound nor the approximation of $\eta_t$ is needed.
The remainder has the same order as in Theorem~\ref{thm:fix_broken_leg_transport}.

\paragraph{Substitution into the stationary condition.}
Combining Equation~\eqref{eq:exact-mismatch} with Theorem~\ref{thm:anchor_grad_mismatch}, and using $\rho$ as defined in the previous section, gives
\begin{equation}\label{eq:anchor-pre-collect-app}
\lambda\Bigl(\xi_{1:T}-\sum_{t=1}^T\alpha_t\,\xi_t\Bigr)
=
-\sum_{t=1}^T\alpha_t\,H_t^{\mathrm{LLM}}\bigl[\xi_{1:T}-\xi_t\bigr]
+O\!\bigl(\rho^2\bigr).
\end{equation}
Collecting terms in $\xi_{1:T}$,
\begin{equation}\label{eq:anchor-collected-app}
\Bigl(\lambda I+\sum_{t=1}^T\alpha_t\,H_t^{\mathrm{LLM}}\Bigr)\xi_{1:T}
=
\sum_{t=1}^T\alpha_t\bigl(\lambda I+H_t^{\mathrm{LLM}}\bigr)\xi_t
+O\!\bigl(\rho^2\bigr).
\end{equation}
Assuming the operator on the left is invertible, neglecting the $O(\rho^2)$ remainder yields the first order approximation
\begin{equation}\label{eq:anchor-xi-approx-app}
\hat\xi_{1:T}
=
\Bigl(\lambda I+\sum_{t=1}^T\alpha_t\,H_t^{\mathrm{LLM}}\Bigr)^{-1}
\sum_{t=1}^T\alpha_t\bigl(\lambda I+H_t^{\mathrm{LLM}}\bigr)\xi_t.
\end{equation}
Therefore,
\begin{equation}\label{eq:merge-hessian-anchor-app}
\hat\theta_{1:T}
=
\Exp_{\theta_{\mathrm{LLM}}}\!\left[
\Bigl(\lambda I+\sum_{t=1}^T\alpha_t\,H_t^{\mathrm{LLM}}\Bigr)^{-1}
\sum_{t=1}^T\alpha_t\bigl(\lambda I+H_t^{\mathrm{LLM}}\bigr)
\Log_{\theta_{\mathrm{LLM}}}(\theta_t)
\right].
\end{equation}
Equation~\eqref{eq:merge-hessian-anchor-app} gives the closed form merge approximation of Equation~\eqref{eq:merge-hessian-anchor}, now using the loss curvature at the pretrained model.

\paragraph{Replacing the Hessian at the pretrained model.}
As in Section~\ref{sec:method:closed_form_formula:anchor}, replacing $H_t^{\mathrm{LLM}}$ by the Fisher information $\mathcal I_t(\theta_{\mathrm{LLM}})$ in Equation~\eqref{eq:merge-hessian-anchor-app} gives the corresponding Fisher variant.
Both act on $T_{\theta_{\mathrm{LLM}}}\mathcal M$, so no parallel transport is required.
Algorithm~\ref{alg:fisher_pretrained} below computes the empirical diagonal Fisher for this expansion.
This replacement is not supported by Bartlett's identity, since the pretrained model is not fully converged on the task.
Nevertheless, the loss interpolation curves in Figures~\ref{fig:loss_landscape_interpolation} and~\ref{fig:loss_landscape_interpolation_llama} show no barrier between the pretrained and finetuned models, and the pretrained model already has task capabilities.
Moreover, the Fisher information encodes how sensitive the model's log-likelihood is to movement along each parameter direction.

The computation described below in Algorithm~\ref{alg:fisher_pullback} instead keeps the pretrained weights frozen and differentiates through $\Exp_{\theta_{\mathrm{LLM}}}$ at the finetuned task vector $\xi_t$.
Although these coordinates lie in the tangent space of the pretrained model, the likelihood is evaluated at $\theta_t$.
It therefore approximates $\widetilde{\mathcal I}_t$, with the additional approximation explained below, rather than computing $\mathcal I_t(\theta_{\mathrm{LLM}})$.

\input{inputs/appendix/fim_computation}

%% file: figures/latex/holonomy_sketch.tex
\begin{tikzpicture}[scale=1.15,line cap=round,line join=round,>=stealth]

\colorlet{manifoldfill}{gray!15}
\colorlet{manifolddraw}{gray!65!black}
\colorlet{geodcolor}{black}

\coordinate (LLM) at (-2.15,-0.80);
\coordinate (T)   at (-0.2,0.70);
\coordinate (M)   at (1.55,-0.80);

\fill[manifoldfill]
  (LLM)
  .. controls (-1.55,-0.10) and (-0.95,0.40) .. (T)
  .. controls (0.35,0.50) and (1.05,0.00) .. (M)
  .. controls (0.45,-1.40) and (-1.15,-1.40) .. (LLM);

\draw[manifolddraw,thick]
  (LLM)
  .. controls (-1.55,-0.10) and (-0.95,0.40) .. (T)
  .. controls (0.35,0.50) and (1.05,0.00) .. (M)
  .. controls (0.45,-1.40) and (-1.15,-1.40) .. (LLM);

\node[manifolddraw,font=\Large] at (-0.3,-0.35) {$\mathcal{M}$};

\draw[geodcolor,thick]
  (LLM) .. controls (-1.55,-0.10) and (-0.95,0.40) .. (T);

\draw[geodcolor,thick]
  (T) .. controls (0.35,0.50) and (1.05,0.00) .. (M);

\draw[geodcolor,thick]
  (M) .. controls (0.45,-1.40) and (-1.15,-1.40) .. (LLM);

\draw[geodcolor,->,thick]
  (-1.4,0.2) -- (-1.0,0.5);

\draw[geodcolor,->,thick]
  (0.65,0.5) -- (1.0,0.20);

\draw[geodcolor,->,thick]
  (0.0,-1.4) -- (-0.5,-1.4);

\fill (LLM) circle (2.2pt);
\fill (T) circle (2.2pt);
\fill (M) circle (2.2pt);

\node[below left=2pt,font=\Large] at (LLM) {$\theta_{\mathrm{LLM}}$};
\node[above=4pt,font=\Large] at (T) {$\theta_t$};
\node[below right=2pt,font=\Large] at (M) {$\theta_{1:T}$};

\end{tikzpicture}

%% file: inputs/appendix/fim_computation.tex
\subsection{Computing Fisher Information Matrices}\label{appendix:fim_computation}

\subsubsection{Replacing the Hessian with the Fisher information matrix}\label{appendix:method:main_method:replacing_hessian_fim}\label{sec:method:main_method:replacing_hessian_fim}
Working directly with the Riemannian Hessian $\mathrm{Hess}\,\bar\ell_t(\theta_t)$ in \eqref{eq:merge-hessian} is undesirable for two reasons.
First, it requires second-order derivatives of the loss, which are expensive to form and store at the scale of the OFT adapters.
Second, away from an exact minimizer the Hessian need not be positive semi-definite, and since our formula inverts $\bigl(\lambda I + \sum_t \alpha_t \widetilde{H}_t\bigr)$, a definite, well-conditioned operator is needed for the inverse to be stable.
The Fisher information matrix resolves both concerns, since it is assembled from first-order log-likelihood gradients and is positive semi-definite by construction.
This is also what makes a cheap \textit{diagonal} approximation viable, because the diagonal of the Fisher is a sum of squared gradient coordinates and hence nonnegative, whereas the diagonal of the Hessian can contain negative entries that would make $\bigl(\lambda I + \sum_t \alpha_t \widetilde{H}_t\bigr)$ indefinite and the merge unstable~\citep{matena2022mergingmodelsfisherweightedaveraging}.

Equation~\eqref{eq:merge-hessian} is derived for an arbitrary loss function.
However, an LLM is trained for next-token prediction using a negative log-likelihood.
Under this specific loss setting, by Bartlett's second identity~\citep{bartlett1953}, under the standard regularity conditions for likelihood models, the expected Hessian ($\nabla ^2$) equals the Fisher information matrix~\citep{shrestha2023naturalgradientmethodsperspectives},
\[
\mathcal{I}_t(\theta_t)
=
\mathbb{E}_{x\sim p_{\theta_t}}
\Big[
\nabla_{\theta_t}\log p_{\theta_t}(x)\,
\nabla_{\theta_t}\log p_{\theta_t}(x)^\top
\Big]
=
-\,\mathbb{E}_{x\sim p_{\theta_t}}
\Big[
\nabla^2_{\theta_t}\log p_{\theta_t}(x)
\Big]
\]
This motivates replacing the Hessian \(H_t\) in~\eqref{eq:merge-hessian} by the Fisher information matrix.
Denote
$
\widetilde{\mathcal I}_t
:=
\mathcal P_{\theta_t\to\theta_{\mathrm{LLM}}}
\circ\,\mathcal I_t(\theta_t)
\circ\,\mathcal P_{\theta_{\mathrm{LLM}}\to\theta_t}.
$
Substituting \(\widetilde{\mathcal I}_t\) for \(\widetilde{H}_t\) in \eqref{eq:merge-hessian} gives the Fisher variant directly,
\begin{equation}\label{eq:merge-fisher}
    \hat\theta_{1:T}
    =
    \Exp_{\theta_{\mathrm{LLM}}}\!\left[
    \Bigl(\lambda I + \sum_{t=1}^T \alpha_t\,\widetilde{\mathcal I}_t\Bigr)^{-1}
    \sum_{t=1}^T \alpha_t\bigl(\lambda I + \widetilde{\mathcal I}_t\bigr)
    \Log_{\theta_{\mathrm{LLM}}}(\theta_t)
    \right].
\end{equation}
This is our final merging formula. It has the same structure as~\eqref{eq:merge-hessian}, but uses the Fisher information, which is always positive semi-definite and can be estimated from data without computing second-order derivatives, in place of the Hessian.

Two approximations bring \(\mathcal I_t\) within reach at modern neural-network scale.
First, the full matrix is prohibitively expensive to form and invert, so we keep only its \emph{diagonal}, which reduces the operator to one scalar per coordinate.
Second, we must choose where the samples come from: the \emph{true} Fisher takes the exact expectation under $p_{\theta_t}$, the \emph{Monte Carlo} Fisher approximates it by generating sequences from $p_{\theta_t}$, and the \emph{empirical} Fisher evaluates the same log-likelihood gradients on task data \(x_i\sim p_t\)~\citep{shrestha2023naturalgradientmethodsperspectives}.
We use the empirical one, as the first two require autoregressive generation and make the estimate depend on the decoding scheme, while the empirical variant only needs a teacher-forced pass over data we already hold.
The gap closes in our regime, since the estimators coincide when $p_{\theta_t}$ matches $p_t$ and each $\theta_t$ is a converged finetune on task $t$.

The estimator we use is therefore the \emph{empirical diagonal} Fisher, denoted $\widehat{\mathcal I}_t$, where the hat marks both approximations at once.
For samples \(x_i\sim p_t(x)\), where $p_t(x)$ is the data distribution for task $t$ and \(\operatorname{diag}(\cdot)\) denotes the diagonal linear operator with the given vector on its diagonal,
\begin{equation}
\widehat{\mathcal I}_t(\theta_t)
:=
\mathrm{diag} \left(
\frac{1}{N}
\sum_{i=1}^N
\nabla_{\theta_t}\log p_{\theta_t}(x_i)
\odot
\nabla_{\theta_t}\log p_{\theta_t}(x_i)
\right).
\end{equation}
\rev{17}{We use $N=4096$ samples from the training split of each task, or the full split for \texttt{MBPP} and \texttt{WikiText}, which are smaller.}
\revq{11}{On one H200, the twelve Fishers with up to $4096$ samples per task took $118$ and $201$ minutes for \qwen and \llama\unskip.}
It is important to note that a diagonal approximation of the Fisher matrix is essentially doing a \textit{weighted average} of the different coordinates of the task vectors.

\subsubsection{Why a diagonal approximation?}\label{appendix:fim_approximations}
\input{inputs/appendix/fim_approximations}

\subsubsection{\texorpdfstring{Computing the diagonal Fisher matrices in practice}{Computing the diagonal Fisher matrices in practice}}\label{appendix:proofs:transport_diagonalization}\label{appendix:fim_computation:practical}
In practice, to compute $\mathcal I_t(\theta_t)$ we can materialize the finetuned rotations into full model matrices, initialize new OFT coordinates to the identity and backpropagate on these, keeping the materialized weights outside the computation tree.
The Fisher matrices obtained then live in the tangent space of each individual finetune.
To express them in the common tangent space of the pretrained model, we parallel transport each sample's score before squaring its coordinates. Diagonalizing first would discard information that transport mixes into the diagonal. The following proposition gives the resulting estimator without constructing a full Fisher matrix.
\begin{proposition}[Transport before diagonalization]\label{prop:transported_fisher}
Let $g_{t,x}$ be the coordinates of the per-sample log-likelihood gradient in an orthonormal tangent basis at $\theta_t$, and let $P_t$ represent parallel transport to $\theta_{\mathrm{LLM}}$ in these coordinates.
For each coordinate $a$, the diagonal of the transported Fisher satisfies
\begin{equation}
\left[\operatorname{diag}(\widetilde{\mathcal I}_t)\right]_a
=\mathbb E\!\left[(P_tg_{t,x})_a^2\right].
\end{equation}
Hence, the transported diagonal Fisher can be computed by transporting per-sample scores and then squaring their coordinates, without materializing either $P_t$ or the full Fisher matrix.
\end{proposition}
\begin{proof}
The transported Fisher is the expectation of the outer product of the transported score with itself. Its $a$-th diagonal entry is therefore the expectation of the squared $a$-th score coordinate.
\end{proof}
For the empirical estimate, we replace the expectation by an average over task data. All algorithms square each sample's gradient separately and then average; squaring a batch-averaged gradient would give a different estimator. In the algorithms, $v$ accumulates squared coordinates and $\odot$ denotes coordinate-wise multiplication.
However, we observed that the Fisher entries are small and varied in value (percentile 50 of matrix entries of order $10^{-7}$).
Consequently, operating on these matrices carried floating point errors.
Thus, we opted for an approximate way of computing the diagonal Fisher information matrices directly from the tangent space of the pretrained model.
In this case, we do not materialize the weights and rather initialize the parameters to the OFT coordinates obtained during finetuning, keeping the pretrained weights frozen.
Algorithm~\ref{alg:fisher_pullback} makes the composition with $\Exp_{\theta_{\mathrm{LLM}}}$ explicit. We differentiate at the finetuned task vector $\xi_t$, so the likelihood is still evaluated at the finetuned model. The resulting gradients are expressed in the common tangent coordinates.
\begin{algorithm}[H]
\caption{Diagonal Fisher directly in the pretrained tangent space}\label{alg:fisher_pullback}
\begin{algorithmic}[1]
\Require Pretrained weights, finetuned OFT coordinates, task data $\mathcal D_t$
\State Freeze the pretrained weights and initialize OFT parameters with the finetuned coordinates.
\State Use the finetuned tangent coordinates: $\xi_t\gets\Log_{\theta_{\mathrm{LLM}}}(\theta_t)$.
\State Initialize the diagonal accumulator: $v\gets0$.
\For{each sample $x\in\mathcal D_t$}
\State Evaluate $\log p_{\Exp_{\theta_{\mathrm{LLM}}}(\xi)}(x)$ at $\xi=\xi_t$.
\State Backpropagate through $\Exp$ to obtain the gradient in tangent coordinates.
\Statex \hspace{\algorithmicindent}$h_{t,x}\gets\left.\nabla_\xi\log p_{\Exp_{\theta_{\mathrm{LLM}}}(\xi)}(x)\right|_{\xi=\xi_t}$.
\State Accumulate its squared coordinates: $v\gets v+h_{t,x}\odot h_{t,x}$.
\EndFor
\State \Return the averaged diagonal Fisher: $\operatorname{diag}(v/|\mathcal D_t|)$.
\end{algorithmic}
\end{algorithm}
In principle, this highlights an alternative way of formulating the problem, where we express everything from the Euclidean lens of the tangent space of the pretrained model.
Differentiating through $\Exp$ generally differs from parallel transporting the score. Using these tangent-coordinate estimates in place of the transported Fisher therefore adds a geometric approximation, beyond empirical sampling and diagonal truncation. It does not compute the Fisher at the pretrained model. When the Cayley transform approximates $\Exp$, backpropagation passes through that transform as well.
Even though we obtain better results than other baselines (see Table \ref{tab:results}), in manifolds with more complicated geometries, this approximation might be overly detrimental, calling for the need of following the former method.
In the diffusion experiments of Appendix~\ref{appendix:exp:diffusion}, we follow the former method together with floating point stabilization and matrix renormalization heuristics that empirically helped improve performance.

For the pretrained expansion, Algorithm~\ref{alg:fisher_pretrained} evaluates the score at $\xi=0$, so the likelihood is evaluated at $\theta_{\mathrm{LLM}}$ and no transport is needed.
\begin{algorithm}[H]
\caption{Diagonal Fisher at the pretrained model}\label{alg:fisher_pretrained}
\begin{algorithmic}[1]
\Require Pretrained weights, task data $\mathcal D_t$
\State Freeze the pretrained weights; initialize OFT tangent coordinates to $\xi=0$ and $v\gets0$.
\For{each sample $x\in\mathcal D_t$}
\State $h_{t,x}\gets\left.\nabla_\xi\log p_{\Exp_{\theta_{\mathrm{LLM}}}(\xi)}(x)\right|_{\xi=0}$.
\State $v\gets v+h_{t,x}\odot h_{t,x}$.
\EndFor
\State \Return $\widehat{\mathcal I}_t(\theta_{\mathrm{LLM}})=\operatorname{diag}(v/|\mathcal D_t|)$.
\end{algorithmic}
\end{algorithm}

%% file: inputs/appendix/fim_approximations.tex
The merging method proposed in this work weights tangent coordinates with a \emph{diagonal} approximation of the Fisher information matrix (FIM).
This choice is forced by memory rather than by accuracy considerations, and this section quantifies the cost of the alternatives.
Table~\ref{tab:fim_approx_sizes} compares the number of entries required by four FIM approximations over the trainable OFT coordinates.
The diagonal approximation stores one Fisher value per parameter.
The blockwise approximation stores a dense Fisher matrix within each logical OFT block, ignoring correlations across blocks.
The layerwise approximation groups all trainable OFT parameters within each transformer layer and stores one dense Fisher block per layer.
The full approximation stores a dense matrix over all trainable OFT parameters, capturing all correlations but scaling quadratically with the total number of parameters.

\input{_tables/fim_approx_sizes}

To put these numbers in perspective, at four bytes per entry in single precision the diagonal approximation for \llama occupies roughly $77$\,MB, while the blockwise approximation, the coarsest alternative that captures any correlation, already requires roughly $38$\,GB.
The layerwise and full approximations would require approximately $47$\,TB and $1.5$\,PB respectively, and the corresponding numbers for \qwen scale analogously ($52$\,MB, $26$\,GB, $19$\,TB, and $676$\,TB).
Only the diagonal approximation is therefore practical at the scale considered in this work, which motivates the interest in structured estimates, such as Kronecker factored approximations, that interpolate between the diagonal and blockwise regimes.

%% file: _tables/fim_approx_sizes.tex
\begin{table}[H]
\centering
\caption{Number of FIM entries required by different approximations.}
\label{tab:fim_approx_sizes}
\begin{tabular}{lrrrr}
\toprule
Model & Diagonal & Blockwise & Layerwise & Full \\
\midrule
\llama & 19,300,352 & 9,572,974,592 & 11,640,737,103,872 & 372,503,587,323,904 \\
\qwen  & 12,999,168 & 6,447,587,328 & 4,693,843,574,784  & 168,978,368,692,224 \\
\bottomrule
\end{tabular}
\end{table}

%% file: inputs/appendix/experimental_setup.tex
\subsection{Experimental Setup for LLM task addition.}\label{appendix:experimental_setup_llm_task_addition}
\paragraph{Task datasets.}
Table~\ref{tab:dataset} summarizes the datasets used to evaluate model performance across a broad set of language understanding and generation tasks. The benchmark combines question answering, summarization, translation, language modeling, mathematical reasoning, and code generation datasets, with each task evaluated using the metric most commonly associated with its target output format.
All evaluations make use of the LLM evaluation harness tool \citep{zenodo2024evalharness}, where details on the datasets can be found.

\begin{table}[!htbp]
\centering
\footnotesize
\captionsetup{font=small,skip=3pt}
\begin{tabular}{p{0.2\textwidth}p{0.54\textwidth}p{0.17\textwidth}}
\toprule
\textbf{Dataset} & \textbf{Description} & \textbf{Performance Metric} \\
\midrule
CoQA & Conversational reading-comprehension questions with free-form answers grounded in a passage. & F1 \\
\midrule
NQ Open & Open-domain natural questions requiring short answer generation. & Exact Match \\
\midrule
TriviaQA & Trivia-style open question answering with alias-based answer matching. & Exact Match \\
\midrule
MedDialog$^\ast$ & Medical dialogue response and summarization examples. & BERT Score \\
\midrule
WMT16 En De & English-to-German machine translation pairs. & BLEU \\
\midrule
WikiText & General-domain Wikipedia text for causal language modeling. & Inverse Word Perplexity \\
\midrule
CNN Daily Mail$^\ast$ & News articles paired with multi-sentence summaries. & ROUGE L \\
\midrule
XSum$^\ast$ & News documents paired with single-sentence abstractive summaries. & ROUGE L \\
\midrule
bAbI$^\ast$ & Synthetic story-based reasoning questions with short textual answers. & Exact Match \\
\midrule
SQuADv2$^\ast$ & Extractive passage questions including answerable and unanswerable cases. & F1 \\
\midrule
MBPP & Python programming problems specified by natural-language prompts and tests. & Pass At 1 \\
\midrule
MATH500 & Competition-style mathematical problems requiring exact final answers.
The adapter for this evaluation was trained on the Numinamath dataset.
& Exact Match \\
\bottomrule
\end{tabular}
\caption{Composition and evaluation metrics. Datasets marked with $^\ast$ were evaluated with at most $1000$ evaluation samples.}
\label{tab:dataset}
\end{table}

\paragraph{Finetuning.}\label{appendix:experimental_setup:finetuning}
Each adapter is trained from an identity-initialized OFT adapter (Cayley--Neumann parametrization, block size $32$, block structure in Appendix~\ref{appendix:oft_specs}) for one epoch on the training split of its task, with AdamW, learning rate $2\times10^{-4}$, linear decay without warmup, no weight decay ($\lambda=0$), gradient clipping at $1.0$, effective batch size $64$, bf16 precision and maximum sequence length $1024$.
The loss is the next-token cross-entropy on the answer tokens only.
We hold out $10\%$ of the training split for validation, cap training at $2^{16}$ examples, use seed $42$ for all runs, and keep the adapter at the end of the epoch without checkpoint selection.

\subsection{Robustness on LLMs}\label{appendix:experiments:subsets}\label{appendix:experiments:subsets:orders}
\rev{19}{The nested subset $S_k$ contains the first $k$ tasks of one of three random orders of the twelve adapters (seeds $1$, $2$, $3$), shared by both backbones and listed in Table~\ref{tab:subset-orders}.
For every order and subset we merge with OrthoMerge and with the diagonal Fisher merge centered in the pretrained ($\lambda=0$, $\alpha_t=1$), reusing the Fisher of each task computed once at $\LLM$.
Each merge is evaluated on all twelve datasets with the LLM evaluation harness \citep{zenodo2024evalharness} and the metrics of Table~\ref{tab:dataset}, on the first $128$ examples of each split and with the harness seed set to that of the order.
We average the metric over all twelve tasks, including those not in $S_k$, and report its mean and sample standard deviation across orders.
The merges at $S_{12}$ coincide, so their deviation reflects only evaluation noise.}

\paragraph{Stability metric.}\label{appendix:experiments:subsets:stability}
\rev{22}{The right panel of Figure~\ref{fig:subset-robustness} measures how much the score of a task moves as further tasks are added after it enters the merge.
For a fixed backbone, order and method, let $m_t(S_k)$ be the metric on dataset $t$ of the merge $\hat{\theta}_{S_k}$, and let $K_t=\{k_t, k_t+2, \ldots, 12\}$, where $k_t$ is the subset size at which $t$ enters.
The stability of $t$ is the sample standard deviation of its metric over these merges,
\begin{equation*}
    \sigma_t = \sqrt{\frac{1}{|K_t|-1}\sum_{k\in K_t}\bigl(m_t(S_k)-\bar{m}_t\bigr)^2},
    \qquad
    \bar{m}_t = \frac{1}{|K_t|}\sum_{k\in K_t} m_t(S_k).
\end{equation*}
Scores before $t$ enters are excluded, so $\sigma_t=0$ means that later tasks do not interfere with $t$, while a large $\sigma_t$ means that some of them overwrite it.
Unlike the error bars of the left panel, which vary the order at a fixed subset size, $\sigma_t$ varies the subset size within one order.
The two tasks entering at $S_{12}$ have a single score and are dropped, leaving ten values per order, backbone and method; the violins show a kernel density estimate of the pooled values and the black bar their mean.}

\begin{table}[!htbp]
\centering
\footnotesize
\captionsetup{font=small,skip=3pt}
\resizebox{\linewidth}{!}{%
\begin{tabular}{lllllll}
\toprule
 & $S_2$ & $S_4\setminus S_2$ & $S_6\setminus S_4$ & $S_8\setminus S_6$ & $S_{10}\setminus S_8$ & $S_{12}\setminus S_{10}$ \\
\midrule
Seed 1 & XSum, MATH500 & CoQA, bAbI & WikiText, CNN/DM & MedDialog, MBPP & WMT16, NQ Open & SQuADv2, TriviaQA \\
Seed 2 & SQuADv2, MATH500 & MedDialog, WMT16 & XSum, CNN/DM & bAbI, TriviaQA & WikiText, MBPP & NQ Open, CoQA \\
Seed 3 & NQ Open, XSum & MBPP, CoQA & CNN/DM, MATH500 & WMT16, WikiText & TriviaQA, bAbI & SQuADv2, MedDialog \\
\bottomrule
\end{tabular}}
\caption{\protect\rev{19}{Tasks added at each subset size for the three random seeds, shared by both backbones. MATH500 denotes the adapter trained on NuminaMath.}}
\label{tab:subset-orders}
\end{table}

\begin{figure}[!htbp]
    \centering
    \includegraphics[width=\linewidth]{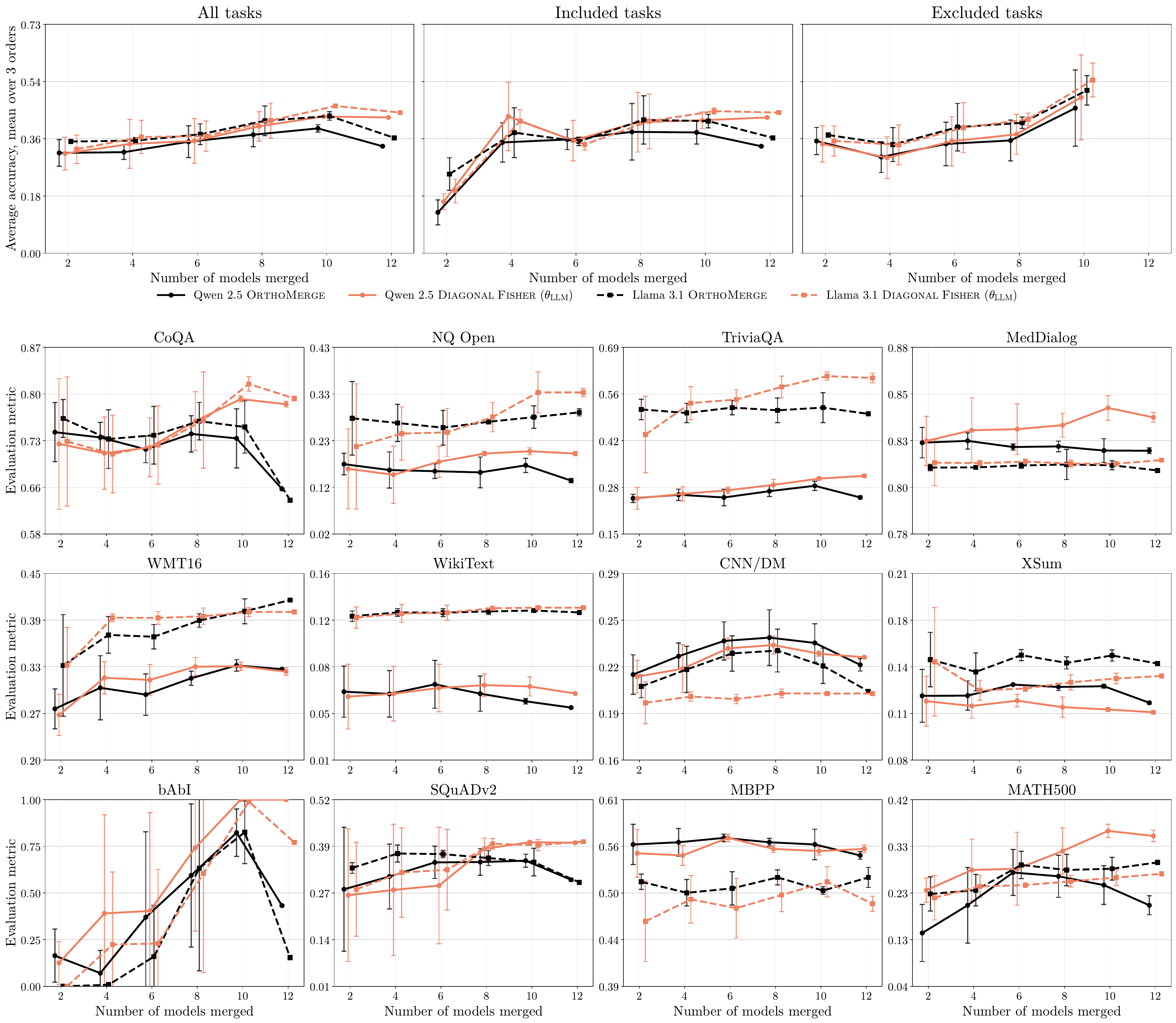}
    \caption{\protect\rev{19}{Robustness to the number of jointly merged tasks over three random task orders, mean and standard deviation across orders. Top, average metric over all datasets, over the datasets included in the merge and over those not included. Bottom, evaluation metric of each dataset against the number of models merged.}}
    \label{fig:subset-seeds-groups}
\end{figure}

\rev{19}{Figure~\ref{fig:subset-seeds-groups} complements Figure~\ref{fig:subset-robustness}: its top row averages the metric over all, included and not yet included datasets, and its bottom grid reports each dataset, as mean and standard deviation over orders.
Both methods score almost identically on the excluded datasets, so their differences arise only on the merged tasks.
The drop of OrthoMerge at twelve tasks comes mainly from \texttt{bAbI}, \texttt{CoQA} and \texttt{SQuADv2} on both backbones and from \texttt{MATH500} and \texttt{NQ Open} on \qwen\unskip, where the diagonal Fisher merge retains most of its performance.}

%% file: inputs/appendix/exps.tex
\begin{assumption}[Geodesic mode connectivity between pretrained and finetunes]\label{assump:lmc}
The pretrained model and all of its finetunes lie in a single low-loss basin, and the path joining the pretrained and every finetuned model stays within it.
Lying in such a basin means sitting near a local minimum of the task loss hence being well trained.
\end{assumption}

\paragraph{Motivation.}
Finetuned models optimized independently from the same pretrained initialization tend to lie in the same low-loss basin \citep{Neyshabur2020whatisbeingtransferred}.
This phenomenon can be caused due to symmetry orbits being present in the model, which lead to functionally equivalent representations of the same network \citep{yukhimchuk2026privacysymmetryorthogonallyequivariant, zhao_symmetry_2025}.
This property has been extensively exploited in the literature, with an early application given by \citet{wortsman2022modelsoups}, who average many models finetuned from one checkpoint under different hyperparameter configurations and find the average often improves over the best individual model.
Being in a low-loss basin amounts to sitting near a local minimum of the task loss, so verifying it is also useful for Section~\ref{appendix:method:main_method:replacing_hessian_fim}, since replacing the Hessian by the Fisher information requires the model to be well fitted to the task.

\paragraph{Experimental setup.}
For each task, we interpolate geodesically on $\mathrm{SO}(n)$ between the pretrained adapter state, represented by the identity transformation at $\alpha=0$, and the corresponding finetuned OFT adapter at $\alpha=1$.
We excluded $\textrm{MATH500}$ task because it is the only one where the evaluation set is out of distribution with respect to the training and validation sets, hence presents a distribution shift and the loss increases monotonically.
We interpolate each model using $\xi_t(\alpha) := \Exp_{\theta_{\mathrm{LLM}}}(\alpha \Log_{\theta_{\mathrm{LLM}}}(\theta_t))$ and compute the average causal-language-model cross-entropy~\citep{shannon1948entropy, bengio2003neural} loss on a held-out evaluation dataset for each of these interpolated models.
We further extrapolate the model to $\alpha=2$, which implies doubling the tangent task vector.
For this interpolation and extrapolation we use a total of 30 evenly spaced $\alpha$ points.
Losses are computed on the test split using 256 examples per task, batch size 64, and maximum sequence length 512.

\begin{figure}
    \centering
    \includegraphics[width=\linewidth]{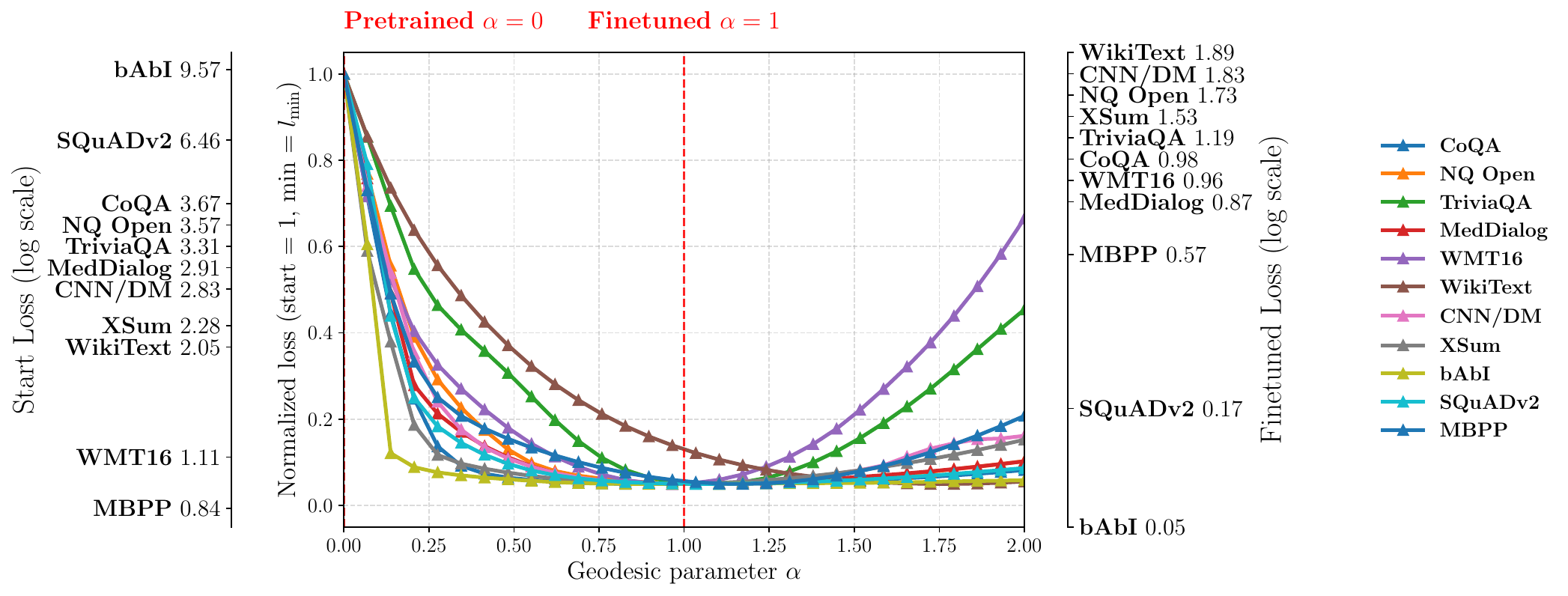}
    \caption{
    Loss interpolation for \chg{\qwen\unskip}, showing how the \chg{evaluation} loss changes along a geodesic path between model checkpoints.
    Given geodesic parameter $\alpha$, the interpolation is $\xi_t(\alpha) := \Exp_{\theta_{\mathrm{LLM}}}(\alpha \Log_{\theta_{\mathrm{LLM}}}(\theta_t))$.
    Each curve is normalized so that its maximum coincides with $1$ and its minimum with $0$; the outer margins report the unnormalized pretrained ($\alpha=0$, left) and finetuned ($\alpha=1$, right) losses.
    Results for \llama are in Figure~\ref{fig:loss_landscape_interpolation_llama}.
    }
    \label{fig:loss_landscape_interpolation}
\end{figure}

\begin{figure}[htbp]
    \centering
    \includegraphics[width=\linewidth]{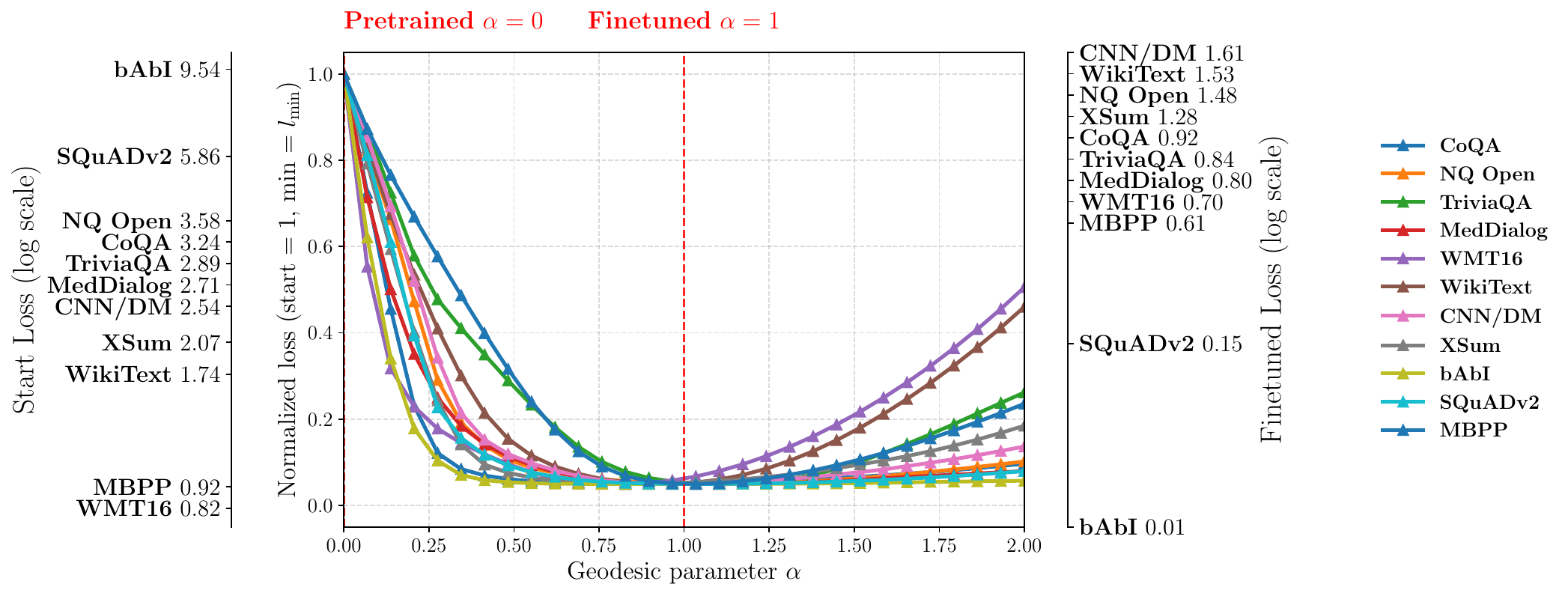}
    \caption{
    Loss interpolation for \chg{\llama\unskip}, showing how the \chg{evaluation} loss changes along a geodesic path between model checkpoints.
    Given geodesic parameter $\alpha$, the interpolation is $\xi_t(\alpha) := \Exp_{\theta_{\mathrm{LLM}}}(\alpha \Log_{\theta_{\mathrm{LLM}}}(\theta_t))$.
    Each curve is normalized so that its maximum coincides with $1$ and its minimum with $0$; the outer margins report the unnormalized pretrained ($\alpha=0$, left) and finetuned ($\alpha=1$, right) losses.
    }
    \label{fig:loss_landscape_interpolation_llama}
\end{figure}

\paragraph{Results.}
Figure~\ref{fig:loss_landscape_interpolation} shows the evaluation loss along the geodesic $\xi_t(\alpha) := \Exp_{\theta_{\mathrm{LLM}}}(\alpha \Log_{\theta_{\mathrm{LLM}}}(\theta_t))$ connecting the pretrained model ($\alpha=0$) to each finetuned model ($\alpha=1$), and extrapolating up to $\alpha=2$.
Since each loss curve has a different range, we normalize each loss curve such that the maximum coincides with $1$ and the minimum with $0$.
We then present the pretrained and finetuned losses in the two outside margins to give an idea on the actual ranges.
We see that the loss goes progressively down for $\alpha \in [0,1]$ for every task, with no intermediate barrier, confirming that there is geodesic mode connectivity between the models.
Bear in mind that the pretrained is not fully in the basin but might have zero-shot task capabilities.
Beyond the finetuned checkpoint, for $\alpha \in [1,2]$, most tasks (e.g.\ bAbI, SQuADv2, MBPP) remain essentially flat at their near-minimal loss, whereas for a few others (WikiText, TriviaQA, WMT16) the loss increases again past $\alpha \approx 1.1$.
This shows that the geodesic minimum does not always coincide exactly with the finetuned checkpoint, and that further extrapolation along the same direction eventually leaves the low-loss basin for some tasks, while for others the finetune already sits in a wide, flat region of the landscape.
This insight also highlights the importance of accounting for the effect of the loss for tasks that lie in a more narrow loss basin, since overshooting (a merge factor of $\alpha_t > 1$) can be detrimental to the merge.
Figure~\ref{fig:loss_landscape_interpolation_llama} reports the same experiment for \llama\unskip.

%% file: inputs/appendix/diffusion_experiments.tex
The framework of Section~\ref{sec:method:main_method:merging_setup} was developed assuming an LLM autoregressive loss.
We now test if it straightforwardly generalizes to a new modality by merging orthogonal adapters of Stable Diffusion XL~\citep{podell2024sdxl}, a latent diffusion model for image generation.
In fact, image diffusion is the original modality for which OFT was proposed~\citep{qiu2023controlling}.

\subsection{\texorpdfstring{FIM differences and normalization}{FIM differences and normalization}}\label{appendix:experiments:diffusion}
Applying the standard method with raw diagonal Fisher estimates leads to poor results.
Analyzing the matrices $\widetilde{\mathcal{I}}$ reveals that the raw estimates cause the concept adapter to dominate over the style adapter, so the merge is completely dominated by concepts in many cases.

To fix this issue, we normalize $\widetilde{\mathcal{I}}$ by the trace or the Frobenius norm of each block independently, where FIM blocks correspond to the $\mathrm{SO}(n)$ block-wise structure described in Appendix~\ref{appendix:preliminaries:methodological_background:oft}.
That is, $F / trace(F)$ or $F / \|F\|_F$. Since the FIM are diagonal this is equivalent to $L1$ and $L2$, respectively, normalization of the diagonal as seen as a vector.
We also tested a layer-trace variant, which normalizes by the trace over all blocks of the same layer jointly.

\begin{figure}[htbp]
    \centering
    \begin{subfigure}[b]{0.9\textwidth}
        \centering
        \includegraphics[width=\textwidth]{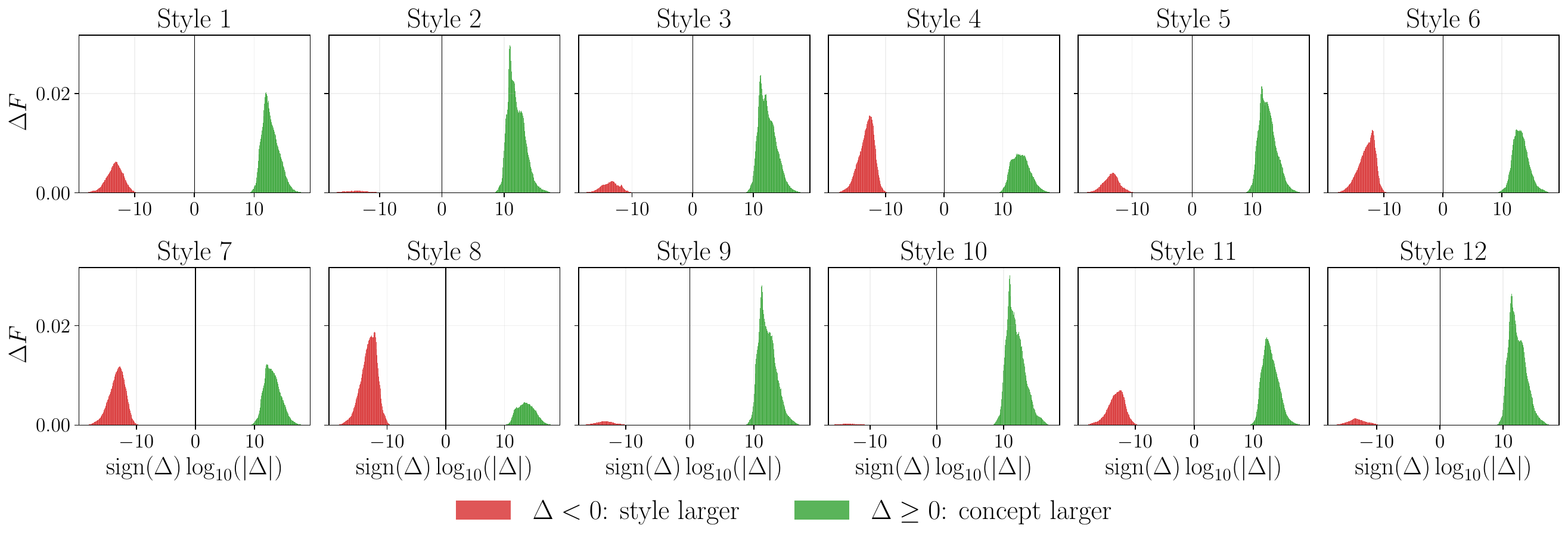}
        \caption{Raw FIM estimates}
        \label{fig:fim-grids:raw}
    \end{subfigure}
    \\
    \begin{subfigure}[b]{0.9\textwidth}
        \centering
        \includegraphics[width=\textwidth]{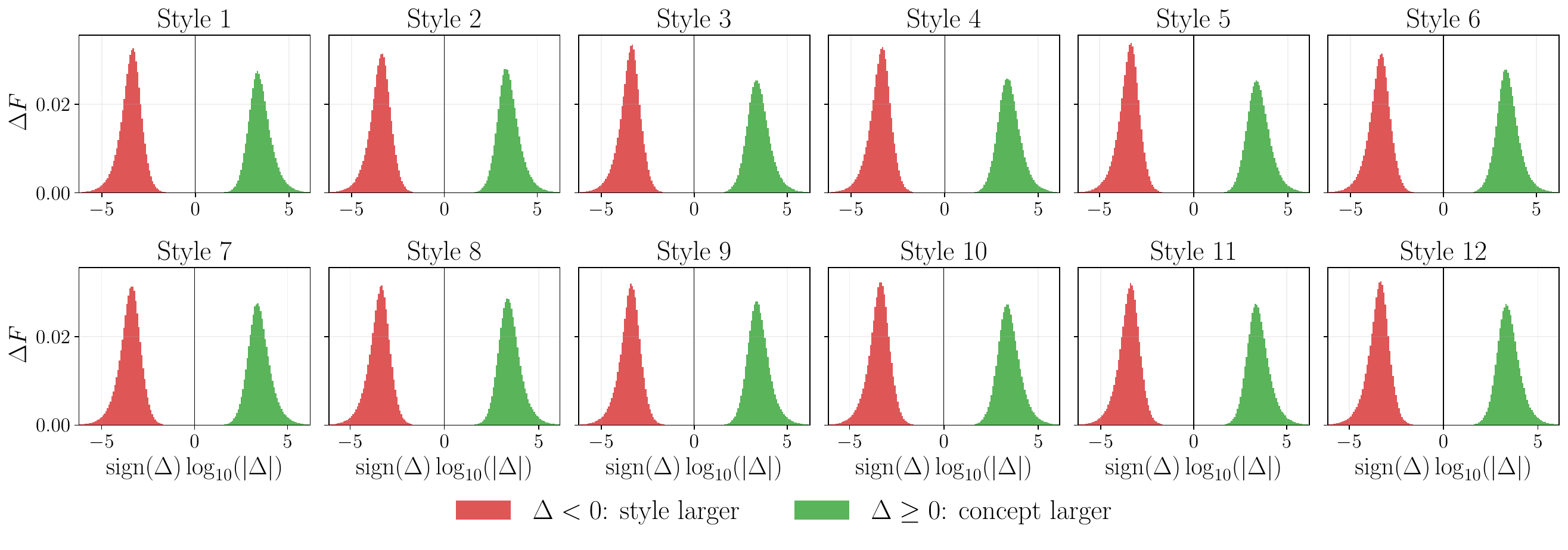}
        \caption{Per-block trace normalization}
        \label{fig:fim-grids:trace}
    \end{subfigure}
    \\
    \begin{subfigure}[b]{0.9\textwidth}
        \centering
        \includegraphics[width=\textwidth]{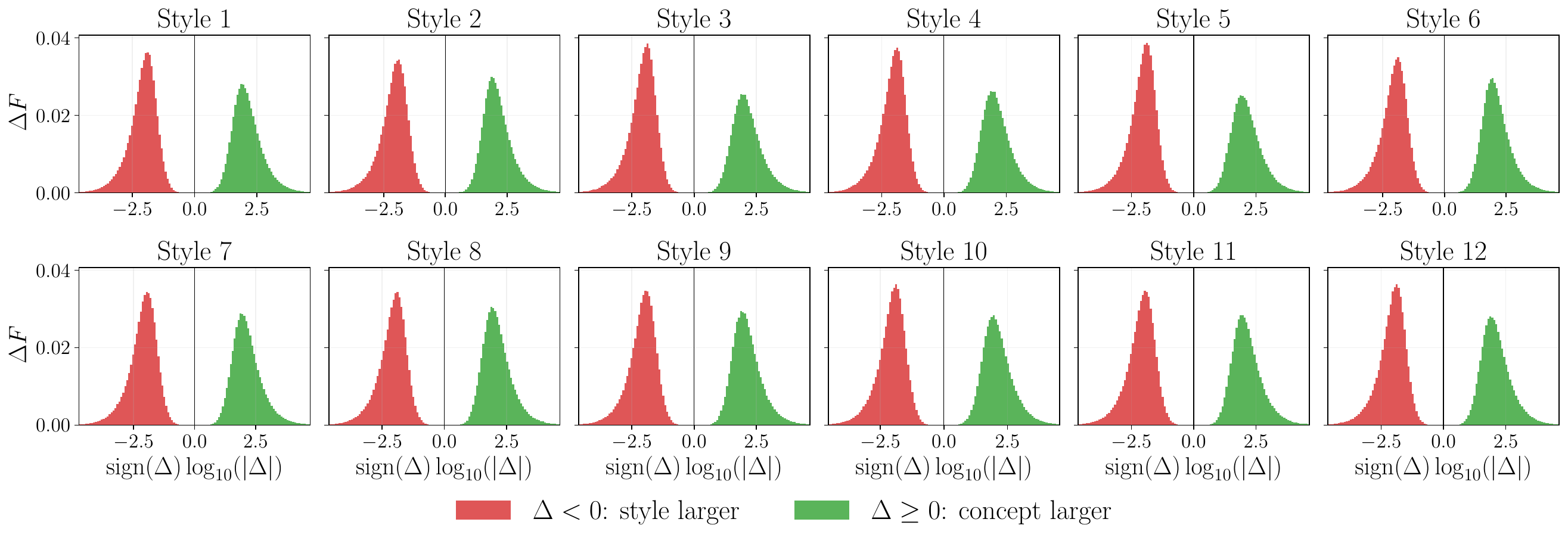}
        \caption{Per-block Frobenius-norm normalization}
        \label{fig:fim-grids:frobenius}
    \end{subfigure}
    \caption{Style-averaged distributions of the signed log magnitude difference $\mathrm{sign}(\Delta)\log_{10}|\Delta|$ between the Fisher entries of each style adapter and the average over concept adapters, for the raw estimates and after per-block trace and Frobenius-norm normalization.
    Positive values indicate that the concept entry is larger.}
    \label{fig:fim-grids}
\end{figure}

For every style adapter, Figure~\ref{fig:fim-grids} shows the distribution of the signed log magnitude difference $\mathrm{sign}(\Delta)\log_{10}|\Delta|$ between its Fisher entries and those of the concept adapters, averaged per concept, so each panel reads as one style against the average of all concepts.
Positive (green) mass indicates that the concept entry is larger, negative (red) mass that the style entry is larger.
For the raw estimates in Figure~\ref{fig:fim-grids:raw}, the positive mode sits around ten orders of magnitude for every style and carries most of the mass, quantifying the concept dominance discussed above.
Normalizing each block by its trace, Figure~\ref{fig:fim-grids:trace}, makes the distributions symmetric between the two adapters and compresses the differences to roughly five orders of magnitude, and normalizing by the Frobenius norm, Figure~\ref{fig:fim-grids:frobenius}, compresses them further to under three, yielding the most balanced comparison between style and concept.
We noticed that the concept axis does not present as much change as the style axis, hence we averaged concept distributions for a simpler visualization.

The noise prediction $L_2$ loss averaged over the diffusion generation timesteps is not a log-likelihood loss, so Bartlett's identity does not apply. Moreover, only one image and one prompt are available during computation, a very low data regime compared to the LLM setting, where thousands of samples are available. The need to average over diffusion sampling steps also leads to squashing information of the denoising process.
The numerical stability of the FIM has also been problematic, with entries averaging around $10^{-12}$, requiring floating point stabilization.

\clearpage
\subsection{Pareto frontier}
\paragraph{Experimental Setup.}
The diffusion backbone is Stable Diffusion XL Base 1.0, and the adapters use the Group-and-Shuffle Orthogonal Finetuning (GSOFT) parameterization with the Cayley transform.
We use the 18 GSOFT finetunes, see Section~\ref{sec:preliminaries:methodological_background:oft}, from \citet{aliev2026orthofusetrainingfreeriemannianfusion}, $12$ style adapters (paintings) and $6$ concept adapters (animals).
We use a single prompt, \texttt{a <concept> in style <style>}, and generate $2$ images for each interpolation parameter in a grid of values of $t$ ranging from $0$ to $1$, setting $(\alpha_1,\alpha_2)=(1-t,t)$ for the anchored formulation.
We use the same correction as the original OrthoFuse authors, $\eta(t)=1+4t(1-t)$~\citep{aliev2026orthofusetrainingfreeriemannianfusion}.
For the different merging methods, we compute the frontier with and without this correction.
Uncorrected OrthoFuse is exactly the geodesic joining the two adapters, that is, the Fisher-weighted geodesic of Section~\ref{sec:method:fisher_geodesic} with $\widetilde{\mathcal{I}}_1=\widetilde{\mathcal{I}}_2=I$, where $I$ denotes the identity operator in the tangent space.
It is therefore the controlled baseline for the uncorrected Fisher geodesic, which is the same curve plus the Fisher weighting of the tangent coordinates, and the same pairing holds once the $\eta(t)$ correction is applied to both.
For each interpolation value, we compute CLIP~\citep{radford2021clip} and DINO~\citep{caron2021emergingpropertiesselfsupervisedvision} similarity between the generated images and the style and concept reference images, and plot style similarity against concept similarity to obtain each method's Pareto frontier.
All FIM are normalized using trace normalization.
All samples are generated with 50 denoising steps and classifier-free guidance scale 5.0.

\begin{figure}[H]
    \centering
    \includegraphics[width=0.9\linewidth]{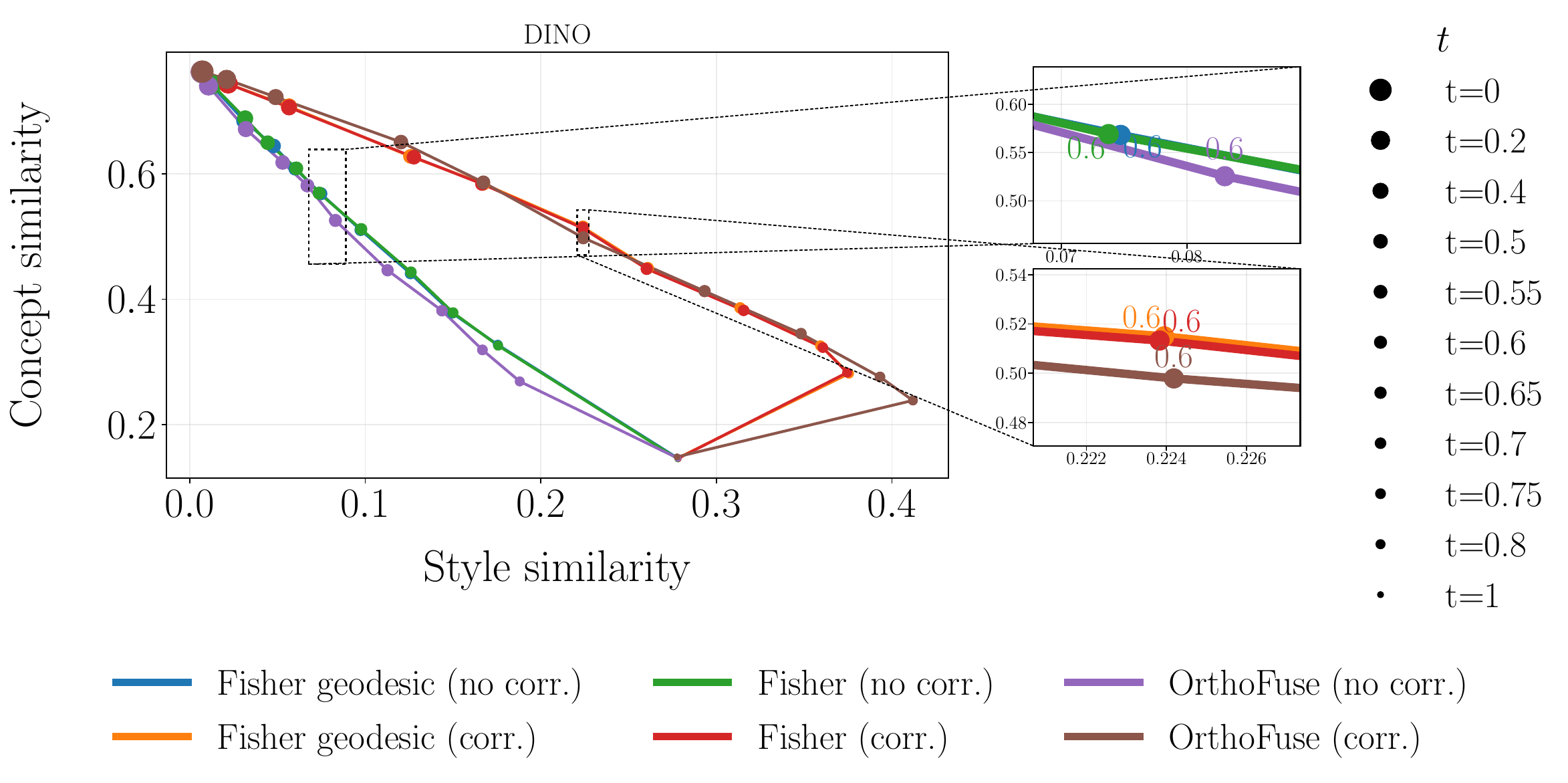}
    \caption{Pareto frontier for different values of the interpolation parameter.
    Correction implies postprocessing of the merged path between style and concept of the form $1 + 4 t (1-t)$.
    $t=0$ means the merge is closest to the concept; $t=1$ means closest to the style.
    }
    \label{fig:pareto_dino}
\end{figure}

\paragraph{Results.}
In Figure~\ref{fig:pareto_dino} we observe that the frontiers split into two clusters governed by the correction: applying the correction moves the whole Pareto frontier up and to the right, while within each cluster the effect of the Fisher weighting is comparatively small.
The two zooms around $t = 0.6$ make this effect precise.
Without the correction (top zoom), the Fisher variants lie strictly above OrthoFuse, so the FIM alone does shift the frontier towards a better merge.
Once the correction is applied (bottom zoom), however, this advantage breaks down, the three curves nearly collapse, and the residual difference is negligible compared to the shift induced by the correction itself.
Moreover, for $t = 1$, corrected OrthoFuse achieves a higher style similarity than the Fisher based methods.
Hence, we conclude that the rescaling plays the bigger role, and the gains from the Fisher weighting disappear when the correction prescribed by OrthoFuse is applied.

\clearpage
\begingroup
\setlength{\intextsep}{6pt}
\captionsetup{font=small,skip=4pt}
\captionsetup[subfigure]{font=footnotesize,skip=2pt}
\subsection{\texorpdfstring{Interpolation and dataset images}{Interpolation and dataset images}}\label{sec:diffusion-experiments}
\subsubsection{\texorpdfstring{Dataset images}{Dataset images}}
Figure~\ref{fig:dataset_diffusion_concepts} shows one training sample per concept, and Figure~\ref{fig:dataset_diffusion_styles} the style images used for the diffusion experiments.
\input{figures/dataset_diffusion/all_concepts}
\input{figures/dataset_diffusion/all_styles}

\subsubsection{Interpolation examples}\label{appendix:experiments:interpolation_examples}
The montage uses the single prompt \texttt{a \{0\} in \{1\} style}.
It visualizes the interpolation path between the concept and style adapters.
For an interpolation parameter $t \in [0,1]$, the merge weights are set to $\alpha_{\mathrm{concept}} = 1 - t$ and $\alpha_{\mathrm{style}} = t$, such that $t=0$ corresponds to the concept endpoint and $t=1$ corresponds to the style endpoint.
The interpolation sweep evaluates $t \in \{0.0, 0.2, 0.4, 0.5, 0.55, 0.6, 0.65, 0.7, 0.75, 0.8, 1.0\}$.
All samples are generated with 50 denoising steps and classifier-free guidance scale 5.0.

\input{inputs/appendix/interpolation_examples}
\endgroup

%% file: figures/dataset_diffusion/all_concepts.tex
\begin{figure}[H]
    \centering
    \begin{subfigure}[b]{0.12\textwidth}
        \centering
        \includegraphics[width=\textwidth]{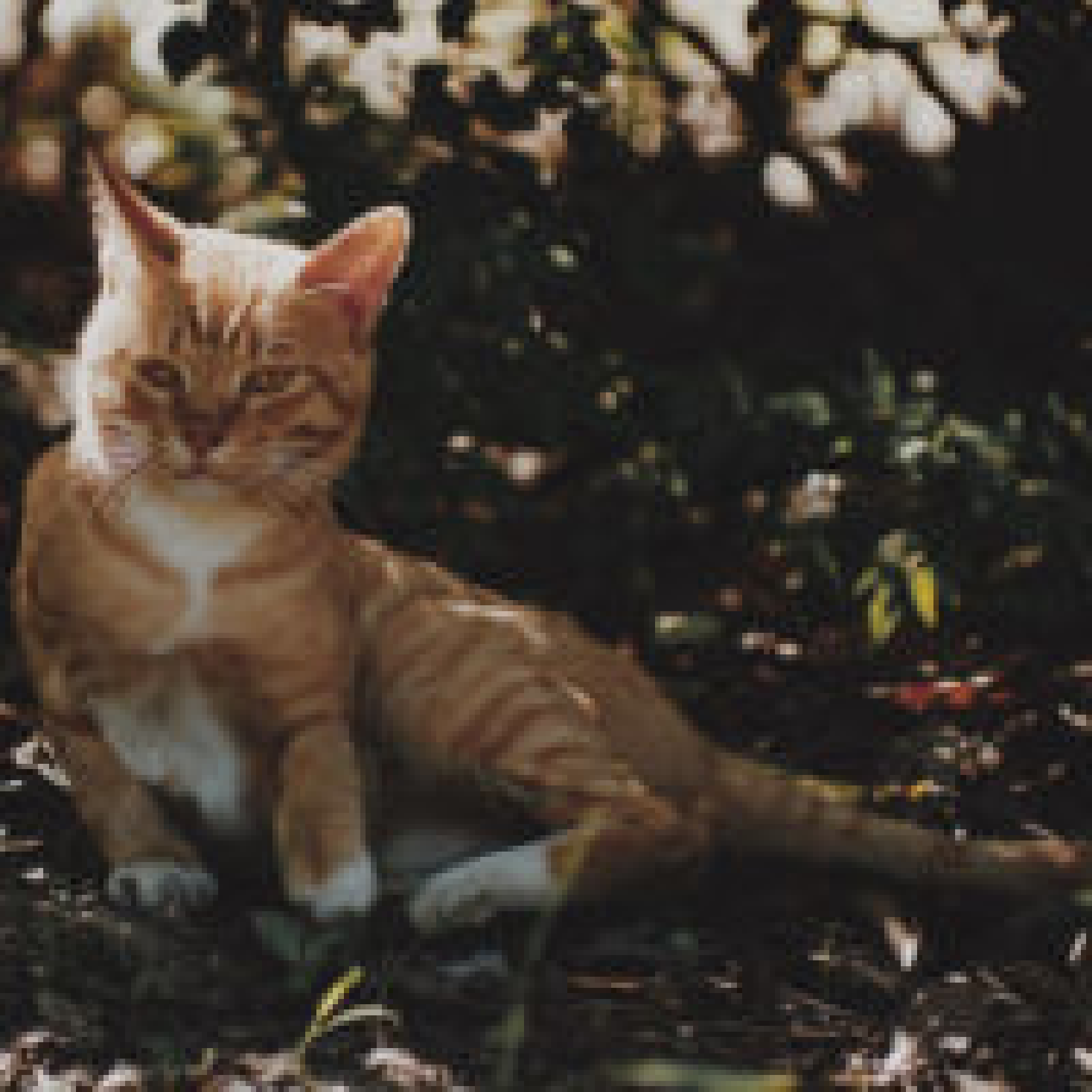}
        \caption{Concept~ 1}
        \label{fig:concept_1}
    \end{subfigure}
    \hfill
    \begin{subfigure}[b]{0.12\textwidth}
        \centering
        \includegraphics[width=\textwidth]{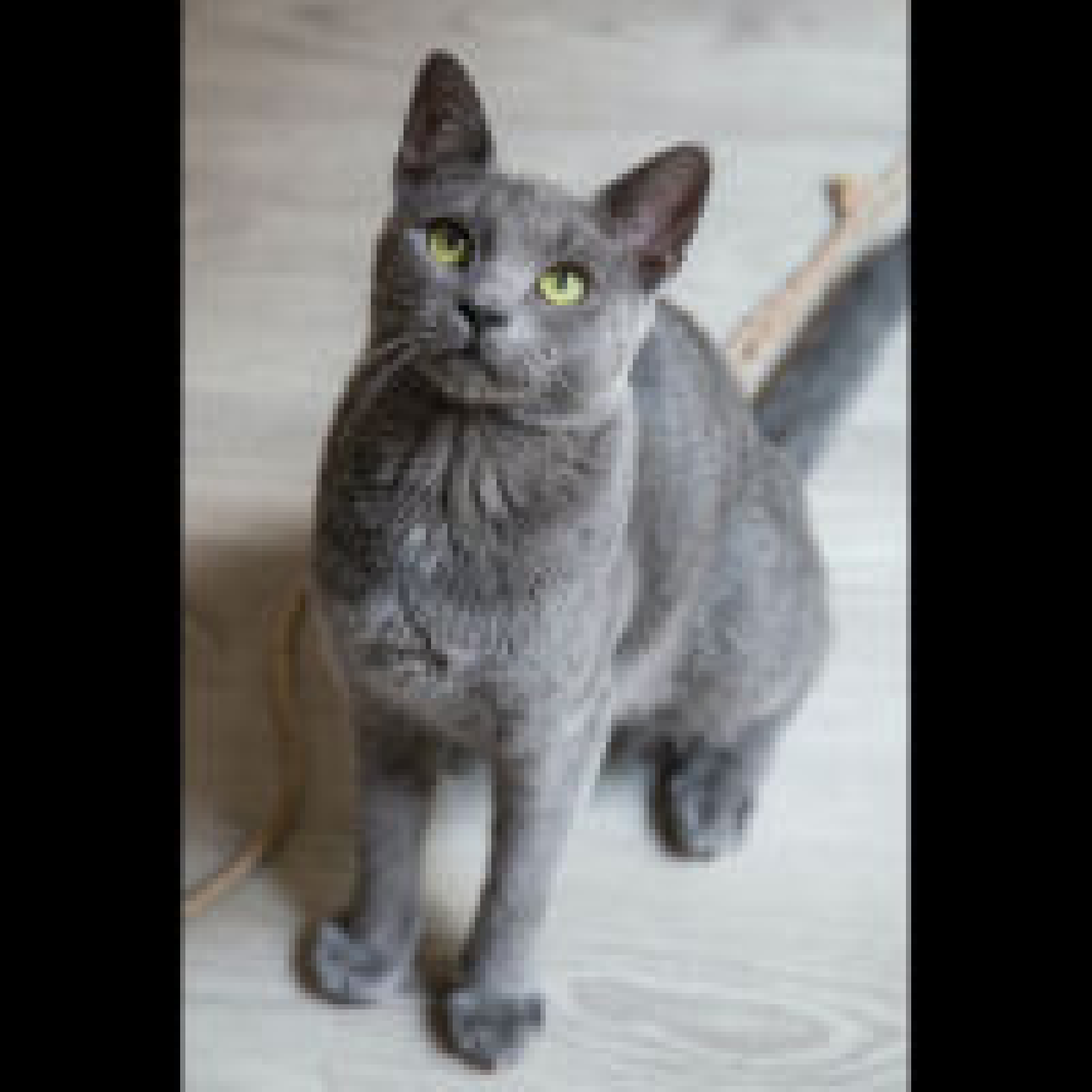}
        \caption{Concept~ 2}
        \label{fig:concept_2}
    \end{subfigure}
    \hfill
    \begin{subfigure}[b]{0.12\textwidth}
        \centering
        \includegraphics[width=\textwidth]{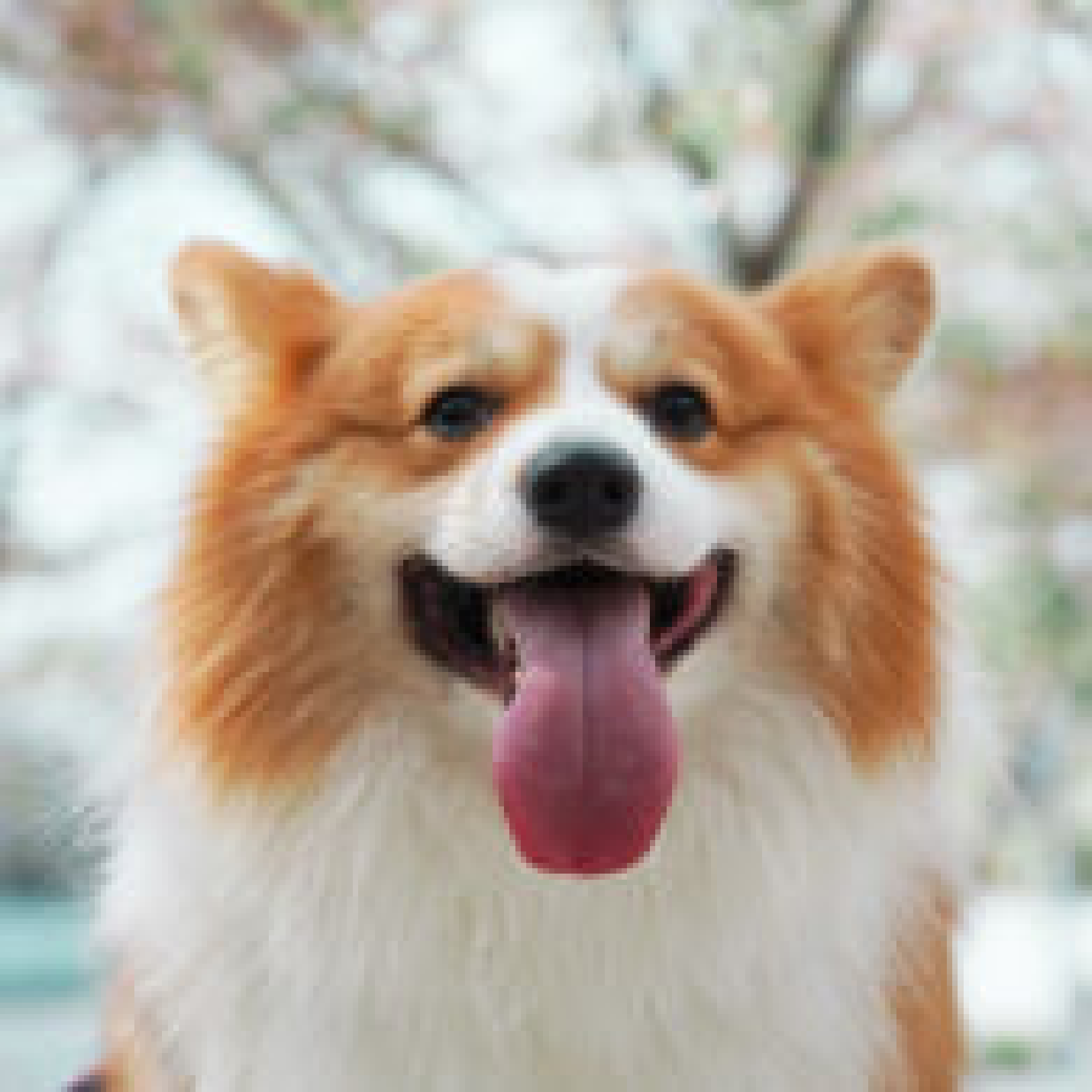}
        \caption{Concept~ 3}
        \label{fig:concept_3}
    \end{subfigure}
    \hfill
    \begin{subfigure}[b]{0.12\textwidth}
        \centering
        \includegraphics[width=\textwidth]{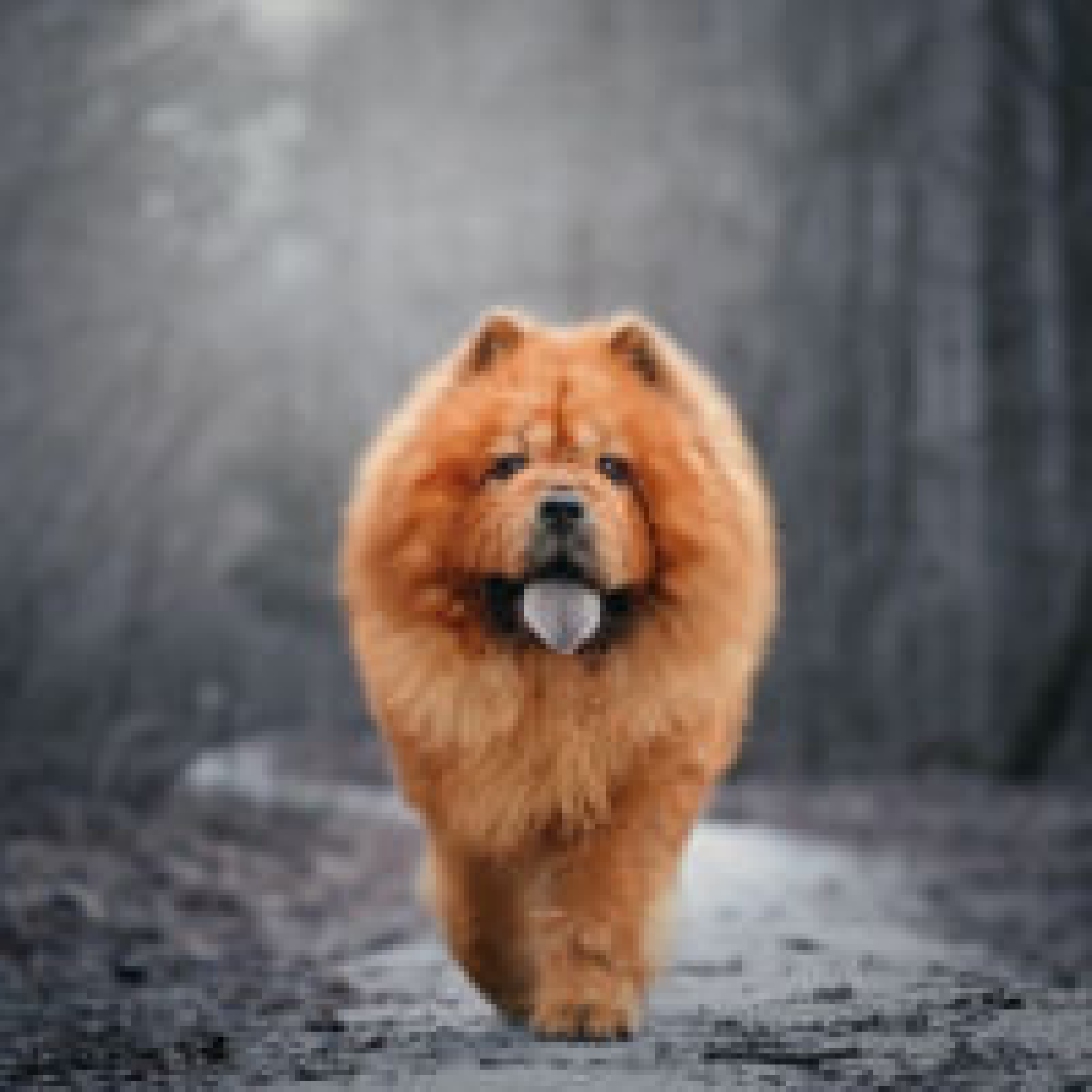}
        \caption{Concept~ 4}
        \label{fig:concept_4}
    \end{subfigure}
    \hfill
    \begin{subfigure}[b]{0.12\textwidth}
        \centering
        \includegraphics[width=\textwidth]{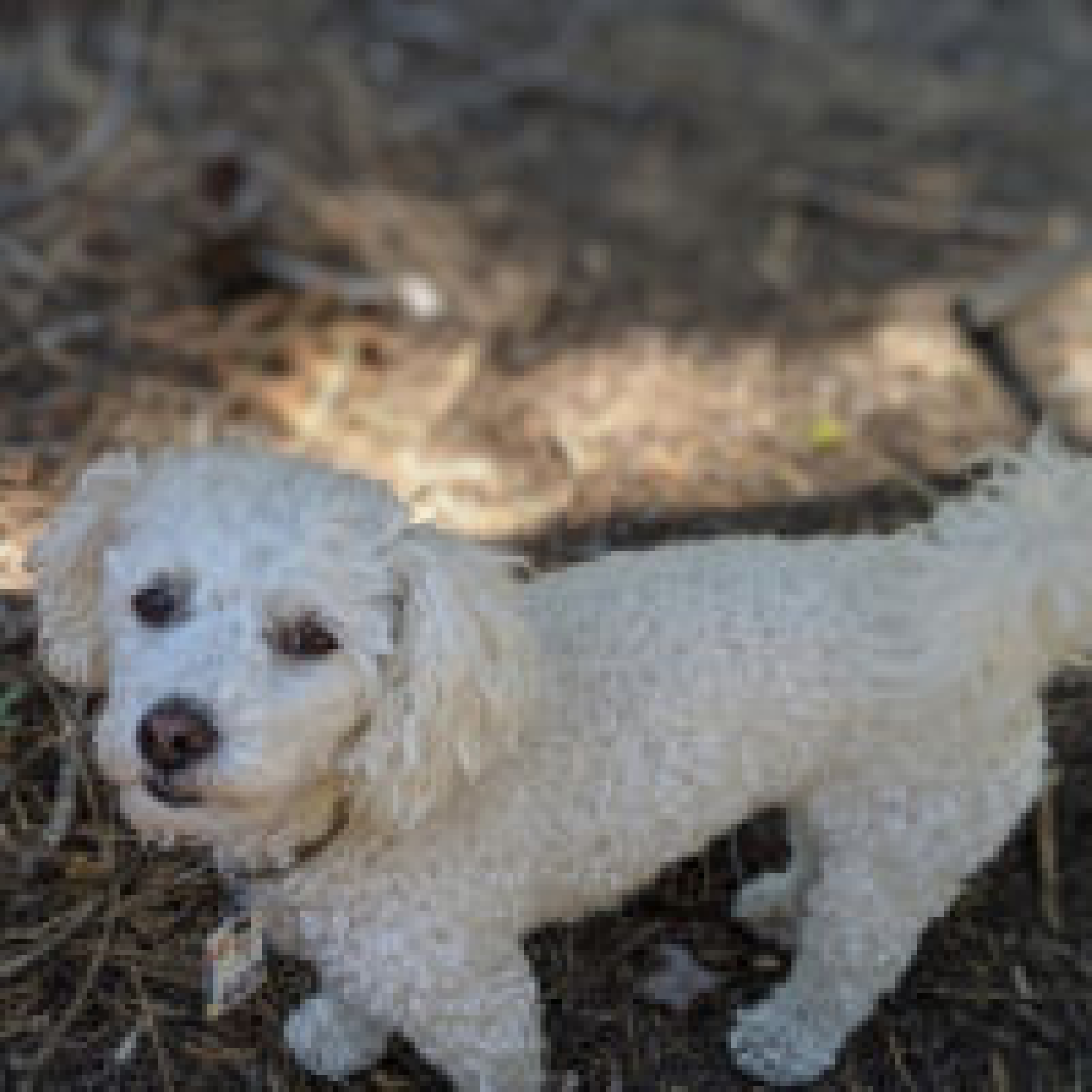}
        \caption{Concept~ 5}
        \label{fig:concept_5}
    \end{subfigure}
    \hfill
    \begin{subfigure}[b]{0.12\textwidth}
        \centering
        \includegraphics[width=\textwidth]{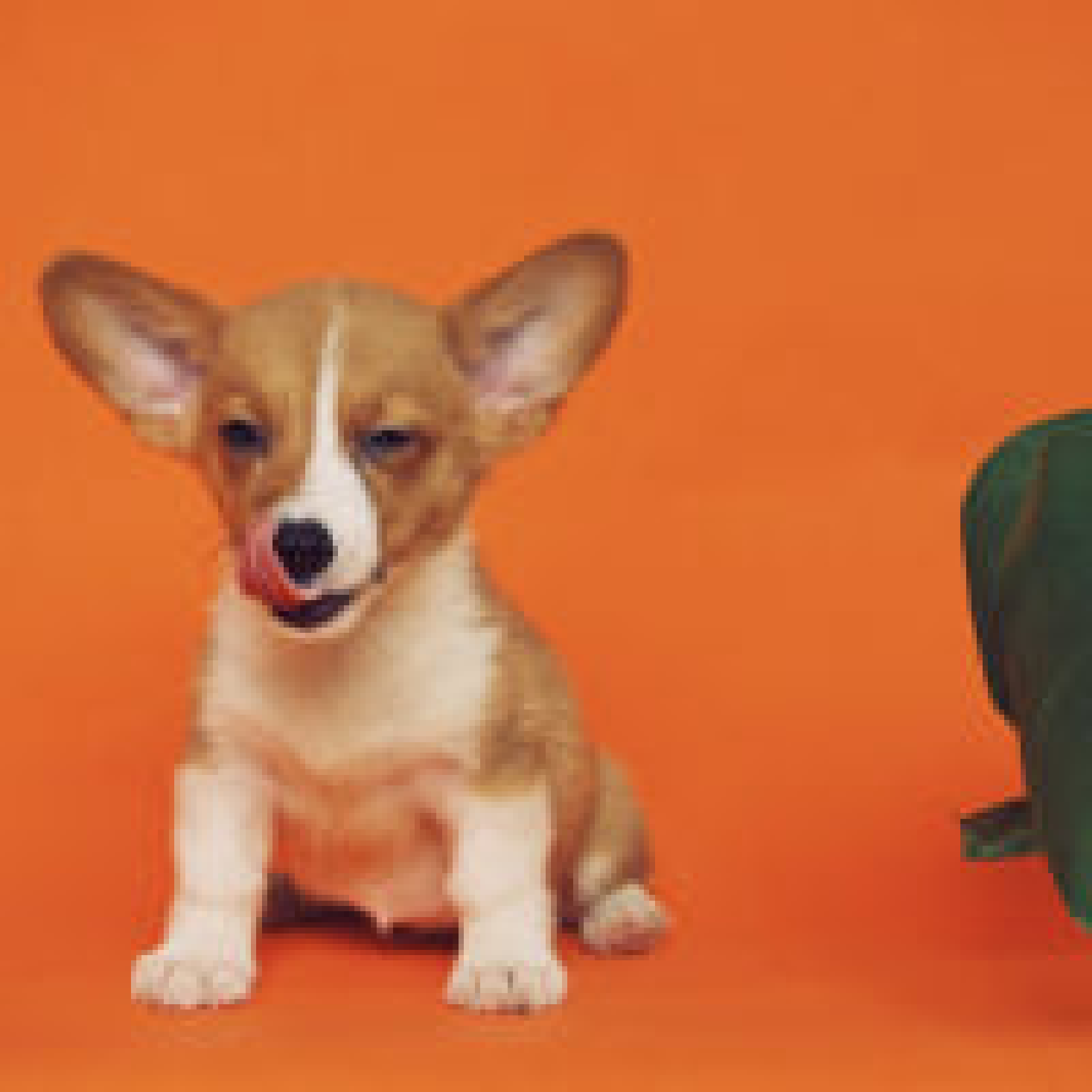}
        \caption{Concept~ 6}
        \label{fig:concept_6}
    \end{subfigure}

    \caption{Dataset Diffusion Concepts}
    \label{fig:dataset_diffusion_concepts}
\end{figure}

%% file: figures/dataset_diffusion/all_styles.tex
\begin{figure}[H]
    \centering
    \begin{subfigure}[b]{0.12\textwidth}
        \centering
        \includegraphics[width=\textwidth]{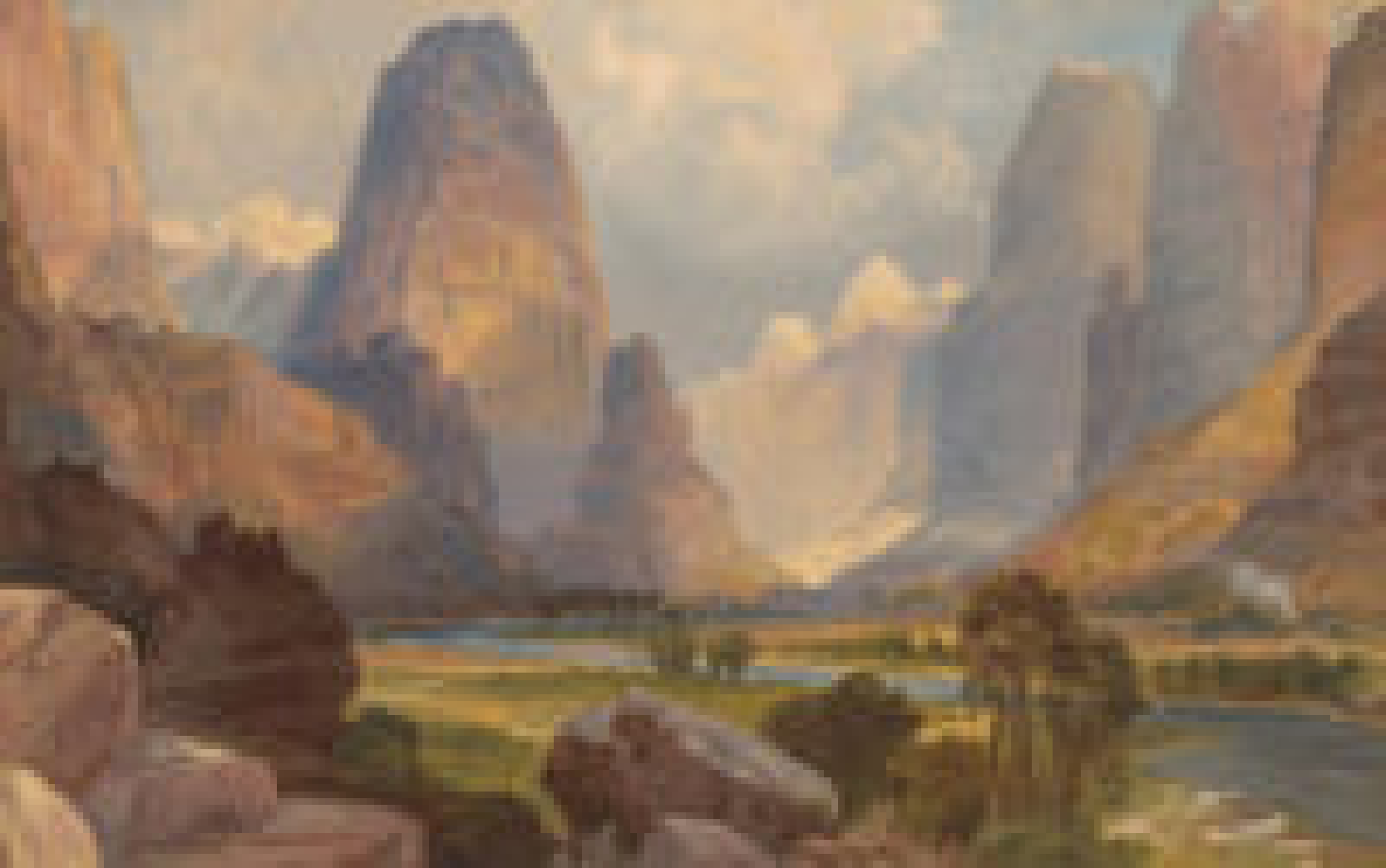}
        \caption{Style 1}
        \label{fig:style_1}
    \end{subfigure}
    \hfill
    \begin{subfigure}[b]{0.12\textwidth}
        \centering
        \includegraphics[width=\textwidth]{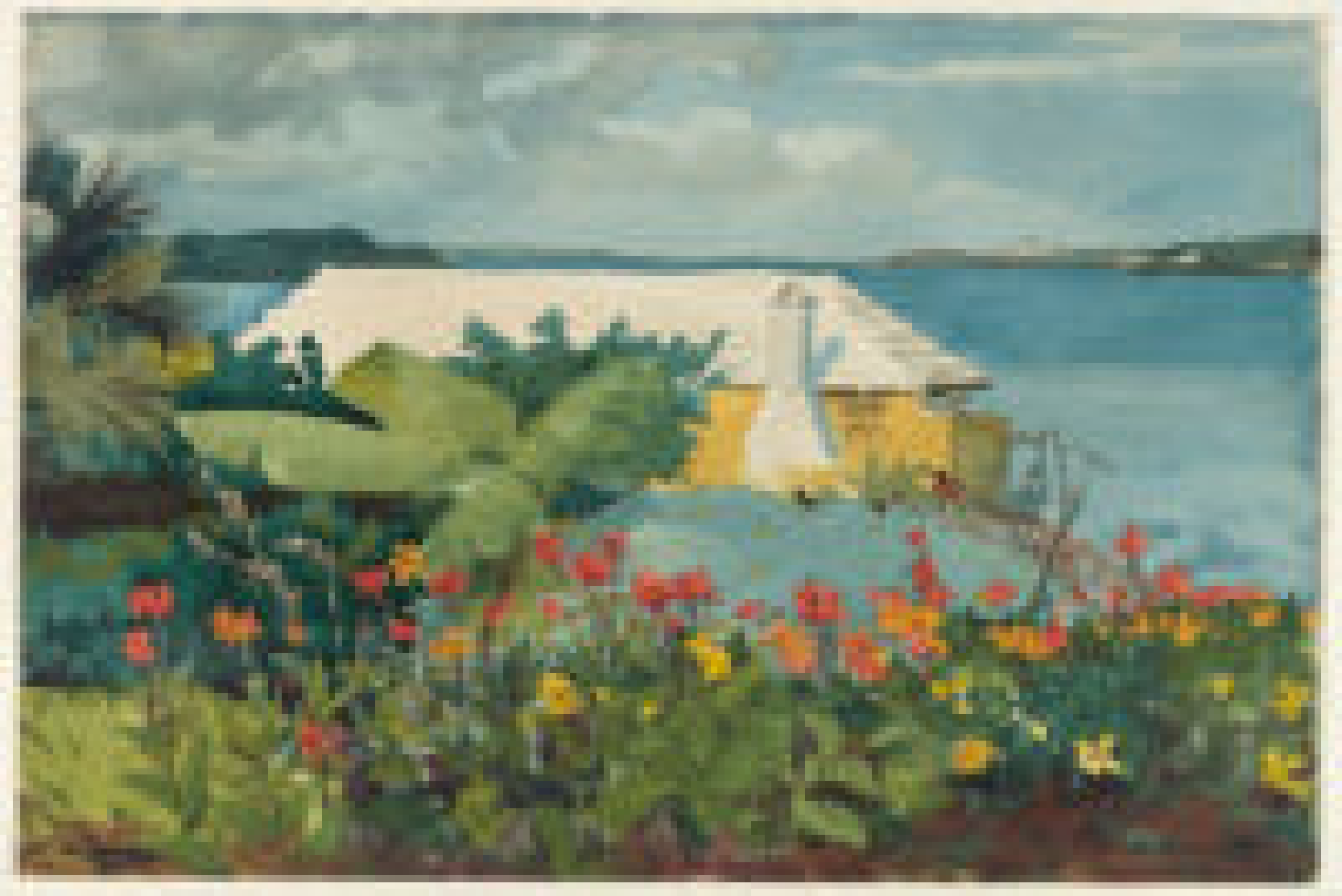}
        \caption{Style 2}
        \label{fig:style_2}
    \end{subfigure}
    \hfill
    \begin{subfigure}[b]{0.12\textwidth}
        \centering
        \includegraphics[width=\textwidth]{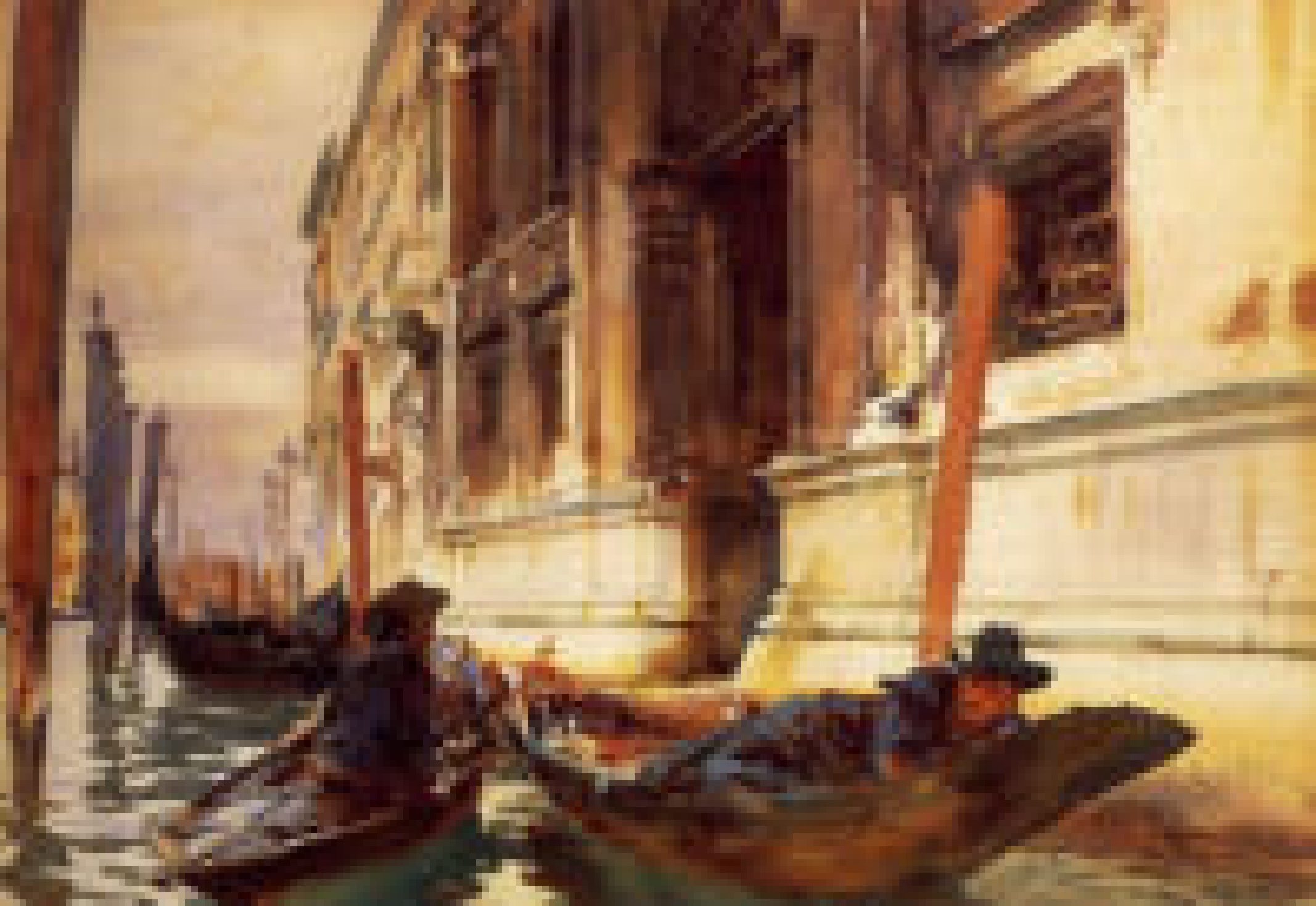}
        \caption{Style 3}
        \label{fig:style_3}
    \end{subfigure}
    \hfill
    \begin{subfigure}[b]{0.12\textwidth}
        \centering
        \includegraphics[width=\textwidth]{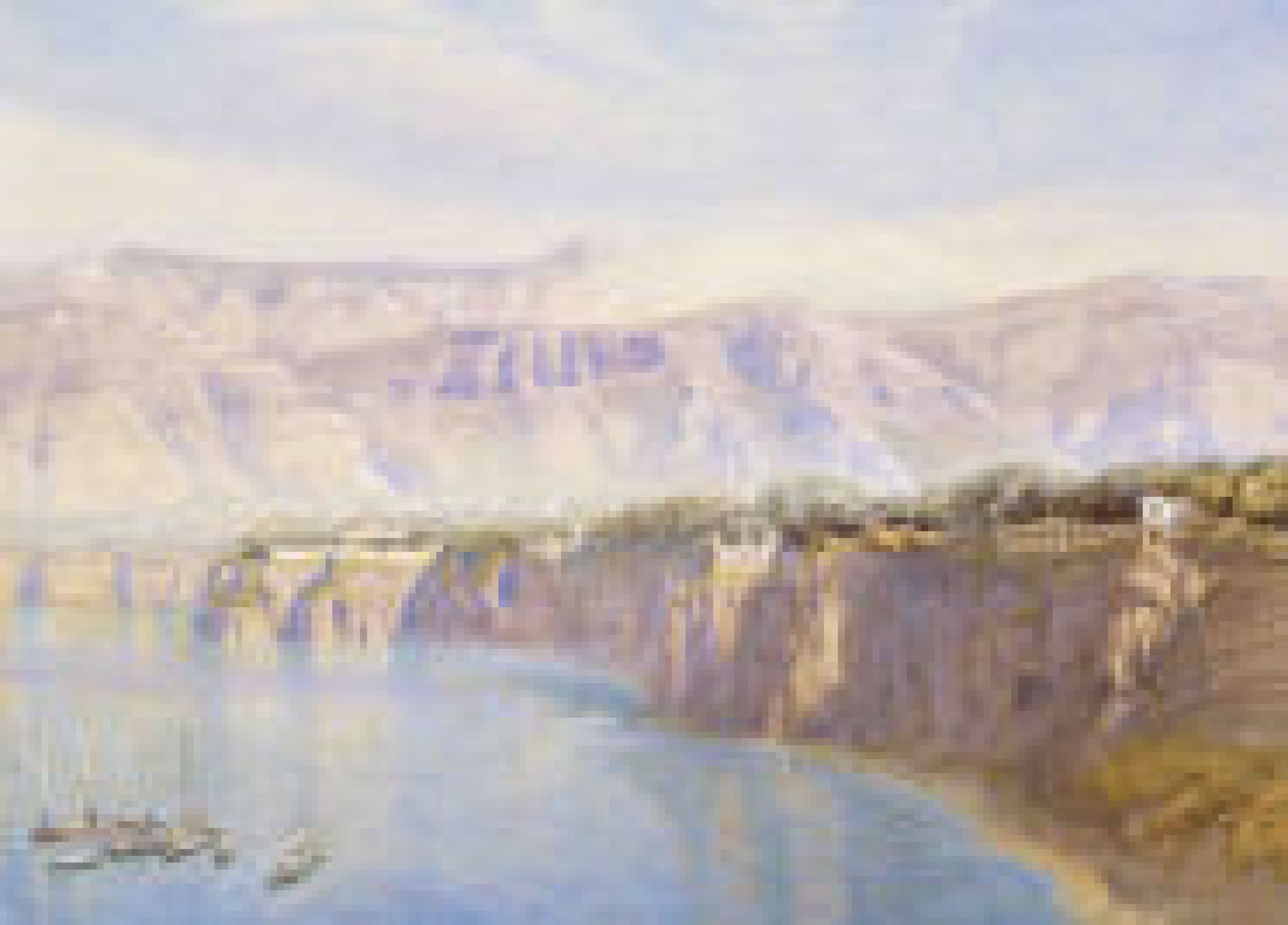}
        \caption{Style 4}
        \label{fig:style_4}
    \end{subfigure}
    \hfill
    \begin{subfigure}[b]{0.12\textwidth}
        \centering
        \includegraphics[width=\textwidth]{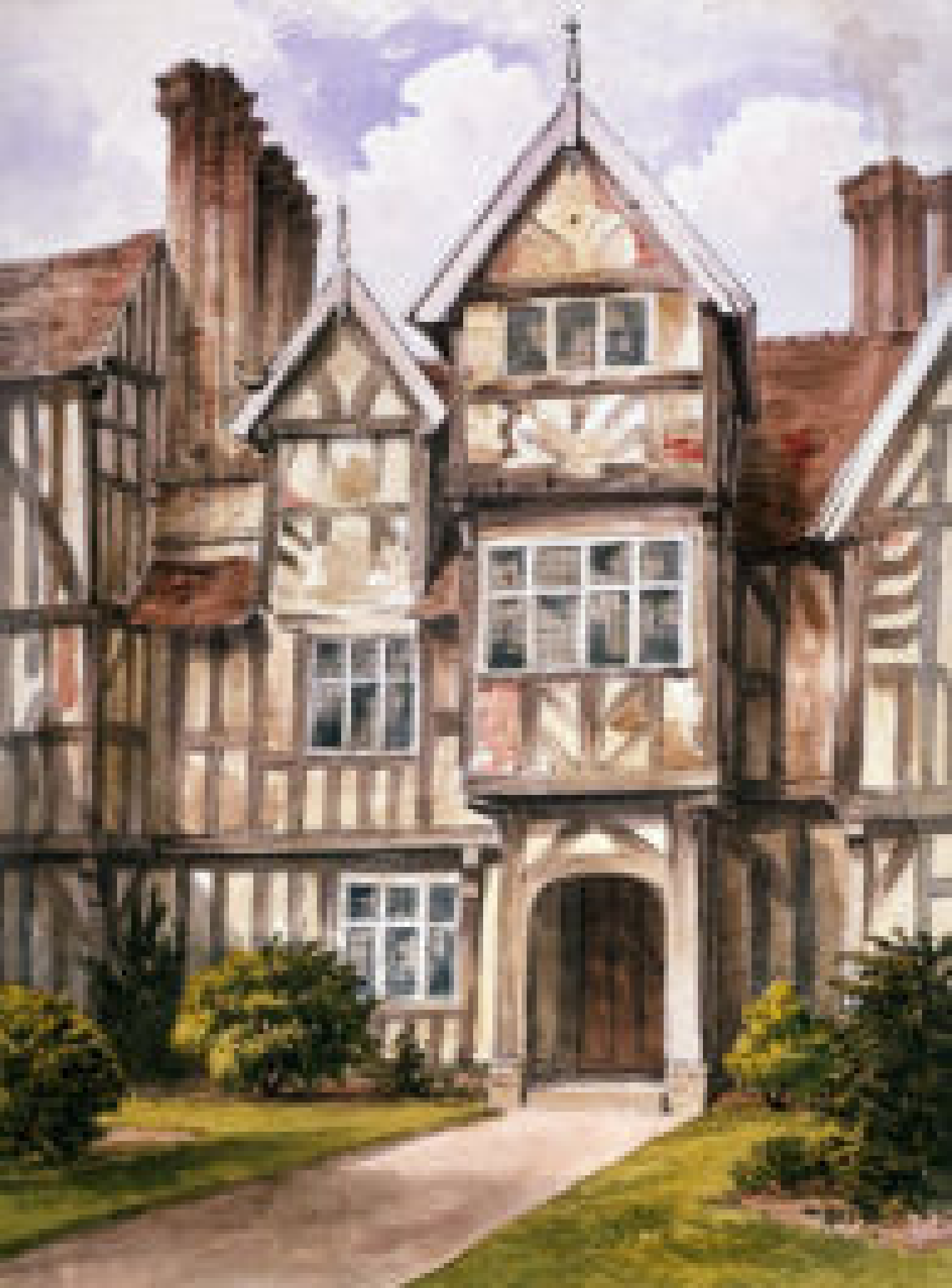}
        \caption{Style 5}
        \label{fig:style_5}
    \end{subfigure}
    \hfill
    \begin{subfigure}[b]{0.12\textwidth}
        \centering
        \includegraphics[width=\textwidth]{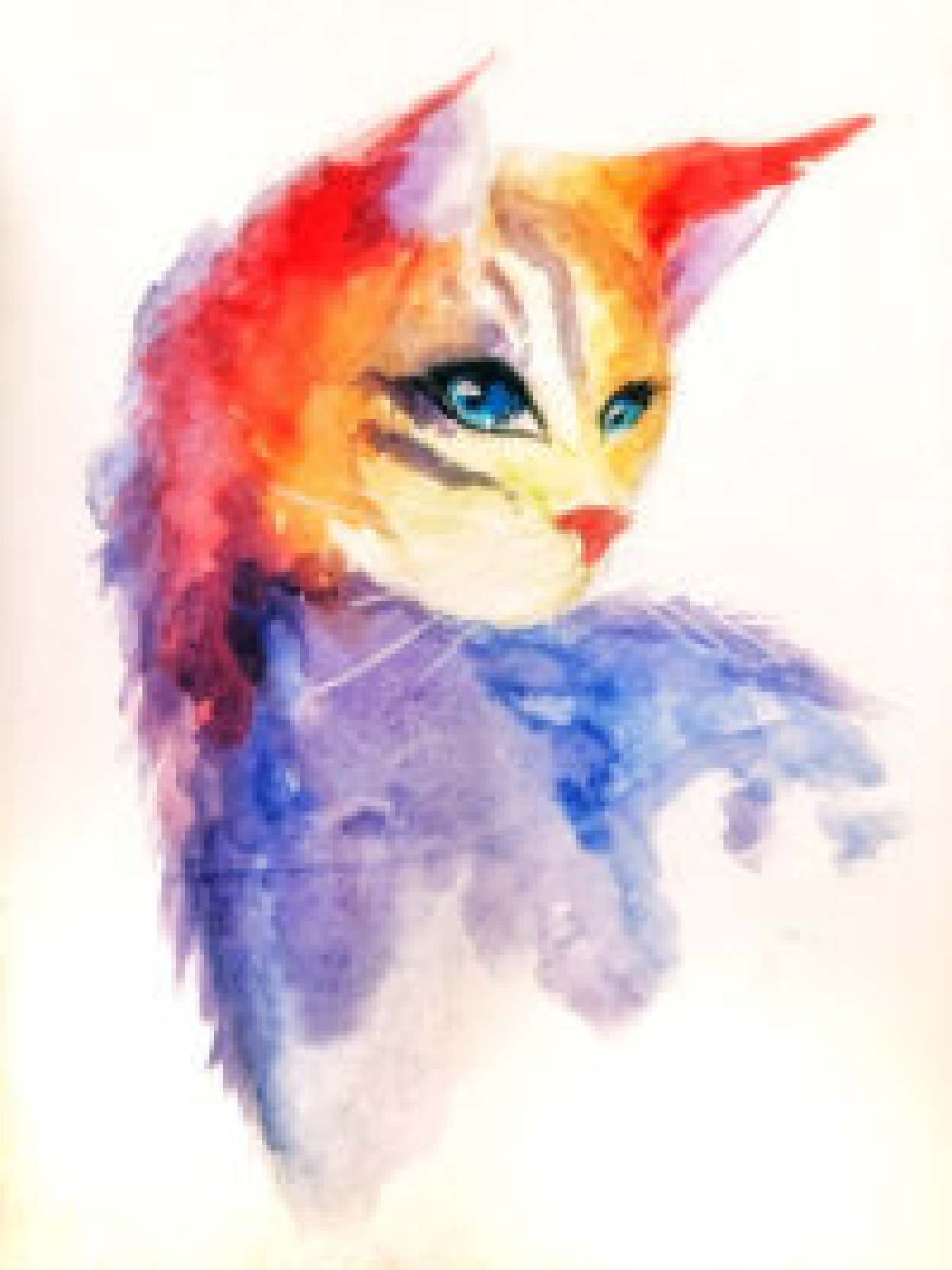}
        \caption{Style 6}
        \label{fig:style_6}
    \end{subfigure}

    \vspace{0.5em} %

    \begin{subfigure}[b]{0.12\textwidth}
        \centering
        \includegraphics[width=\textwidth]{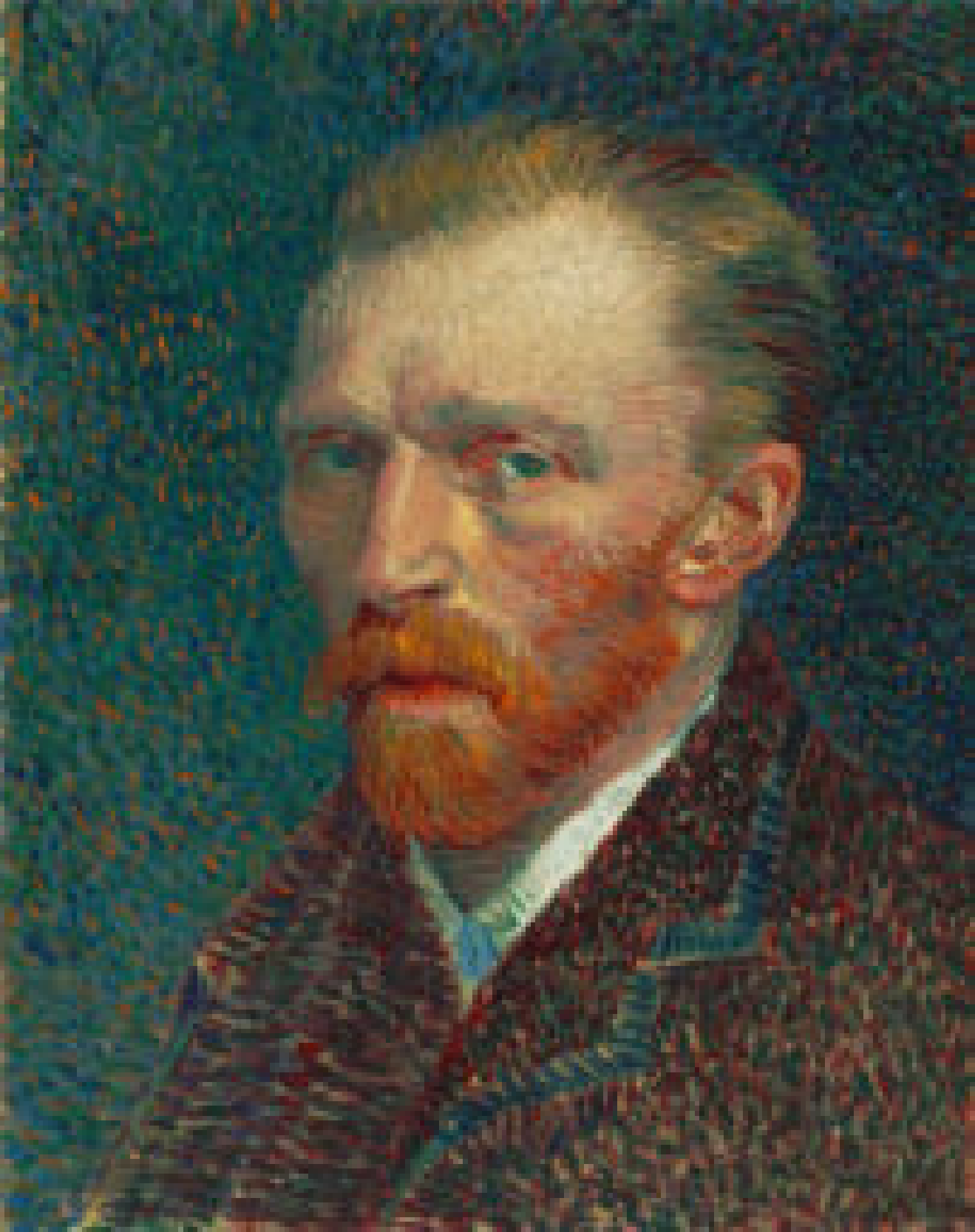}
        \caption{Style 7}
        \label{fig:style_7}
    \end{subfigure}
    \hfill
    \begin{subfigure}[b]{0.12\textwidth}
        \centering
        \includegraphics[width=\textwidth]{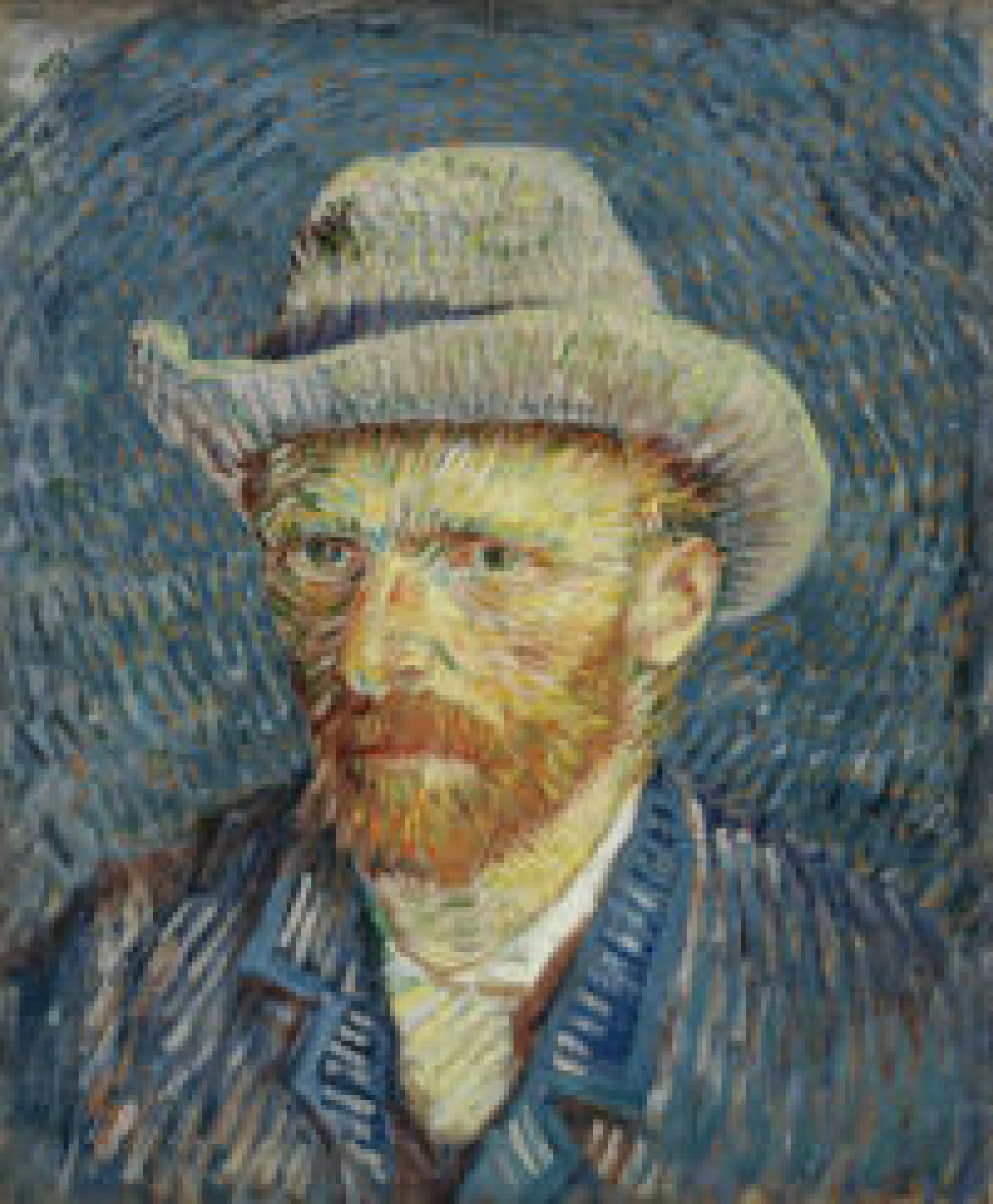}
        \caption{Style 8}
        \label{fig:style_8}
    \end{subfigure}
    \hfill
    \begin{subfigure}[b]{0.12\textwidth}
        \centering
        \includegraphics[width=\textwidth]{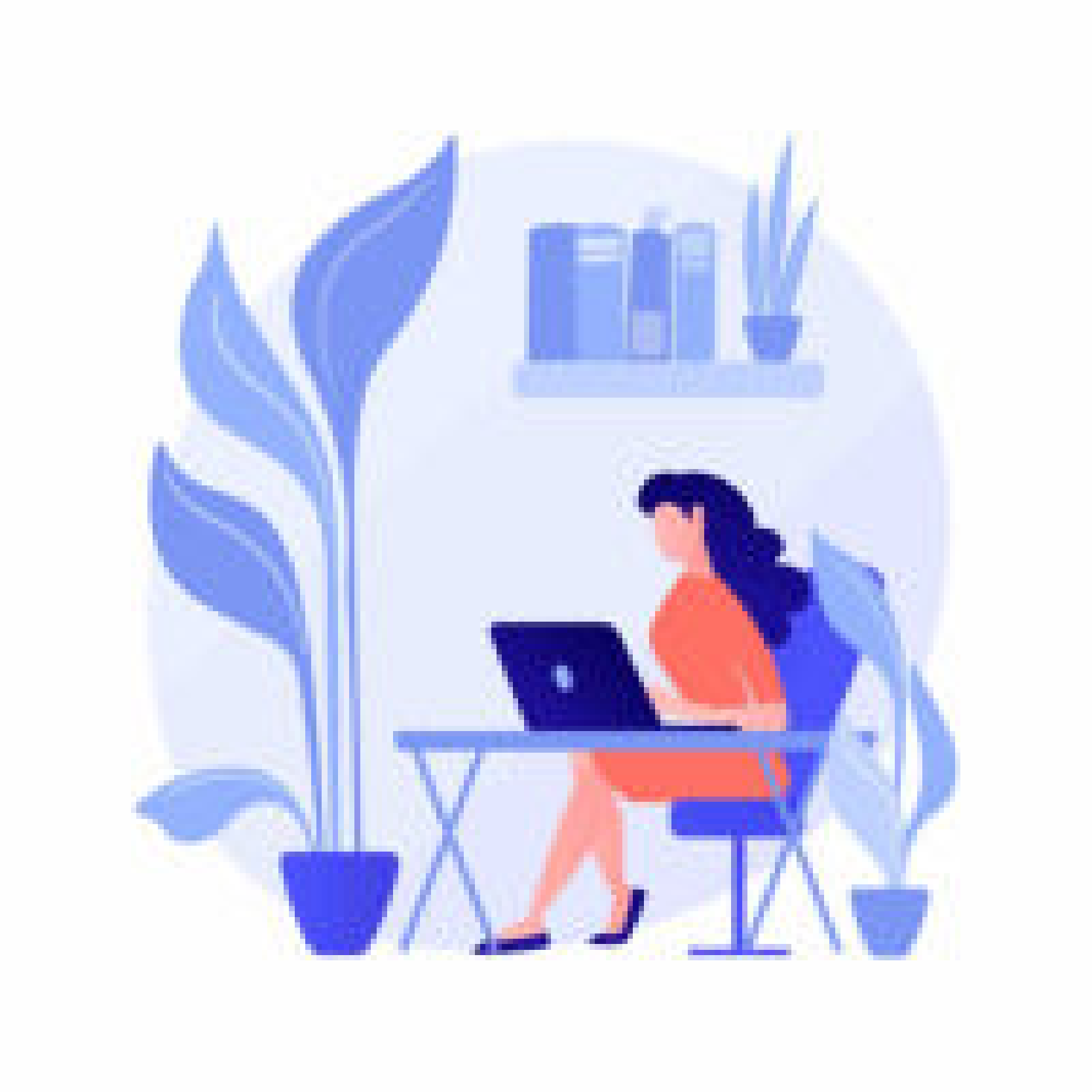}
        \caption{Style 9}
        \label{fig:style_9}
    \end{subfigure}
    \hfill
    \begin{subfigure}[b]{0.12\textwidth}
        \centering
        \includegraphics[width=\textwidth]{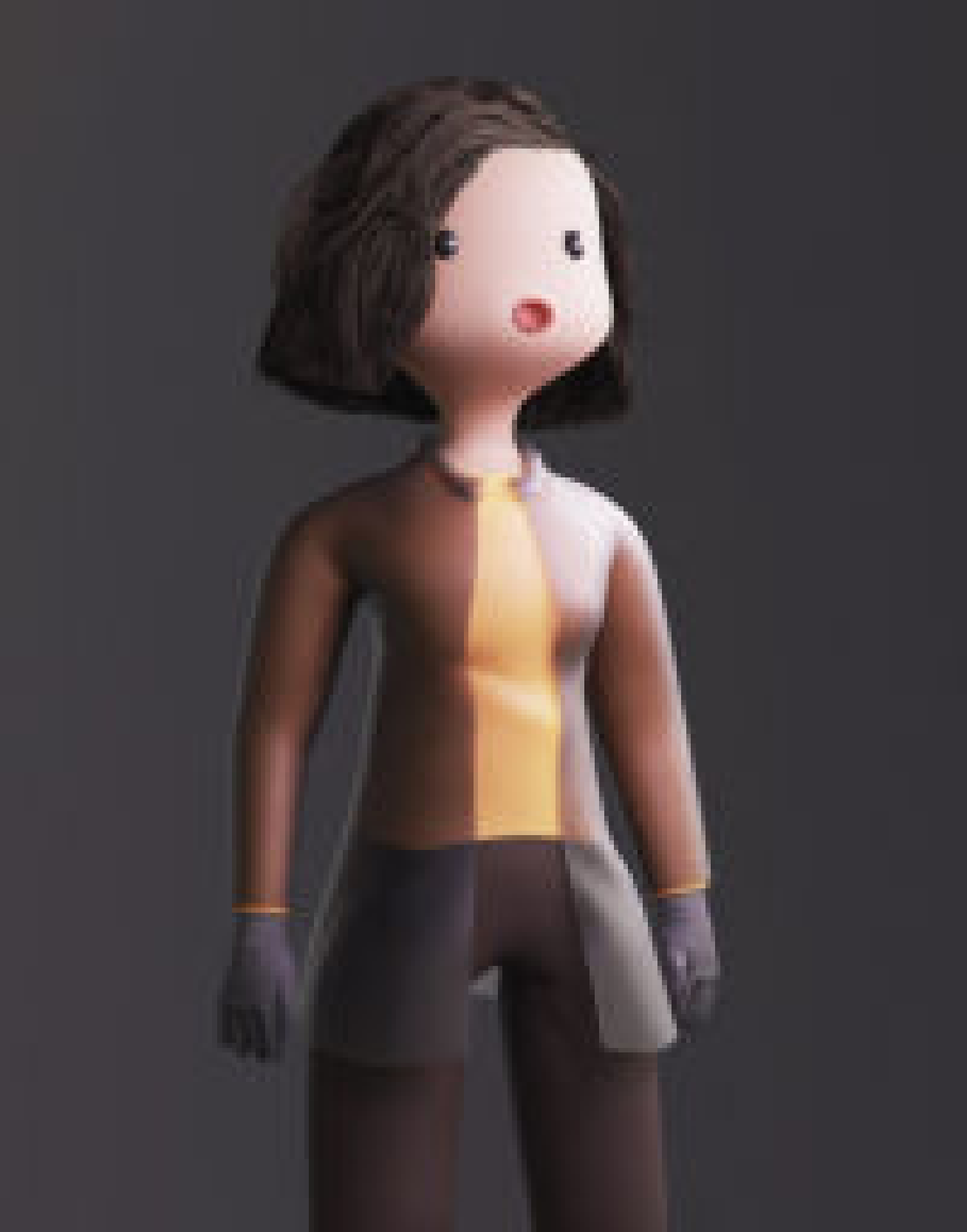}
        \caption{Style 10}
        \label{fig:style_10}
    \end{subfigure}
    \hfill
    \begin{subfigure}[b]{0.12\textwidth}
        \centering
        \includegraphics[width=\textwidth]{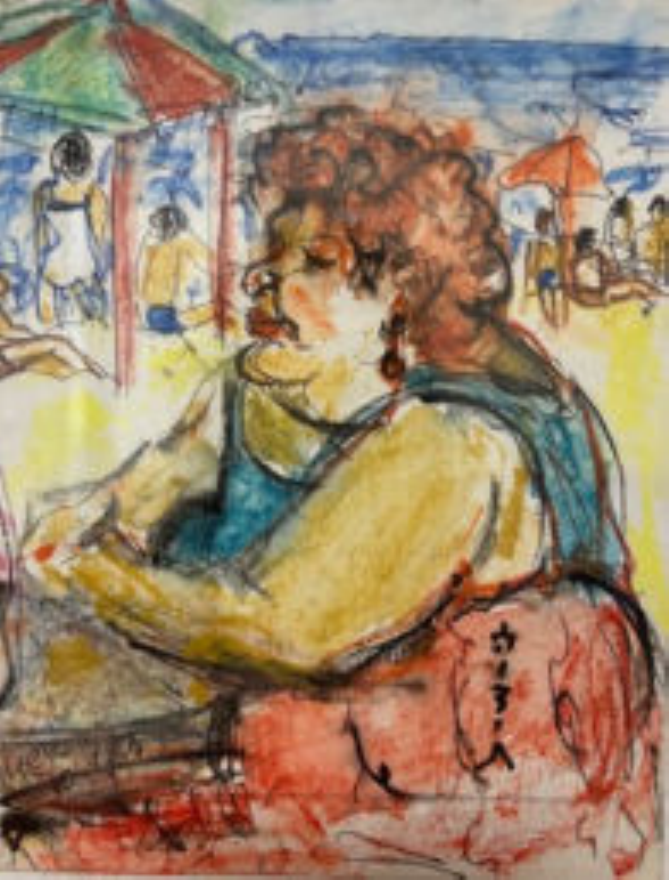}
        \caption{Style 11}
        \label{fig:style_11}
    \end{subfigure}
    \hfill
    \begin{subfigure}[b]{0.12\textwidth}
        \centering
        \includegraphics[width=\textwidth]{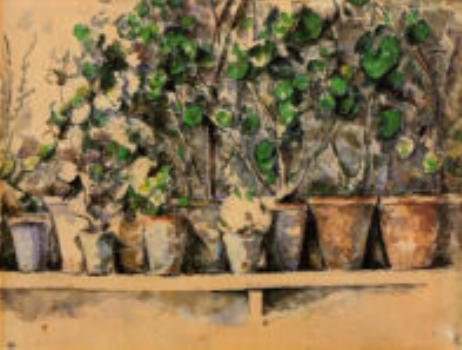}
        \caption{Style 12}
        \label{fig:style_12}
    \end{subfigure}

    \caption{Dataset Diffusion Styles}
    \label{fig:dataset_diffusion_styles}
\end{figure}

%% file: inputs/appendix/interpolation_examples.tex
\begin{figure}[H]
    \centering
    \begin{subfigure}[b]{\textwidth}
        \centering
        \includegraphics[width=\linewidth]{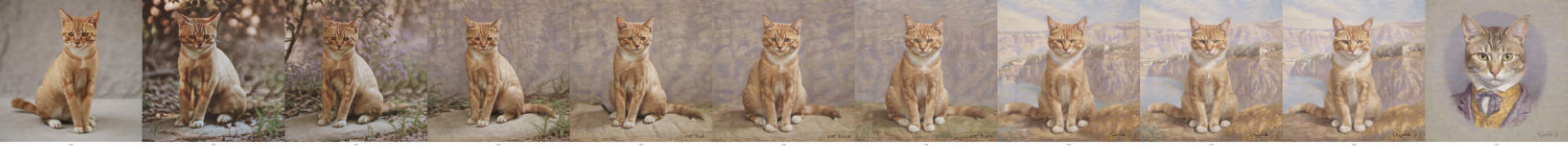}
        \caption{Concept~1 (Figure~\ref{fig:concept_1}) merged with Style~4 (Figure~\ref{fig:style_4}).}
        \label{fig:interpolation_examples:cat}
    \end{subfigure}
    \\[0.6em]
    \begin{subfigure}[b]{\textwidth}
        \centering
        \includegraphics[width=\linewidth]{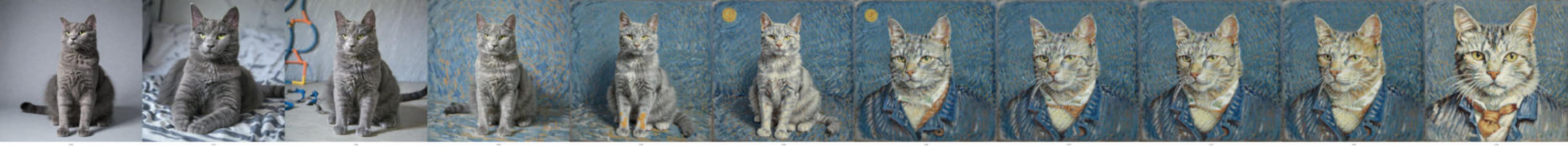}
        \caption{Concept~2 (Figure~\ref{fig:concept_2}) merged with Style~8 (Figure~\ref{fig:style_8}).}
        \label{fig:interpolation_examples:cat2}
    \end{subfigure}
    \caption{Images generated by the Fisher geodesic merge along the interpolation path, with the prompt \texttt{a \{0\} in \{1\} style}.
    Each row sweeps the interpolation parameter $t$ from the concept adapter ($t=0$, left) to the style adapter ($t=1$, right).}
    \label{fig:interpolation_examples}
\end{figure}

Figure~\ref{fig:interpolation_examples} shows two examples of geodesic interpolation using the setup above.
We present them only so that the reader can see what the interpolation does, without drawing any quantitative or qualitative conclusion from them.
